\documentclass[letterpaper,journal]{IEEEtran}

\usepackage{amsmath,amsfonts,amssymb}
\usepackage{newtxtext,newtxmath}
\usepackage{algorithmic}
\usepackage{algorithm}
\usepackage{array}
\usepackage[caption=false,font=normalsize,labelfont=sf,textfont=sf]{subfig}
\usepackage{textcomp}
\usepackage{stfloats}
\usepackage{placeins}
\usepackage{url}
\usepackage{verbatim}
\usepackage{graphicx}
\usepackage[percent]{overpic}
\usepackage{xcolor}
\usepackage{booktabs}
\usepackage{multirow}
\usepackage{cite}
\usepackage[switch,mathlines]{lineno}
\usepackage[hidelinks]{hyperref}
\usepackage{orcidlink}

\newif\ifreviewversion
\reviewversionfalse

\definecolor{vsmmprojectionborder}{RGB}{241,126,31}
\definecolor{vsmmprojectionfill}{RGB}{249,181,128}

\begin{document}
\bstctlcite{IEEEfullAuthorNames}

\title{VSMM: VMamba With a Spatial Modulation Module for Facial Action Unit Detection}

\author{Zeda~Lu\,\orcidlink{0009-0004-7921-7735}, Wanbing~Liao\,\orcidlink{0009-0001-5469-2693}, and Dong~Li\,\orcidlink{0000-0002-8247-196X}%
\thanks{\textit{(Corresponding author: Dong Li.)}}%
\thanks{Zeda Lu, Wanbing Liao, and Dong Li are with the School of Automation, Guangdong
University of Technology, Guangzhou 510006, China (e-mail:
luzeda1@mails.gdut.edu.cn; liaowanbing@mails.gdut.edu.cn; dong.li@gdut.edu.cn).}}

\markboth{}{}

\maketitle
\ifreviewversion
\linenumbers
\fi

\begin{abstract}
Facial Action Unit (AU) detection remains challenging due to subtle local
facial variations and complex correlations among different AUs. Modeling
interactions between distant facial regions requires repeated feature
propagation in conventional convolutional encoders, whereas global
self-attention becomes computationally costly as the number of spatial
tokens increases. To address these
issues, we propose a VMamba with a Spatial Modulation Module for Facial Action
Unit Detection (VSMM) method. It employs VMamba, an efficient visual state space
model, as the visual encoder to aggregate facial context across spatial
locations through two-dimensional selective scanning, while multi-scale temporal
differences are integrated with its representations to encode facial motion
cues. To transform dense facial features into AU-specific representations,
we introduce a Spatial Modulation Module (SMM) with AU-specific learnable
spatial maps initialized from anatomical region priors
and subsequently optimized end-to-end. These maps modulate query-token
attention logits before softmax, guiding each AU query to aggregate
features from relevant facial regions.
Finally, graph attention models inter-AU dependencies, followed by temporal
convolution to capture AU-specific temporal dynamics.
The refined representations are then used to predict the
activation probability of each AU in each frame. Experimental
results on the BP4D and DISFA datasets demonstrate that VSMM achieves
state-of-the-art performance in AU detection.
\end{abstract}


\IEEEpeerreviewmaketitle

\section{Introduction}

\IEEEPARstart{T}{he} Facial Action Coding System (FACS) describes facial behavior using
anatomically defined Action Units (AUs), each corresponding to the activation
of one or more facial muscle groups \cite{Ekman1978FACS}. Compared with
categorical emotion recognition, AU detection provides a finer-grained and
more interpretable representation of facial activity and has been widely
studied in affective computing, human--computer interaction, and facial
behavior analysis \cite{zhi2020comprehensive}. Despite substantial progress,
reliable AU detection remains challenging because AU activations are often
subtle, spatially localized, temporally dynamic, and correlated with other
facial actions.

A central challenge in AU detection is to construct visual representations
that preserve weak local facial evidence while simultaneously capturing
dependencies across the global facial configuration. Many existing methods
employ Convolutional Neural Networks (CNNs) to extract local textures and
region-specific responses
\cite{zhao2016deep,li2018eac,shao2021jaa,wang2024multi}. Although CNNs
are effective at modeling local appearance patterns, long-range interactions
between spatially distant facial regions generally require repeated
propagation through multiple convolutional layers \cite{wang2018non}.
The Vision Transformer (ViT) enables direct global token interactions through
self-attention \cite{dosovitskiy2020image}. However,
global self-attention has quadratic complexity with respect to the number
of tokens \cite{vaswani2017attention,liu2024vmamba}, making dense spatial
modeling computationally expensive. This limitation is particularly relevant
to AU detection, where excessive spatial compression may discard subtle but
discriminative muscle-related variations.
Window-based attention, as used in Swin Transformer, reduces this cost
by restricting attention to local windows and enabling cross-window
interactions through shifted partitions \cite{liu2021swin}.

A second challenge is that obtaining a strong dense facial representation does
not directly solve the problem of AU-specific representation learning.
Different AUs are associated with different anatomical regions, while a
shared feature map may contain responses from both relevant and irrelevant
facial areas. Existing region-based approaches often rely on fixed facial
partitions or landmark-derived masks, which provide explicit anatomical
guidance but have limited flexibility in accommodating subject-specific and
sample-specific variations
\cite{zhao2016deep,li2018eac,li2017action}. In contrast, learned
attention or AU-query mechanisms offer greater adaptability
\cite{shao2021jaa,yuan2024auformer,zeng2025aq}, but without sufficient
spatial constraints they may aggregate evidence from anatomically unrelated
regions. An effective AU representation mechanism should therefore balance
anatomical prior knowledge with data-driven spatial adaptation.

To address these challenges, we propose VMamba with a Spatial Modulation
Module for Facial Action Unit Detection (VSMM). VSMM employs VMamba for spatial encoding through
multi-directional selective scanning, with linear computational complexity
in the number of spatial tokens for a fixed model configuration
\cite{gu2023mamba,liu2024vmamba}. This design aggregates long-range spatial
context while retaining spatially organized dense facial features for
AU-specific modeling. Multi-scale
temporal differences are further integrated with intermediate VMamba features
as complementary motion cues.

To convert the resulting dense facial features into AU-specific
representations, VSMM introduces a Spatial Modulation Module (SMM). For each
AU, SMM associates a learnable query with an AU-specific learnable spatial
modulation map initialized from a coarse anatomical region prior. Instead of
enforcing a fixed spatial mask, the modulation map guides the interaction
between the AU query and dense facial features while remaining learnable
during end-to-end optimization. SMM thereby preserves anatomically meaningful
localization while adapting the spatial evidence of each AU to the input.
Graph attention and temporal convolution are further used to model inter-AU
relationships and AU-specific temporal dynamics, respectively
\cite{velivckovic2017graph,wang2024multi}.
The source code will be made publicly available here\footnote{\textcolor{blue}{\url{https://github.com/zeda5206/VSMM}}}.

The main contributions are summarized as follows:
\begin{enumerate}
    \item To the best of our knowledge, we are the first to employ VMamba as
    the visual encoder for facial AU detection. Its two-dimensional selective
    scan aggregates facial context across spatial locations while retaining
    spatially organized dense facial features for AU-specific modeling.

    \item We introduce SMM to transform dense facial features into AU-specific
    representations. AU-specific learnable spatial maps, initialized from
    anatomical region priors and optimized end-to-end, modulate query-token
    attention logits before softmax to guide each AU query in aggregating
    features from relevant facial regions.

    \item Experiments on the BP4D~\cite{zhang2014bp4d} and
    DISFA~\cite{mavadati2013disfa} datasets demonstrate that VSMM
    achieves state-of-the-art performance in AU detection.
\end{enumerate}

\section{Related Work}
\subsection{Dense Facial Representation Backbones for AU Detection}

Facial Action Units (AUs) are usually expressed by subtle and local
facial muscle movements \cite{Ekman1978FACS,zhi2020comprehensive}.
Therefore, the backbone network plays a
fundamental role in AU detection: it should preserve fine-grained spatial
cues from different facial regions and maintain a spatial representation
of the face for AU-specific analysis.

CNN-based methods have been widely adopted because convolutional
encoders are effective at capturing local textures, edges, and
region-specific facial movements.  Early local-region CNN methods,
including DRML \cite{zhao2016deep}, EAC-Net \cite{li2018eac},
region adaptation \cite{li2017action}, and JAA-Net
\cite{shao2021jaa},
explicitly emphasize local AU evidence, facial alignment, or adaptive
attention over facial regions.  ResNet encoders \cite{he2016deep}
have further become common backbones in AU detection and recognition,
where SEV-Net \cite{yang2021exploiting} combines visual features with
semantic embedding, MDHR \cite{wang2024multi} models multi-scale dynamic
relationships, CoGLN \cite{tan2026global} introduces global-local
co-regularization, Region Attention and Label Embedding
\cite{song2025region} uses region attention with
label embedding, Differential Attention and Spatial-Temporal Interactive
Fusion \cite{li2025facial} enhances
spatial-temporal interaction, and KHFA \cite{zhao2024khfa} performs
knowledge-driven feature alignment.
Other convolutional or face-recognition backbones, such as Hourglass
\cite{yi2024multi}, InceptionResNet
\cite{an2024learning}, RegNet
\cite{chang2024facial}, VGG
\cite{niu2024facial}, and strong face-recognition encoders
\cite{yu2023local}, have also been used to enhance local
AU feature extraction or multimodal AU representation learning
\cite{shi2026fame}.
These CNN-based methods show that preserving local facial evidence is
essential for AU detection, but cross-region context modeling often
requires additional modules or larger receptive fields.

Transformer-family visual backbones provide another direction for dense
facial representation learning.  Vision Transformer
\cite{dosovitskiy2020image} represents an image as a sequence of patch
tokens and models token interactions with self-attention.  This token
formulation is attractive for AU detection because it preserves spatial
visual evidence while supporting interactions among distant facial
regions.  Recent AU studies have explored ViT-based AU branches
\cite{mao2025facial}, landmark-adaptive patches
\cite{cakir2025enhanced}, parameter-efficient ViT designs
\cite{yuan2024auformer}, semantic prompts
\cite{liang2024facial}, test-time training
\cite{xing2025ttt}, CNN-Transformer hybrids
\cite{li2025beyond}, and constrained self-attention
\cite{shao2025facial}.
Swin Transformer \cite{liu2021swin} further introduces a
hierarchical architecture based on shifted-window self-attention,
allowing local attention within windows and information exchange across
neighboring windows.  Such hierarchical token representations have been
adopted for node and edge generation \cite{sumsion2026elegant},
meta-learning \cite{sumsion5180672meta}, identity-independent AU
detection \cite{shi2025towards}, contrastive AU
representation \cite{shang2025learning}, synthetic data-driven
generalization \cite{lu2024leveraging}, multi-scale dynamic
hierarchical relationship modeling \cite{wang2024multi}, and explainable
vision-language AU detection \cite{ge2024towards}.
These Transformer-based studies explore tokenized and hierarchical facial
representations for modeling interactions among facial regions. Global
self-attention has quadratic complexity with respect to the number of
visual tokens, which can be costly when dense facial features are required
\cite{vaswani2017attention}. In contrast, Swin's window-based attention has
linear complexity in the number of spatial tokens for a fixed window size,
with cross-window interactions built through shifted partitions
\cite{liu2021swin}.

More recently, visual state space models have emerged as an efficient
alternative for visual representation learning.  Mamba
\cite{gu2023mamba} introduces selective state spaces for linear-time
sequence modeling.  Vision Mamba \cite{zhu2024vision} and VMamba
\cite{liu2024vmamba} extend state-space modeling to visual
representation learning.  In particular, VMamba employs
two-dimensional selective scan to aggregate global spatial context from
multiple directions with linear computational complexity in the number
of spatial tokens for a fixed model configuration \cite{liu2024vmamba}.
These properties motivate investigating VMamba as a visual encoder for
AU detection, using spatially organized dense facial features to combine
local cues with broader context for AU-specific modeling.

\subsection{Structural Priors and Adaptive Guidance for AU Aggregation}

Given the dense facial features produced by visual backbones,
AU detection further requires aggregating AU-specific evidence from
facial features.  Since different AUs are associated with distinct yet partially overlapping facial regions, 
prior studies have introduced various guidance mechanisms to constrain or adaptively retrieve AU-related evidence from facial representations. 
These methods can be broadly grouped into two categories: predefined structural priors, which rely on fixed facial structures or anatomical cues, 
and adaptive learned guidance, which dynamically learns AU-specific spatial, relational, or query-based representations from data.

Predefined structural priors constrain feature learning toward
anatomically relevant regions by using fixed facial regions, landmarks,
local patches, spatial partitions, or region-of-interest (ROI) subnetworks.  DRML
\cite{zhao2016deep} partitions facial representations into predefined
local regions and learns region-specific features.  EAC-Net
\cite{li2018eac} exploits facial landmarks to enhance and crop
AU-related regions, and region adaptation
\cite{li2017action} employs ROI-specific subnetworks with
multi-label learning and temporal fusion.  These methods provide
explicit and interpretable spatial constraints, but their fixed or
landmark-anchored region definitions may be insufficient to accommodate
variations in facial morphology, expression intensity, pose, and
subject-specific AU activation patterns.

Adaptive spatial guidance improves the flexibility of AU-specific
evidence extraction by refining spatial responses from visual features.
Shao et al.~\cite{shao2018deep} jointly learn face alignment and AU
detection, using landmark-related spatial information with adaptive
attention learning to refine AU-specific attention maps.  JAA-Net
\cite{shao2021jaa} further integrates multi-scale shared features,
alignment information, global facial features, and adaptively refined
local AU features.  Prior and Adaptive Attention
\cite{shao2022facial} combines AU-specific prior masks
with learnable attention maps, allowing regional attention to be
optimized under AU-recognition supervision.  ESCDA \cite{shao2026constrained}
constrains AU-wise local self-attention using prior knowledge and
complements it with global dual-directional attention for AU-region
correlation modeling.  These methods mark a transition from rigid
structural localization toward data-driven spatial guidance, and also
show that anatomical priors and learned attention can be complementary.

Beyond spatial attention maps, adaptive AU modeling has also expanded toward learned local-region, relational, and query-based representation learning.  
Local region perception
\cite{yu2023local} extracts AU-specific local features,
models inter-AU dependencies with graph neural networks, and fuses local
and global facial information.  MDHR \cite{wang2024multi} models
multi-scale facial dynamics and hierarchically captures local and
cross-region AU relationships according to spatial distribution.  FLCM
\cite{huang2025facial} localizes AUs through feature-class directional
alignment and exploits confidence-based relation mining with temporal
sampling for AU state verification.  AQ-CSL \cite{zeng2025aq}
introduces AU-specific querying to obtain AU-specific semantic
representations and feedback querying to incorporate local structural
information.  Compared with explicitly cropping predefined facial
patches, these learned localization, relation, and query-based
formulations provide increasingly flexible mechanisms for converting
dense facial features into compact AU-specific representations through
adaptive feature interactions.

Predefined structural priors provide clear anatomical guidance but are relatively rigid. 
Adaptive attention and query-based methods are more flexible, 
but their AU-specific feature aggregation is not always anatomically constrained.  
How to directly integrate anatomical priors into AU-specific query-token
interactions while preserving adaptive evidence aggregation remains less
explored. In this work, each AU query is paired
with an AU-specific learnable spatial modulation map initialized from
anatomical region priors.  The map directly modulates query-token
attention logits before softmax, guiding each AU query to aggregate
features from relevant facial regions.

\section{Method}

\subsection{Overview}

\begin{figure*}[!t]
    \centering
    \setlength{\fboxsep}{0.5pt}
    \begin{overpic}[width=\textwidth]{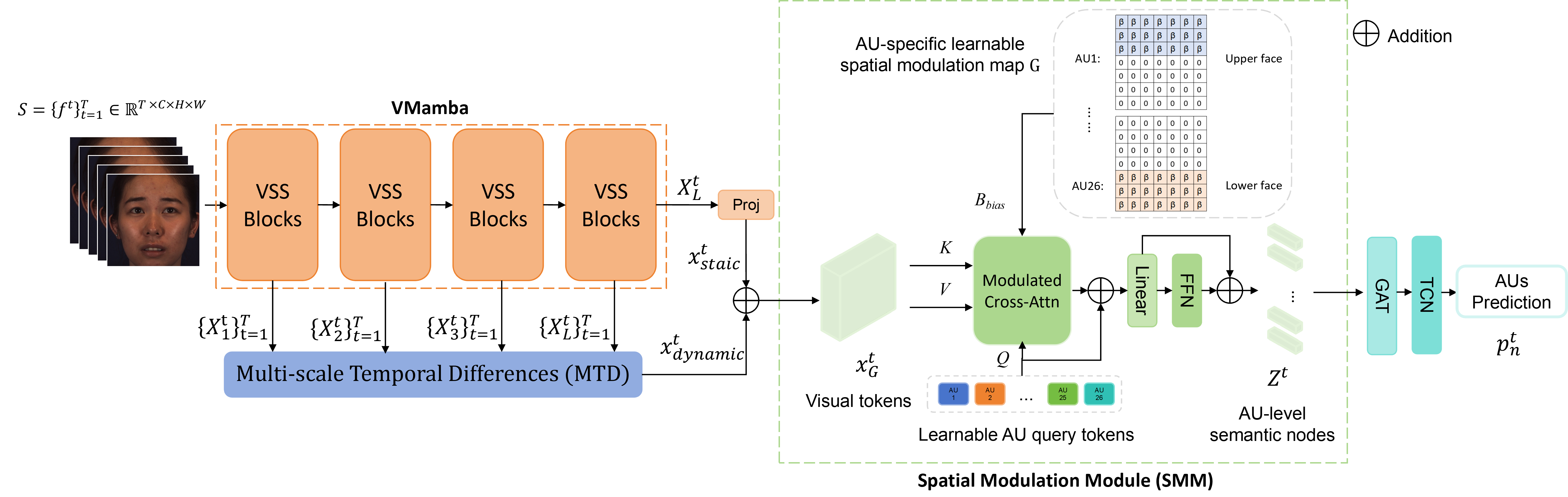}
        \put(54.8,5.7){\makebox(0,0){\colorbox{white}{\parbox{0.087\textwidth}{\centering\sffamily\fontsize{5.5}{6.1}\selectfont Dense facial\\features}}}}
        \put(81.3,4.4){\makebox(0,0){\colorbox{white}{\parbox{0.087\textwidth}{\centering\sffamily\fontsize{5.5}{6.1}\selectfont AU-specific\\representations}}}}
    \end{overpic}
    \caption{Overall architecture of VSMM.
    The model extracts static facial features with a VMamba visual encoder,
    enhances them with multi-scale temporal difference features to obtain
    dense facial features, converts them into AU-specific representations
    through spatially modulated AU-query aggregation with anatomical region
    priors, and refines the representations with relation and temporal modules
    before frame-level AU prediction.}
    \label{fig:method_overview}
\end{figure*}

The overall flow of VSMM is illustrated in Fig.~\ref{fig:method_overview} and summarized in Algorithm~\ref{alg:overall_framework}.
VMamba extracts facial features, which are combined with multi-scale temporal
differences and transformed into AU-specific representations by SMM.
Graph attention and temporal convolution then refine these representations
before frame-level AU prediction.

Given $T$ consecutive facial frames
$S=\{f^1,f^2,\ldots,f^T\}
\in\mathbb{R}^{T\times C\times H\times W}$,
each frame $f^t$ is first fed into the VMamba visual encoder to extract the
multi-scale features $\{X_l^t\}_{l=1}^{L}$. The output of the final VMamba
stage, $X_L^t$, is linearly projected to obtain the static facial features
$x_{\mathrm{static}}^t$. In parallel, the Multi-Scale Temporal Difference
(MTD) module processes the multi-scale features and produces the dynamic facial
features $x_{\mathrm{dynamic}}^t$. Their fusion yields the dense facial
features $x_G^t$.

For each frame, the Spatial Modulation Module (SMM) maps the dense facial
features $x_G^t$ to $N$ AU-specific representations, denoted by $Z^t$, where
$N$ denotes the number of target AUs. Specifically, learnable AU queries aggregate the dense facial features under the guidance of AU-specific learnable spatial modulation maps initialized from anatomical region priors.

Finally, a Graph Attention Network (GAT)~\cite{velivckovic2017graph} maps $Z^t$
to the relation-aware representations $\widetilde{Z}^t$. A Temporal
Convolutional Network (TCN)~\cite{wang2024multi} then processes these
representations, and the Similarity Calculation (SC)
strategy~\cite{luo2022learning} produces the frame-level AU prediction
collection $P$.

\begin{algorithm}[!t]
\caption{Pipeline of VSMM}
\label{alg:overall_framework}
\noindent\textbf{Input}: $T$ consecutive facial frames
$S=\{f^1,\ldots,f^T\}$.

\noindent\textbf{Output}: Frame-level predictions of $N$ AUs,
$P\in[0,1]^{T\times N}$.

\begin{algorithmic}[1]
\raggedright

\FOR{$t=1$ to $T$}
    \STATE Generate multi-scale VMamba features:
    $X_1^t,\ldots,X_L^t
    \leftarrow
    \mathcal{F}_{\mathrm{VMamba}}(f^t)$.

    \STATE Generate static facial features:
    $x_{\mathrm{static}}^t
    \leftarrow
    \operatorname{Proj}(X_L^t)$.

\ENDFOR

\STATE Generate dynamic facial features with MTD:
$\{x_{\mathrm{dynamic}}^t\}_{t=1}^{T}
\leftarrow
\mathrm{MTD}
\left(
\{X_l^t\}_{l=1,t=1}^{L,T}
\right)$.

\FOR{$t=1$ to $T$}
    \STATE Fuse the dense facial features:
    $x_G^t
    \leftarrow
    x_{\mathrm{static}}^t+x_{\mathrm{dynamic}}^t$.

    \STATE Generate AU-specific representations with SMM:
    $Z^t
    \leftarrow
    \mathrm{SMM}(x_G^t)$.
    \STATE Model inter-AU dependencies: $\widetilde{Z}^t \leftarrow \mathrm{GAT}(Z^t)$.
\ENDFOR

\STATE Generate frame-level AU predictions:
$P
\leftarrow
\mathrm{SC}
\left(
\mathrm{TCN}
\left(
\{\widetilde{Z}^t\}_{t=1}^{T}
\right)
\right)$.

\RETURN $P$.

\end{algorithmic}
\end{algorithm}

\subsection{VMamba-based Spatio-temporal Feature Extraction}
VMamba extends Mamba to two-dimensional visual tasks. Its core idea is derived from the State Space Model (SSM), a sequence modeling framework widely used in control theory and signal processing. The continuous form of an SSM can be written as:

\begin{equation}
\begin{aligned}[b]
\dot{h}(t) &= Ah(t)+Bx(t), \\
y(t) &= Ch(t)+Dx(t),
\end{aligned}
\end{equation}
where $x(t)$ denotes the input signal, $h(t)$ represents the hidden state, and $y(t)$ is the output. $A$, $B$, $C$, and $D$ are the state transition and projection parameters. After discretization, the SSM can be expressed as:

\begin{equation}
\begin{aligned}[b]
h_t &= \bar{A}h_{t-1}+\bar{B}x_t, \\
y_t &= Ch_t+Dx_t.
\end{aligned}
\end{equation}

\begin{figure}[!t]
    \centering
    \includegraphics[width=\columnwidth]{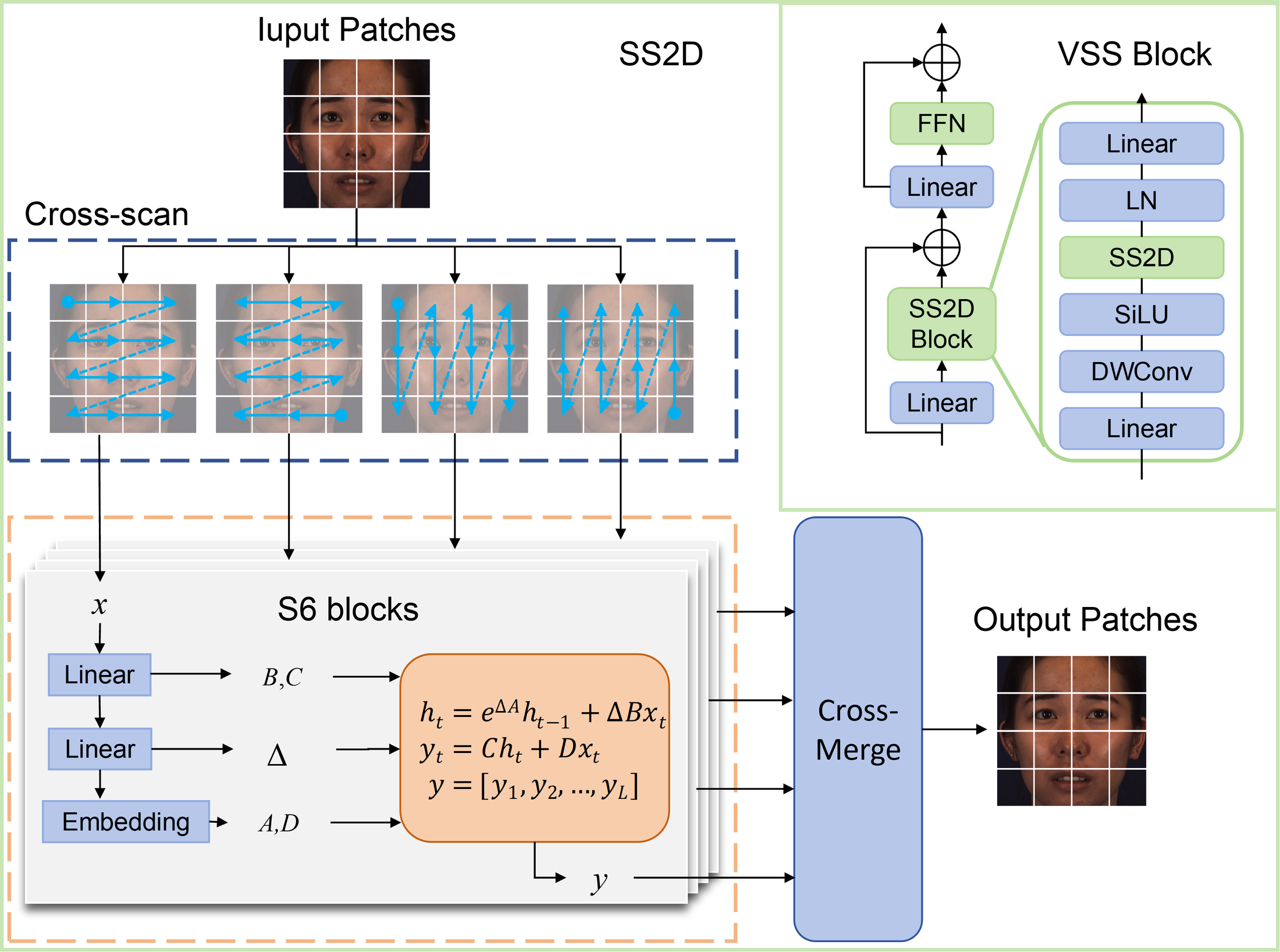}
    \caption{Illustration of the VSS block and SS2D scanning process used
    in the VMamba visual encoder.
    The module scans dense facial features along multiple directions,
    models long-range dependencies with selective state-space operations,
    and merges directional responses to preserve the two-dimensional
    facial structure.}
    \label{fig:vss_block}
\end{figure}

Based on this state space modeling framework, VMamba extends the sequence modeling capability of Mamba from one-dimensional sequences to two-dimensional visual representations.
As illustrated in Fig.~\ref{fig:vss_block}, each Visual State Space (VSS) block mainly consists of two components: a Selective Scan 2D (SS2D) module and a Feed-Forward Network (FFN).

The SS2D module first projects the input features along the channel dimension. It then applies a two-dimensional selective scanning mechanism to model the image patches. This process captures long-range dependencies across spatial locations while preserving fine-grained structural information. The FFN further performs nonlinear transformations on the channel-wise features, enhancing the model’s ability to learn facial representations related to Action Units (AUs).

The SS2D mechanism contains three main components. First, the \textbf{Cross Scan} module unfolds the two-dimensional feature map into direction-specific sequences by scanning the features along multiple spatial directions. This enables the model to capture dependencies from different perspectives. Second, the \textbf{stacked S6 blocks} serve as the core computational units of SS2D. Through selective scanning, the S6 blocks dynamically model the feature sequences. Their projection and state-update parameters are adjusted according to the input content, which improves the representation of complex facial textures and relationships among different facial regions. Finally, the \textbf{Cross Merge} module maps the scanned sequences back to the two-dimensional space and integrates the information obtained from different scanning directions. In this way, the spatial structure of the feature map is restored to produce the final output.

For each frame $f^t$, the VMamba visual encoder maps the input image into
multi-scale features that preserve spatial layout while
modeling long-range dependencies among facial regions:
\begin{equation}
    \{X_l^t\}_{l=1}^{L}
    =
    \mathcal{F}_{\mathrm{VMamba}}(f^t),
    \quad
    X_l^t\in\mathbb{R}^{H_lW_l\times C_l}.
\end{equation}
Here, $L$ denotes the number of VMamba stages, and $H_l$, $W_l$, and
$C_l$ denote the spatial size and channel dimension of the $l$-th stage
output. The final-stage feature is mapped to the hidden dimension $d$ by a
learnable linear projection to obtain the static facial features:
\begin{equation}
    x_{\mathrm{static}}^t
    =
    \operatorname{Proj}(X_L^t),
    \quad
    x_{\mathrm{static}}^t
    \in
    \mathbb{R}^{H_LW_L\times d}.
\end{equation}
Here, $\operatorname{Proj}(\cdot)$ maps the channel dimension from $C_L$ to
$d$ independently at each spatial location.
The resulting static facial features retain the spatial organization of the face
and serve as the appearance representation used by the following modules.

Following MDHR~\cite{wang2024multi}, we apply the Multi-Scale Temporal
Difference (MTD) module to the multi-scale VMamba features to capture
facial motion cues. The resulting dynamic facial feature sequence is
written as
\begin{equation}
    \{x_{\mathrm{dynamic}}^t\}_{t=1}^{T}
    =
    \operatorname{MTD}
    \left(
    \{X_l^t\}_{l=1,t=1}^{L,T}
    \right).
\end{equation}

For each frame, the dynamic facial features are added to the static facial
features to obtain the dense facial features:
\begin{equation}
    x_G^t
    =
    x_{\mathrm{static}}^t + x_{\mathrm{dynamic}}^t,
    \quad
    x_G^t\in\mathbb{R}^{H_LW_L\times d}.
\end{equation}
In this way, the dense facial features preserve static facial appearance while
injecting multi-scale temporal variation cues for subsequent AU-specific
representation generation.

\subsection{Spatial Modulation Module}
\label{subsec:smm}

The Spatial Modulation Module (SMM)
converts dense facial features into AU-specific representations through
AU-specific cross-attention. Each learnable query corresponds to an AU
category and aggregates features from relevant facial regions.
AU-specific learnable spatial modulation maps guide this aggregation by
modulating the query-token attention logits before softmax.
To generate AU-specific representations, we define a set of learnable AU queries:
\begin{equation}
Q_0=
[q_1,q_2,\ldots,q_N]^{\top}
\in
\mathbb{R}^{N\times d},
\end{equation}
where $q_n$ represents the learnable query associated with the $n$-th AU and $N$ denotes the number of target AUs. Each AU query interacts with the dense facial features through multi-head cross-attention.

For the $m$-th attention head, where $m=1,\ldots,M$, the query, key, and value representations are computed as
\begin{equation}
Q_m = Q_0 W_m^Q,
\qquad
K_m^t = x_G^t W_m^K,
\qquad
V_m^t = x_G^t W_m^V,
\end{equation}
where $W_m^Q$, $W_m^K$, and $W_m^V$ are learnable projection matrices.

To incorporate anatomical spatial guidance, we introduce AU-specific
learnable spatial modulation maps
$\mathbf{G}=\{\mathbf{G}_n\}_{n=1}^{N}$,
where $\mathbf{G}_n\in\mathbb{R}^{H_L\times W_L}$ corresponds to the
$n$-th AU.
Each map is initialized according to the anatomical region prior
associated with its AU class, as summarized in Table~\ref{tab:au_regions}.
Let $\mathcal{R}_n$ denote the height range associated with the $n$-th
AU.  The prior-guided initialization of $\mathbf{G}_n$ is defined as
\begin{equation}
\mathbf{G}_{n,\mathrm{init}}(i,j)=
\begin{cases}
\beta, & i\in\mathcal{R}_n,\\
0, & \mathrm{otherwise},
\end{cases}
\end{equation}
where $i\in\{1,\ldots,H_L\}$ and $j\in\{1,\ldots,W_L\}$ denote the
spatial indices, and $\beta$ controls the initialization strength of the
anatomical region prior.
After initialization, the maps in $\mathbf{G}$ are optimized during
end-to-end training.
The maps in $\mathbf{G}$ are reshaped and stacked to form the additive
modulation term
$B_{\mathrm{bias}}\in\mathbb{R}^{N\times H_LW_L}$, which modulates the
query-token attention logits before softmax.
\begin{table}[!t]
    \centering
\caption{Facial Regions and Height Ranges $\mathcal{R}_n$ for Different AU Classes}
    \label{tab:au_regions}
    \renewcommand{\arraystretch}{1.15}
    \begin{tabular}{l c c}
        \toprule
        \textbf{Regions} 
        & \textbf{AU Classes} 
        & \textbf{Height Range $\mathcal{R}_n$} \\
        \midrule

        \multirow{4}{*}{Upper Face}
        & 1 & \multirow{4}{*}{$\left(0 : \frac{3}{7}\right)H_L$} \\
        & 2 & \\
        & 4 & \\
        & 7 & \\
        \midrule

        \multirow{2}{*}{Middle Face}
        & 6 & \multirow{2}{*}{$\left(\frac{2}{7} : \frac{5}{7}\right)H_L$} \\
        & 9 & \\
        \midrule

        \multirow{9}{*}{Lower Face}
        & 10 & \multirow{9}{*}{$\left(\frac{4}{7} : 1\right)H_L$} \\
        & 12 & \\
        & 14 & \\
        & 15 & \\
        & 17 & \\
        & 23 & \\
        & 24 & \\
        & 25 & \\
        & 26 & \\
        \bottomrule
    \end{tabular}
\end{table}

Accordingly, the attention map of the $m$-th head is calculated as
\begin{equation}
A_m^t
=
\operatorname{Softmax}
\left(
\frac{Q_m(K_m^t)^{\top}}{\sqrt{d_h}}
+
B_{\mathrm{bias}}
\right),
\qquad
d_h=\frac{d}{M},
\end{equation}
where $d_h$ denotes the feature dimension of each attention head.
This operation can be viewed as spatially modulated cross-attention,
where $B_{\mathrm{bias}}$ adjusts the query-token attention
logits before softmax.

The AU-specific representation generated by the $m$-th head is given by
\begin{equation}
O_m^t
=
A_m^t V_m^t.
\end{equation}
The outputs from all attention heads are concatenated and projected into a unified embedding space:
\begin{equation}
Z_{\mathrm{attn}}^t
=
\operatorname{Concat}
\left(
O_1^t,\ldots,O_M^t
\right)
W^O,
\end{equation}
where $M$ denotes the number of attention heads and $W^O$ is the output projection matrix.

Finally, residual connections, layer normalization, and a feed-forward network are applied to obtain the AU-specific representations:
\begin{equation}
\widehat{Z}^t
=
\operatorname{LN}
\left(
Q_0+Z_{\mathrm{attn}}^t
\right),
\end{equation}
\begin{equation}
Z^t
=
\operatorname{LN}
\left(
\widehat{Z}^t+\operatorname{FFN}(\widehat{Z}^t)
\right),
\end{equation}
where
$Z^t=\{z_n^t\}_{n=1}^{N}\in\mathbb{R}^{N\times d}$.
Each vector $z_n^t$ is the representation associated with the $n$-th AU and is subsequently used to model inter-AU dependencies.

\subsection{Inter-AU Relation and Temporal Prediction}
\label{subsec:relation_temporal}

The SMM generates $N$ AU-specific representations for each frame,
denoted as
\begin{equation}
Z^t=\{z_n^t\}_{n=1}^{N}\in\mathbb{R}^{N\times d}.
\end{equation}

Since different AUs may exhibit meaningful dependencies due to
coordinated facial muscle movements, each AU-specific representation is
treated as a graph node, and a Graph Attention Network
(GAT) models inter-AU dependencies within each frame.
The resulting relation-aware AU representations are denoted as
\begin{equation}
\widetilde{Z}^t=\operatorname{GAT}(Z^t)\in\mathbb{R}^{N\times d}.
\end{equation}

The relation-aware AU
representations from consecutive frames are further processed by a
Temporal Convolutional Network (TCN) to capture AU-specific temporal
dynamics. The SC strategy is subsequently adopted to obtain
frame-level AU probabilities. The overall prediction process is formulated as
\begin{equation}
    P
    =
    \{p_n^t\}_{t=1,n=1}^{T,N}
    =
    \operatorname{SC}
    \left(
    \operatorname{TCN}
    \left(
    \{\widetilde{Z}^t\}_{t=1}^{T}
    \right)
    \right),
    \quad
    P\in[0,1]^{T\times N},
\end{equation}
where $p_n^t$ denotes the predicted probability of the $n$-th AU at
frame $t$.

\subsection{Loss Function}

Facial AU detection is formulated as a multi-label binary classification
task.
Since the activation distribution of different AUs is usually highly
imbalanced, most AUs remain inactive in many frames.
To alleviate the influence of class imbalance during model training, we
adopt the weighted asymmetric loss~\cite{luo2022learning}.
Given an input facial sequence with $T$ consecutive frames and $N$ target
AUs, the overall AU detection loss is defined as:
\begin{equation}
    \begin{aligned}[b]
    \mathcal{L}_{\mathrm{AU}}
    &=
    -
    \sum_{n=1}^{N}
    \sum_{t=1}^{T}
    w_n
    \Big[
    y_n^t \log(p_n^t)
    \\
    &\quad
    +
    p_n^t(1-y_n^t)
    \log(1-p_n^t)
    \Big],
    \end{aligned}
\end{equation}
where $y_n^t$ denotes the ground-truth label of the $n$-th AU at frame
$t$, $p_n^t$ is the corresponding probability in the prediction
collection $P$, and $w_n$ denotes the corresponding class weight.

\section{Experiments}

\subsection{Experimental Setup}

\subsubsection{Datasets}

We evaluate VSMM on two benchmark datasets for facial AU detection:
DISFA and BP4D.
The DISFA dataset contains 27 facial image sequences, comprising a total
of 130\,815 frames.
The subjects include 12 females and 15 males, who were asked to watch
YouTube videos during data collection.
The DISFA dataset provides annotations for 8 facial action units,
including AU1, AU2, AU4, AU6, AU9, AU12, AU25, and AU26.
The BP4D dataset contains 328 facial videos with approximately 140\,000
frames in total.
The data were collected from 23 female subjects and 18 male subjects.
Each frame in the BP4D dataset is annotated with activation labels for
12 facial action units, including AU1, AU2, AU4, AU6, AU7, AU10, AU12,
AU14, AU15, AU17, AU23, and AU24.

\subsubsection{Implementation Details}

Following existing methods, each frame is processed by face cropping and
alignment, and the facial region is resized to $224\times224$ pixels.
Subject-independent three-fold cross-validation is conducted on each
dataset, and the final experimental results are obtained by averaging
the results over the three folds.
The model is trained using the AdamW optimizer \cite{loshchilov2017decoupled}, with $\beta_1=0.9$ and
$\beta_2=0.999$.
A cosine decay learning rate schedule is adopted, with an initial
learning rate of $10^{-4}$.
The backbone network is pretrained on the ImageNet-1K dataset \cite{deng2009imagenet}.
All experiments are implemented based on the open-source deep learning
framework PyTorch and conducted on an NVIDIA RTX 4090 graphics processing unit (GPU).

\subsubsection{Evaluation Metrics}

For AU detection, we evaluate model performance using the F1-score,
which is defined as the harmonic mean of precision and recall:
\begin{equation}
    F1
    =
    \frac{
        2\times\mathrm{Precision}\times\mathrm{Recall}
    }{
        \mathrm{Precision}+\mathrm{Recall}
    }.
\end{equation}
The F1-score is suitable for evaluating classification performance on
imbalanced datasets because it takes the trade-off between precision and
recall into account.
The reported average F1 is the macro average over all evaluated AUs.

\subsection{Comparison With State-of-the-Art Methods}

Table~\ref{tab:disfa_existing_per_au} and
Table~\ref{tab:bp4d_existing_per_au} summarize the per-AU F1-score
comparison of existing methods on DISFA and BP4D, respectively.
The compared methods cover several representative categories discussed
in the related work.
Region-based and attention-based methods, including JAA-Net
\cite{shao2021jaa}, AAR \cite{shao2023facial}, AC$^{2}$D
\cite{shao2025facial}, and AU-Net \cite{yang2023toward}, improve AU
detection by localizing or attending to AU-related facial regions.
Relation-based and temporal-modeling methods, including ME-GraphAU
\cite{luo2022learning}, SACL \cite{liu2024multi}, MDHR
\cite{wang2024multi}, and FAME \cite{shi2026fame}, enhance AU
representations by exploiting AU dependencies, hierarchical relations,
or facial dynamics.
Recent token-based, semantic-guided, and generalization-oriented methods,
including AU-TTT \cite{xing2025ttt}, AUFormer
\cite{yuan2024auformer}, MGFER \cite{yuan2026multi}, HiVA
\cite{li2026hierarchical}, FLCM \cite{huang2025facial}, and ESCDA
\cite{shao2026constrained}, further explore token-based visual modeling,
semantic guidance, localization, or robust attention learning.

\begin{table*}[!t]
\centering
\caption{F1-Frame Results for 8 Evaluated AUs on DISFA. The Results of Previous Methods Are Reported in Original Papers}
\label{tab:disfa_existing_per_au}
\footnotesize
\setlength{\tabcolsep}{4pt}
\renewcommand{\arraystretch}{1.05}
\begin{tabular*}{\textwidth}{@{\extracolsep{\fill}}lccccccccc@{}}
\toprule
\multirow{2}{*}{Method}
& \multicolumn{8}{c}{AU}
& \multirow{2}{*}{Avg.} \\
\cmidrule(lr){2-9}
& 1 & 2 & 4 & 6 & 9 & 12 & 25 & 26 & \\
\midrule
JAA-Net \cite{shao2021jaa} & 62.4 & 60.7 & 67.1 & 41.1 & 45.1 & 73.5 & 90.9 & 67.4 & 63.5 \\
ME-GraphAU \cite{luo2022learning} & 54.6 & 47.1 & 72.9 & 54.0 & 55.7 & 76.7 & 91.1 & 53.0 & 63.1 \\
AAR \cite{shao2023facial} & 62.4 & 53.6 & 71.5 & 39.0 & 48.8 & 76.1 & 91.3 & {\bfseries 70.6} & 64.2 \\
SACL \cite{liu2024multi} & 62.0 & 65.7 & 74.5 & 53.2 & 43.1 & 76.9 & {\bfseries 95.6} & 53.1 & 65.5 \\
AC$^{2}$D \cite{shao2025facial} & 57.8 & 59.2 & 70.1 & 50.1 & 54.4 & 75.1 & 90.3 & 66.2 & 65.4 \\
AU-Net \cite{yang2023toward} & 60.3 & 59.1 & 69.8 & 48.4 & 53.0 & 79.7 & 93.5 & 64.7 & 66.1 \\
MDHR \cite{wang2024multi} & 65.4 & 60.2 & 75.2 & 50.2 & 52.4 & 74.3 & 93.7 & 58.2 & 66.2 \\
AU-TTT \cite{xing2025ttt} & -- & -- & -- & -- & -- & -- & -- & -- & 66.4 \\
AUFormer \cite{yuan2024auformer} & -- & -- & -- & -- & -- & -- & -- & -- & 66.4 \\
MGFER \cite{yuan2026multi} & 62.1 & 60.9 & 72.2 & 51.4 & 59.3 & 74.8 & 92.0 & 65.3 & 67.3 \\
HiVA \cite{li2026hierarchical} & 60.6 & 58.4 & 75.4 & 51.0 & {\bfseries 61.2} & 74.8 & 93.9 & 63.8 & 67.4 \\
FAME-async \cite{shi2026fame} & 60.0 & 65.2 & 69.7 & {\bfseries59.8} & 52.0 & 78.4 & 88.3 & 66.1 & 67.4 \\
FLCM \cite{huang2025facial} & 59.3 & 62.1 & 73.7 & 55.3 & 56.3 & 79.1 & 93.9 & 62.4 & 67.8 \\
ESCDA \cite{shao2026constrained} & 65.3 & {\bfseries 66.7} & 72.1 & 56.4 & 55.1 & 77.6 & 94.9 & 68.6 & 69.6 \\
\midrule
\textbf{Ours} &{\bfseries 66.2}& 64.7 & {\bfseries 78.6} & 58.2 & 48.9 & {\bfseries 80.0} & 94.0 & 67.2 & {\bfseries 69.7} \\
\bottomrule
\end{tabular*}
\end{table*}

As shown in Table~\ref{tab:disfa_existing_per_au}, VSMM
achieves a state-of-the-art average F1-score of $69.7\%$ on DISFA.
It improves over JAA-Net, AAR, AC$^{2}$D, and AU-Net
by $6.2$, $5.5$, $4.3$, and $3.6$ percentage
points, respectively.
It also outperforms ME-GraphAU, SACL, MDHR, and FAME
by $6.6$, $4.2$, $3.5$, and $2.3$ percentage
points, respectively.
VSMM also improves over AU-TTT, AUFormer, MGFER, HiVA, FLCM, and ESCDA
by $3.3$, $3.3$, $2.4$, $2.3$, $1.9$, and $0.1$
percentage points, respectively.

\begin{table*}[!t]
\centering
\caption{F1-Frame Results for 12 Evaluated AUs on BP4D. The Results of Previous Methods Are Reported in Original Papers}
\label{tab:bp4d_existing_per_au}
\setlength{\tabcolsep}{4pt}
\footnotesize
\renewcommand{\arraystretch}{1.05}
\begin{tabular*}{\textwidth}{@{\extracolsep{\fill}}lccccccccccccc@{}}
\toprule
\multirow{2}{*}{Method}
& \multicolumn{12}{c}{AU}
& \multirow{2}{*}{Avg.} \\
\cmidrule(lr){2-13}
& 1 & 2 & 4 & 6 & 7 & 10 & 12 & 14 & 15 & 17 & 23 & 24 & \\
\midrule
JAA-Net \cite{shao2021jaa} & 53.8 & 47.8 & 58.2 & 78.5 & 75.8 & 82.7 & 88.2 & 63.7 & 43.3 & 61.8 & 45.6 & 49.9 & 62.4 \\
AAR \cite{shao2023facial} & 53.2 & 47.7 & 56.7 & 75.9 & 79.1 & 82.9 & 88.6 & 60.5 & 51.5 & 61.9 & 51.0 & 56.8 & 63.8 \\
AC$^{2}$D \cite{shao2025facial} & 54.2 & 54.7 & 56.5 & 77.0 & 76.2 & 84.0 & 89.0 & 63.6 & 54.8 & 63.6 & 46.5 & 54.8 & 64.6 \\
AU-Net \cite{yang2023toward} & 58.0 & 48.2 & 62.4 & 76.4 & 77.6 & 83.4 & 88.5 & 63.3 & 52.0 & 65.5 & 52.1 & 52.3 & 65.0 \\
ME-GraphAU \cite{luo2022learning} & 52.7 & 44.3 & 60.9 & 79.9 & 80.1 & 85.3 & {\bfseries 89.2} & 69.4 & 55.4 & 64.4 & 49.8 & 55.1 & 65.5 \\
ESCDA \cite{shao2026constrained}& 56.5 & 44.5 & 59.6 & 79.4 & 77.4 & 84.7 & 88.7 & 64.9 & 57.0 & 65.0 & 52.5 & 55.6 & 65.5 \\
SACL \cite{liu2024multi} & 57.8 & 48.8 & 59.4 & 79.1 & 78.8 & 84.0 & 88.2 & 65.2 & 56.1 & 63.8 & 50.8 & 55.2 & 65.6 \\
AU-TTT \cite{xing2025ttt} & -- & -- & -- & -- & -- & -- & -- & -- & -- & -- & -- & -- & 65.6 \\
AUFormer \cite{yuan2024auformer} & -- & -- & -- & -- & -- & -- & -- & -- & -- & -- & -- & -- & 66.2 \\
MDHR \cite{wang2024multi} & 58.3 & 50.9 & 58.9 & 78.4 & 80.3 & 84.9 & 88.2 & 69.5 & 56.0 & 65.5 & 49.5 & 59.3 & 66.6 \\
MGFER \cite{yuan2026multi} & 55.8 & {\bfseries 54.9} & {\bfseries 64.9} & 79.2 & 78.7 & 83.0 & 88.1 & 67.0 & 52.1 & 63.5 & 50.6 & 55.5 & 66.1 \\
HiVA \cite{li2026hierarchical} & 54.3 & 49.7 & 63.3 & 79.3 & 79.8 & 84.5 & 88.8 & 68.5 & 57.0 & 62.6 & {\bfseries 53.1} & 56.8 & 66.5 \\
FAME-async \cite{shi2026fame} & 57.6 & 52.6 & 64.5 & 80.5 & {\bfseries 81.7} & 84.6 & 87.9 & 69.6 & 55.1 & {\bfseries 66.6} & 48.8 & {\bfseries 61.2} & 67.6 \\
FLCM \cite{huang2025facial} & {\bfseries 60.6} & 50.3 & 64.2 & {\bfseries 80.7} & 80.5 & 85.9 & 88.6 & 68.0 & {\bfseries 57.3} & 63.4 & 52.0 & 60.5 & 67.7 \\
\midrule
\textbf{Ours} & 60.3 & 53.5 & 64.6 & 80.0 & 79.9 & {\bfseries 86.0} & 89.1 & {\bfseries 70.1} & 56.9 & 62.7 & 52.2 & 58.8& {\bfseries 67.8} \\
\bottomrule
\end{tabular*}
\end{table*}

On BP4D, VSMM achieves a state-of-the-art average F1-score of $67.8\%$
(Table~\ref{tab:bp4d_existing_per_au}). It surpasses
JAA-Net, AAR, AC$^{2}$D, and AU-Net by $5.4$, $4.0$,
$3.2$, and $2.8$ percentage points, respectively.
The gains over ME-GraphAU, SACL, MDHR, and FAME
are $2.3$, $2.2$, $1.2$, and $0.2$ percentage
points, respectively.
VSMM also outperforms AUFormer, MGFER, HiVA, and
FLCM by $1.6$, $1.7$, $1.3$, and $0.1$
percentage points, respectively.

The per-AU results further show that VSMM performs competitively
across both upper-face and lower-face AUs.
On DISFA, it ranks within the top three for 5 out of 8 AUs,
including AU1, AU4, AU6, AU12, and AU25, and obtains the best scores
on AU1, AU4, and AU12.
On BP4D, it ranks within the top three for 8 out of 12 AUs,
including AU1, AU2, AU4, AU6, AU10, AU12, AU14, and AU23, and obtains
the best scores on AU10 and AU14.
These results demonstrate the effectiveness of VSMM for facial AU detection
on both datasets. The following ablations examine the contributions of
the visual encoder and SMM.

\subsection{Ablation Study}

We conduct ablation studies on the BP4D dataset to validate the
contribution of each component in the proposed framework.
Unless otherwise specified, VMamba~\cite{liu2024vmamba} is used as the backbone and the
average F1-score over the 12 evaluated AUs is reported.

\begin{table*}[!t]
\centering
\caption{Ablation Studies of Different Components on BP4D.
SMM denotes the Spatial Modulation Module}
\label{tab:ablation_results}
\footnotesize
\setlength{\tabcolsep}{7pt}
\begin{tabular}{cccccc}
\toprule
VMamba & MTD & SMM & GAT & TCN & F1-score \\
\midrule
$\checkmark$ &  &  &  &  & 64.5 \\
$\checkmark$ & $\checkmark$ &  &  &  & 66.2 \\
$\checkmark$ &  & $\checkmark$ &  &  & 66.3 \\
$\checkmark$ & $\checkmark$ & $\checkmark$ &  &  & 66.7 \\
$\checkmark$ & $\checkmark$ & $\checkmark$ &  & $\checkmark$ & 67.0 \\
$\checkmark$ & $\checkmark$ & $\checkmark$ & $\checkmark$ &  & 67.1 \\
$\checkmark$ & $\checkmark$ & $\checkmark$ & $\checkmark$ & $\checkmark$ & {\bfseries67.8} \\
\bottomrule
\end{tabular}
\end{table*}

\textbf{Contribution of each component.}
Table~\ref{tab:ablation_results} evaluates the impact of progressively
introducing the main components of the proposed framework.\ Here, SMM denotes the Spatial Modulation Module that transforms dense
facial features into AU-specific representations.
Using VMamba alone produces an average F1-score of $64.5\%$.
Introducing the multi-scale temporal difference module increases the
F1-score to $66.2\%$, showing that temporal difference cues provide
useful complementary information for AU detection.
Adding SMM to the VMamba backbone raises the F1-score to $66.3\%$,
supporting its role in transforming dense facial features into
AU-specific representations for detection.
When MTD and SMM are combined, the F1-score reaches $66.7\%$,
suggesting that dynamic facial cues and AU-specific feature aggregation
are complementary.
The relation and temporal refinement modules further improve the
performance to $67.1\%$ and $67.0\%$, respectively, and the complete
model achieves the best average F1-score of $67.8\%$.
These results support the contribution of SMM. MTD provides facial motion
cues, while GAT and TCN model inter-AU dependencies and AU-specific
temporal dynamics, respectively.

\begin{table}[!t]
\centering
\caption{Backbone Comparison Under the Backbone-Only and Full VSMM
Settings on BP4D. Results are average F1-scores (\%)}
\label{tab:backbone_ablation_results}
\small
\setlength{\tabcolsep}{5pt}
\begin{tabular}{lcc}
\toprule
Backbone & Backbone-Only & Full VSMM \\
\midrule
ResNet-50 & 63.3 & 66.7 \\
Swin Transformer & 63.9 & 66.8 \\
VMamba & {\bfseries 64.5} & {\bfseries 67.8} \\
\bottomrule
\end{tabular}
\end{table}

\textbf{Effect of different backbones.}
Table~\ref{tab:backbone_ablation_results} compares the average F1-scores
of different backbones under the backbone-only and full VSMM settings.
In the backbone-only setting, each variant uses its backbone followed by the same
frame-level AU classifier, without adding MTD, SMM, GAT, or TCN.
This setting is used to isolate the representation ability of the
backbone itself.
VMamba achieves a higher average F1-score than ResNet-50~\cite{he2016deep} and Swin
Transformer~\cite{liu2021swin} in the backbone-only setting. This result supports its use
as the visual encoder for facial AU detection.

In the full VSMM setting, all models use the same MTD, SMM, GAT, and TCN
modules, so the
comparison evaluates whether the backbone remains effective when it is
coupled with the proposed AU-specific representation generation and refinement
pipeline.
ResNet-50 and Swin Transformer achieve $66.7\%$ and $66.8\%$,
respectively, while VMamba achieves the highest average F1-score of
$67.8\%$. This result supports using VMamba
together with SMM to transform dense facial features into AU-specific
representations.

\begin{table}[!t]
\centering
\caption{Effect of SS2D Scan Range in VSMM on BP4D.
Stage entries specify square window side lengths in feature-map positions;
``Full'' denotes unrestricted scanning within that stage.
Results are average F1-scores (\%)}
\label{tab:scan_range_ablation_results}
\scriptsize
\setlength{\tabcolsep}{4pt}
\begin{tabular}{lccccc}
\toprule
\multirow{2}{*}{Scan Range} & \multicolumn{4}{c}{Stage} & \multirow{2}{*}{Avg.} \\
\cmidrule(lr){2-5}
& 1 & 2 & 3 & 4 & \\
\midrule
Small-window & 7 & 7 & 7 & Full & 67.1 \\
Large-window & 14 & 14 & Full & Full & 67.4 \\
Full-map & Full & Full & Full & Full & {\bfseries 67.8} \\
\bottomrule
\end{tabular}
\end{table}

\textbf{Effect of SS2D scan range.}
Table~\ref{tab:scan_range_ablation_results} examines the effect of
restricting the SS2D scan range in the VSMM framework.
The small-window setting uses $7\times7$ windows in the first three
VMamba stages, while the large-window setting uses $14\times14$ windows
in the first two stages and unrestricted scanning in the remaining
stages. The original full-map setting uses unrestricted scanning at
every stage. All three settings retain full-map scanning in the final
stage.
The small-window and large-window settings achieve average F1-scores
of $67.1\%$ and $67.4\%$, respectively, compared with $67.8\%$ for
full-map scanning. The full-map setting improves over the two restricted
settings by $0.7$ and $0.4$ percentage points, respectively.
These results support the benefit of allowing SS2D to integrate spatial
context beyond local windows in the early and intermediate stages for
AU detection. This comparison restricts the scan range rather than
removing all long-range information exchange, since later full-map
scanning and other operations can still propagate information across
regions.

\begin{table}[!t]
\centering
\caption{Effect of SS2D Scanning Patterns in VSMM on BP4D.
Results are average F1-scores (\%)}
\label{tab:scan_pattern_ablation_results}
\small
\setlength{\tabcolsep}{8pt}
\begin{tabular}{lc}
\toprule
Scanning Pattern & Avg. \\
\midrule
Unidi-Scan & 66.9 \\
Bidi-Scan & 67.3 \\
Cascade-Scan & 67.1 \\
Cross-Scan & {\bfseries 67.8} \\
\bottomrule
\end{tabular}
\end{table}

\begin{figure*}[!t]
\centering
\begin{minipage}[t]{0.24\textwidth}
    \centering
    \includegraphics[width=\linewidth]{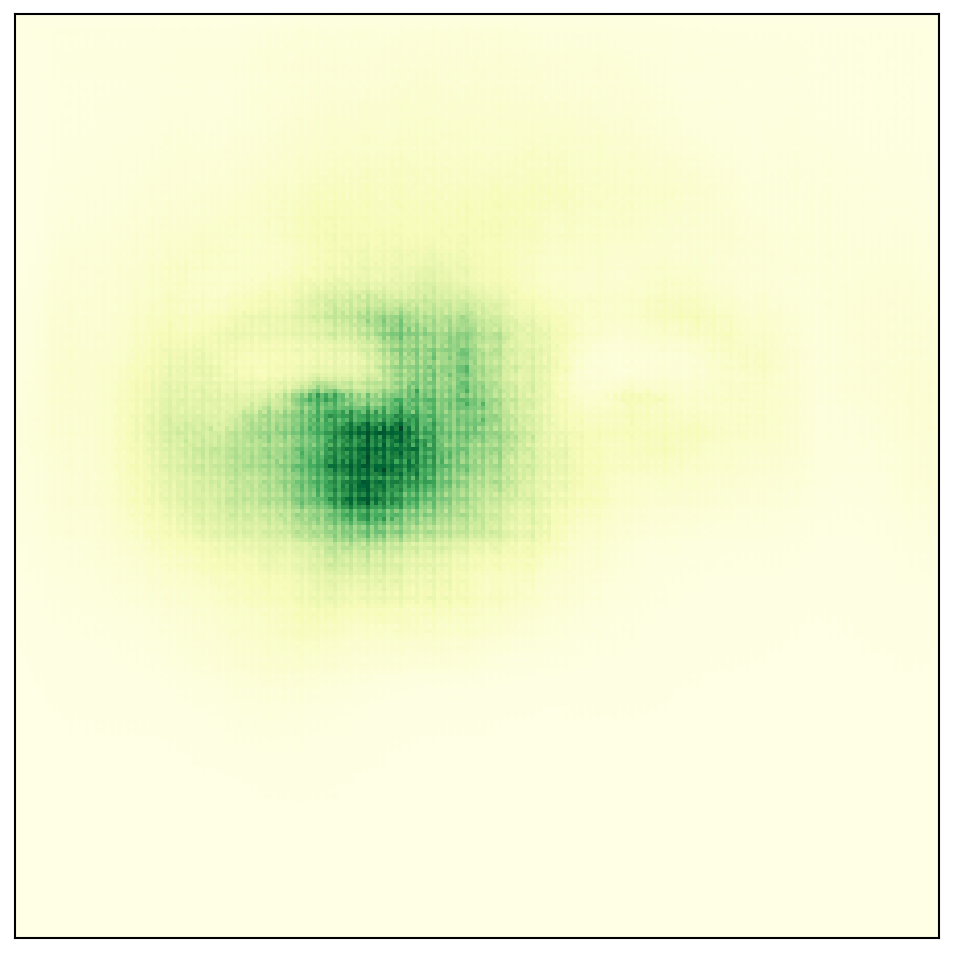}\\
    \small (a) Unidi-Scan
\end{minipage}\hfill
\begin{minipage}[t]{0.24\textwidth}
    \centering
    \includegraphics[width=\linewidth]{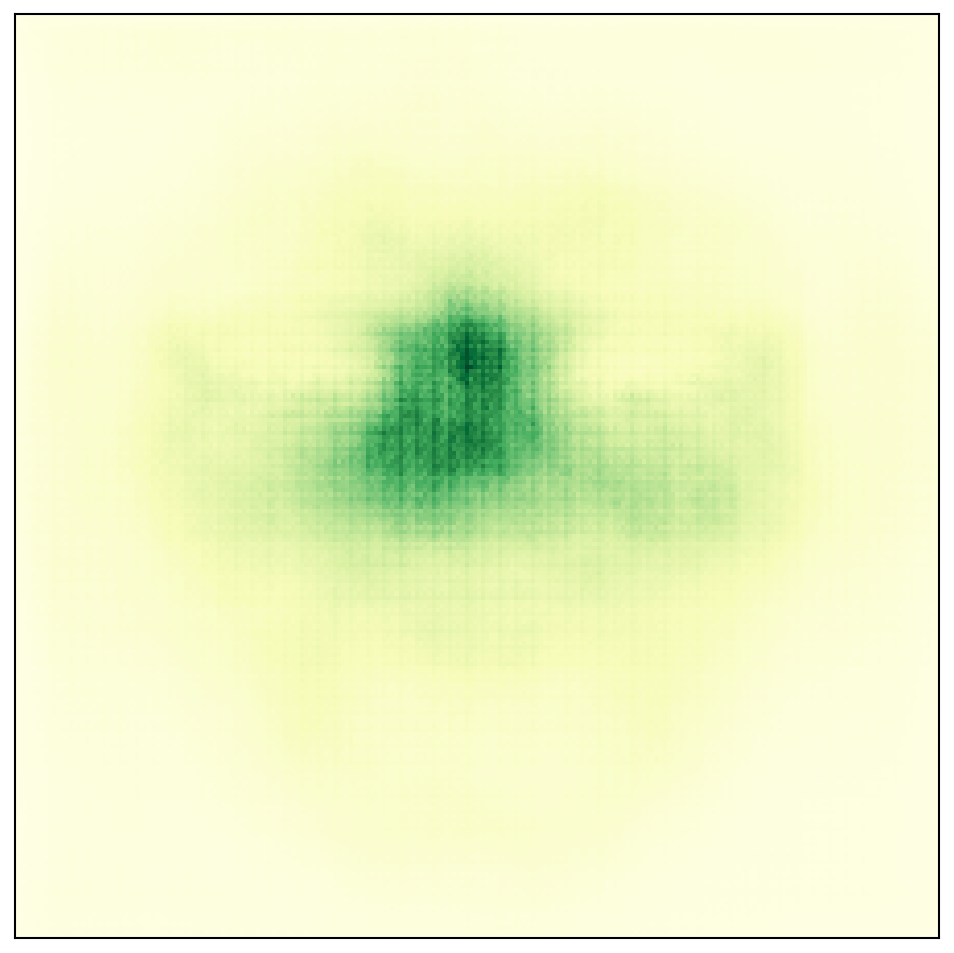}\\
    \small (b) Bidi-Scan
\end{minipage}\hfill
\begin{minipage}[t]{0.24\textwidth}
    \centering
    \includegraphics[width=\linewidth]{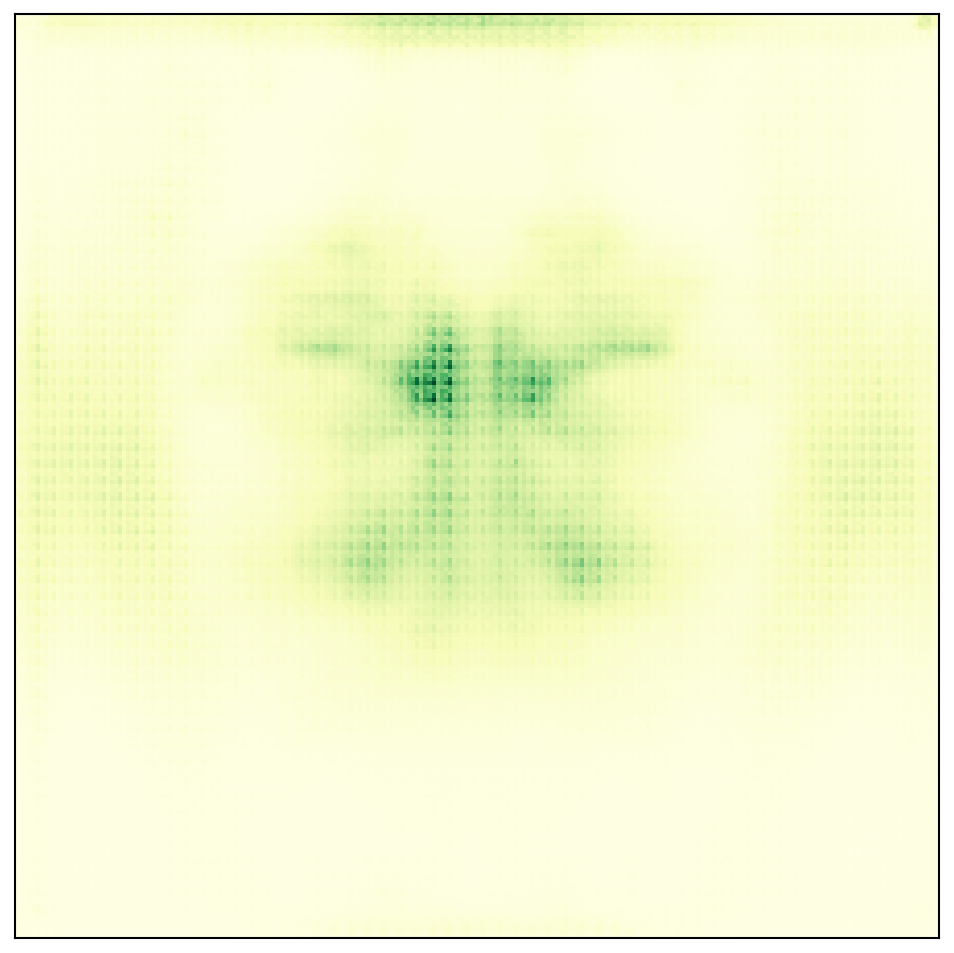}\\
    \small (c) Cascade-Scan
\end{minipage}\hfill
\begin{minipage}[t]{0.24\textwidth}
    \centering
    \includegraphics[width=\linewidth]{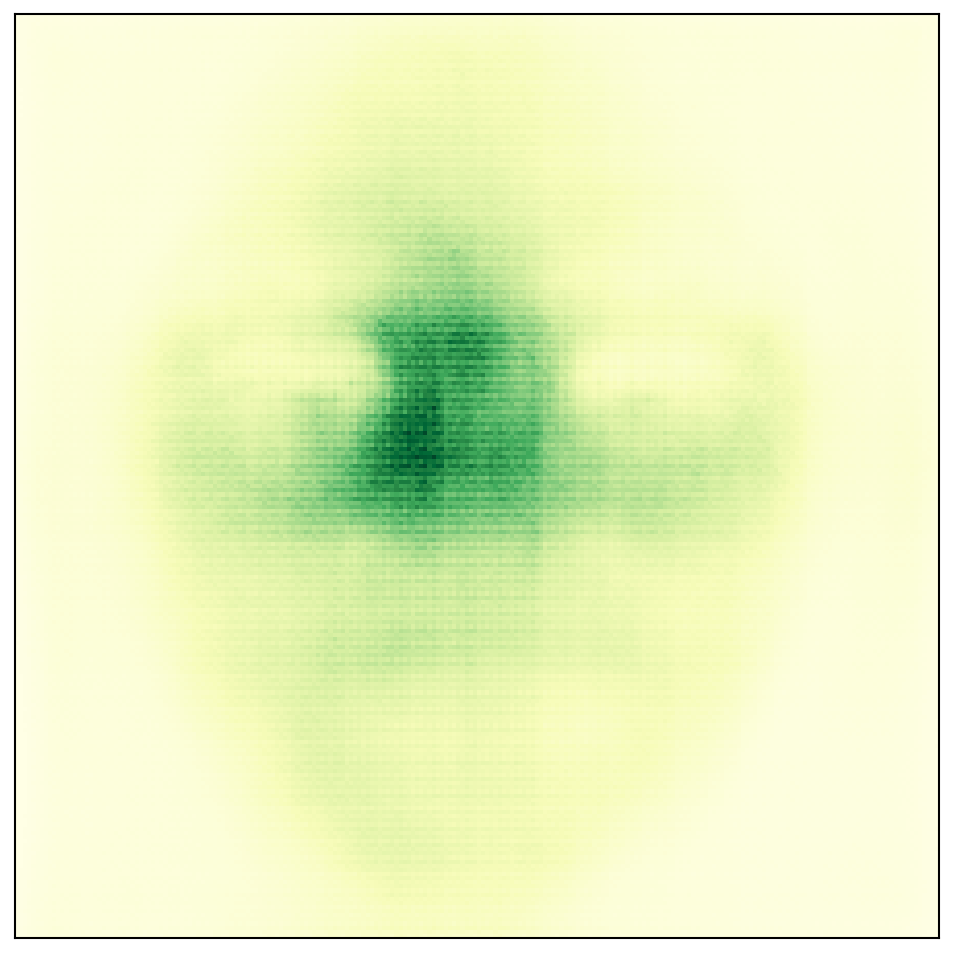}\\
    \small (d) Cross-Scan
\end{minipage}
\caption{Effective receptive field (ERF) visualizations for the four SS2D
scanning patterns. The maps provide a qualitative comparison of their
spatial response distributions, complementing the AU detection results
in Table~\ref{tab:scan_pattern_ablation_results}.}
\label{fig:scan_erf}
\end{figure*}

\textbf{Effect of SS2D scanning patterns.}
Table~\ref{tab:scan_pattern_ablation_results} shows that Cross-Scan
achieves the highest average F1-score ($67.8\%$) among the four
scanning patterns under the evaluated setting.
Fig.~\ref{fig:scan_erf} complements this comparison with effective
receptive field (ERF) visualizations. The Cross-Scan map shows responses
extending from the central region along both spatial axes, illustrating
its use of spatial context beyond the central region. These maps
characterize spatial response patterns rather than directly measuring
AU detection performance.

\begin{table}[!t]
\centering
\caption{Ablation Studies of Model Complexity}
\label{tab:complexity_ablation_results}
\scriptsize
\setlength{\tabcolsep}{5pt}
\begin{tabular}{l l c c}
\toprule
Setting & Backbone & Params (M) & FLOPs (G) \\
\midrule
\multirow{3}{*}{Backbone only}
& ResNet-50 & 24.56 & 66.93 \\
& Swin Transformer & 87.21 & 243.11 \\
& VMamba & 81.45 & 224.35 \\
\midrule
\multirow{3}{*}{Full VSMM}
& ResNet-50 & 92.13 & 115.10 \\
& Swin Transformer & 106.99 & 256.12 \\
& VMamba & 101.23 & 237.36 \\
\bottomrule
\end{tabular}
\end{table}

\textbf{Model complexity.}
Table~\ref{tab:complexity_ablation_results} reports the parameter
counts and floating-point operations (FLOPs) of different backbone choices under both the
backbone-only setting and the full VSMM setting.
Compared with Swin Transformer, VMamba uses fewer parameters and FLOPs
in both settings, while achieving stronger AU detection performance.
This result suggests that VMamba provides a favorable trade-off between
AU detection F1-score and computational complexity for dense facial feature
modeling.

\begin{table}[!t]
\centering
\caption{Ablation Studies of AU-Specific Spatial Modulation
Maps in SMM on BP4D. Results are average F1-scores (\%)}
\label{tab:qst_ablation_results}
\scriptsize
\setlength{\tabcolsep}{5pt}
\begin{tabular}{lcc}
\toprule
Setting & $\beta$ & F1-score \\
\midrule
w/o Mod. & -- & 66.7 \\
\midrule
\multirow{4}{*}{Frozen Prior}
& 1 & 67.0 \\
& 1.5 & 67.2 \\
& 2 & 67.5 \\
& 2.5 & 67.1 \\
\midrule
\multirow{4}{*}{Learnable Prior}
& 1 & 67.2 \\
& 1.5 & 67.3 \\
& 2 & {\bfseries 67.8} \\
& 2.5 & 67.3 \\
\bottomrule
\end{tabular}
\end{table}

\textbf{Effect of AU-specific spatial modulation.}
Table~\ref{tab:qst_ablation_results} further examines the internal
design of SMM.
Removing $B_{\mathrm{bias}}$ gives an average F1-score of
$66.7\%$. With frozen prior-initialized maps, the scores are $67.0\%$,
$67.2\%$, $67.5\%$, and $67.1\%$ for $\beta=1$, $1.5$, $2$, and $2.5$,
respectively. These improvements suggest that anatomical spatial priors
provide useful guidance for query-token aggregation even without adaptive
updating.
Learning the maps end-to-end increases the corresponding scores to
$67.2\%$, $67.3\%$, $67.8\%$, and $67.3\%$, respectively, outperforming
the frozen setting at every tested value of $\beta$.
The best result is achieved with learnable maps at $\beta=2$, improving
over the setting without modulation by $1.1$ percentage points and the
frozen setting at the same $\beta$ by $0.3$ percentage points.
Both frozen and learnable maps perform best at $\beta=2$ among the tested
values. These results support combining anatomical prior initialization
with adaptive spatial modulation, and we use learnable maps with
$\beta=2$ as the default setting.

\begin{figure*}[!t]
\centering
\setlength{\tabcolsep}{0.6pt}
\renewcommand{\arraystretch}{1.1}
\def\visimg#1{%
    \IfFileExists{#1}{%
        \raisebox{-.5\height}{\includegraphics[width=0.060\linewidth]{#1}}\rule[-0.030\linewidth]{0pt}{0.060\linewidth}%
    }{%
        \raisebox{-.5\height}{\fbox{\rule{0pt}{0.042\linewidth}\rule{0.055\linewidth}{0pt}}}\rule[-0.030\linewidth]{0pt}{0.060\linewidth}%
    }%
}
\resizebox{\textwidth}{!}{%
\scriptsize
\begin{tabular}{@{}c cccccccccccc c@{}}
&
\visimg{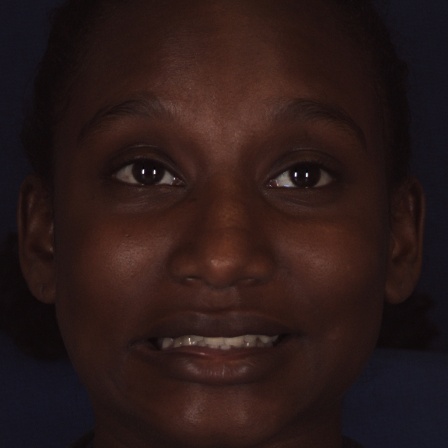}
&
\visimg{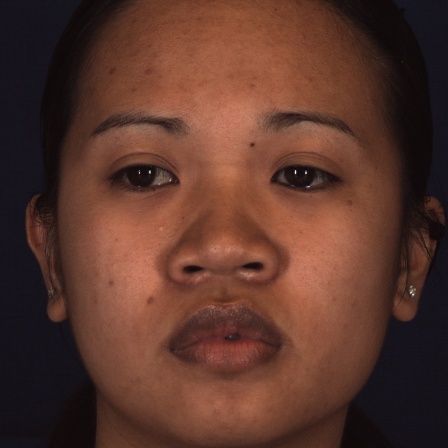}
&
\visimg{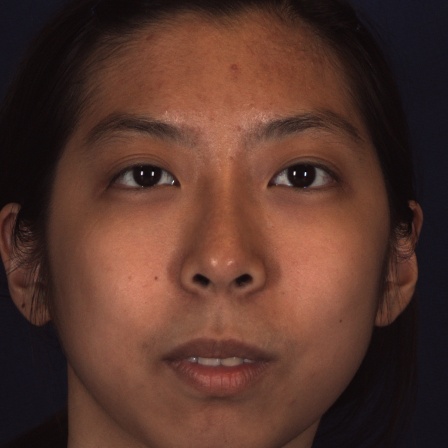}
&
\visimg{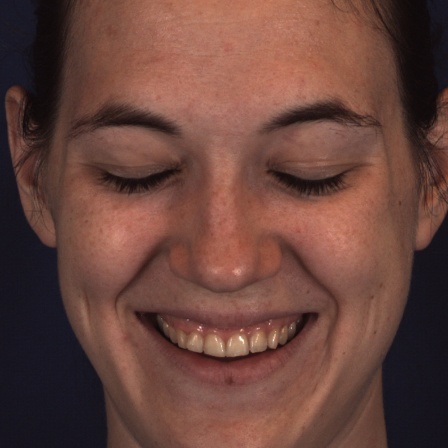}
&
\visimg{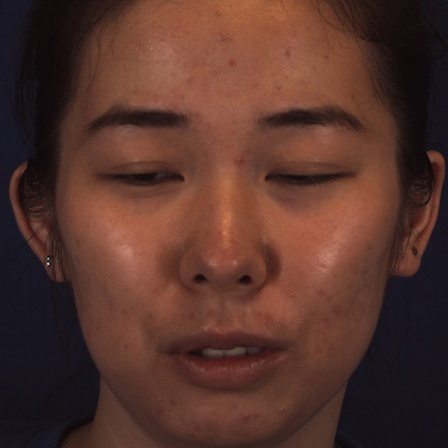}
&
\visimg{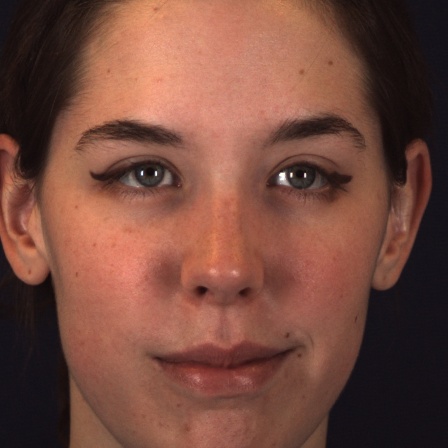}
&
\visimg{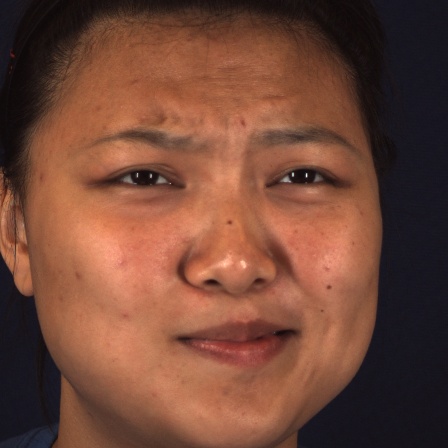}
&
\visimg{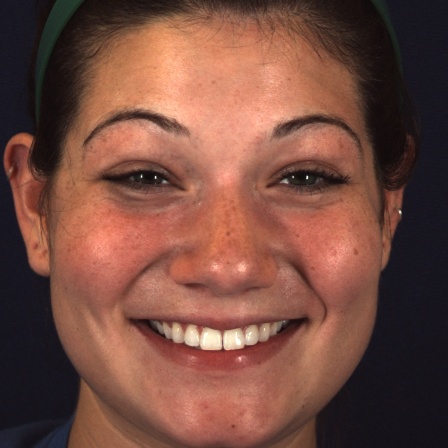}
&
\visimg{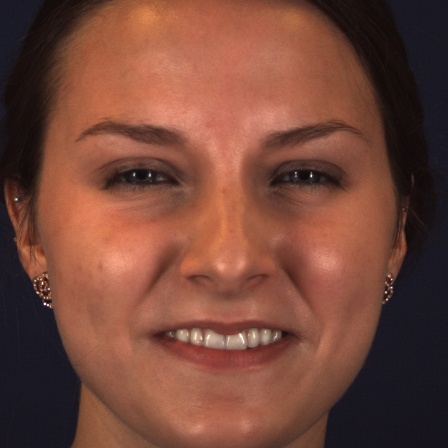}
&
\visimg{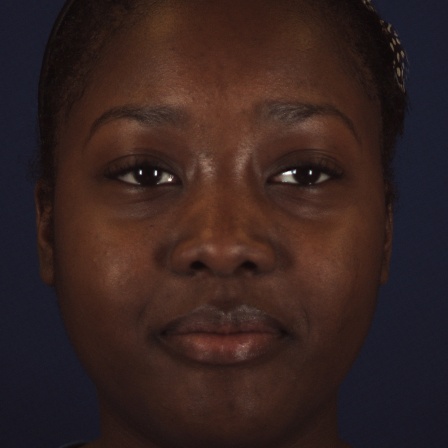}
&
\visimg{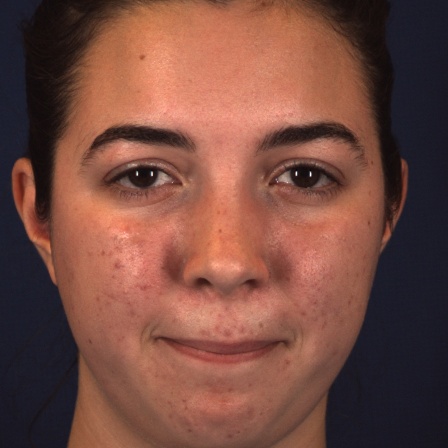}
&
\visimg{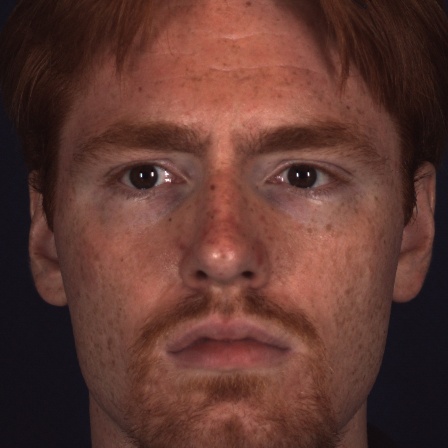}
&

\\[5.5mm]
{\shortstack{w/o\\Mod.}}
&
\visimg{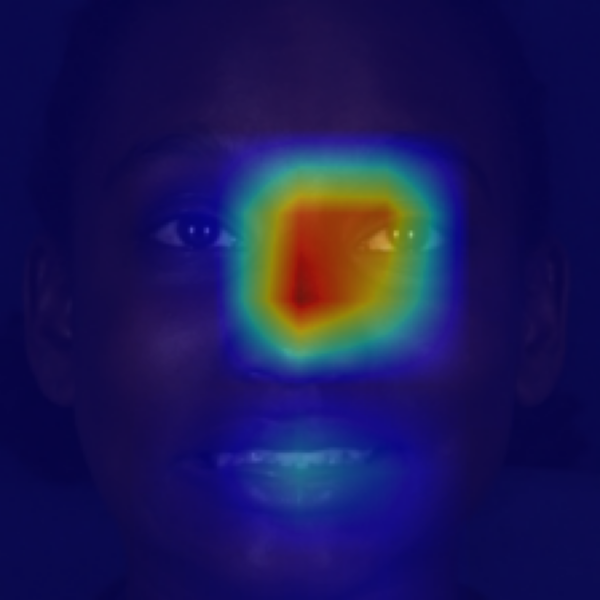}
&
\visimg{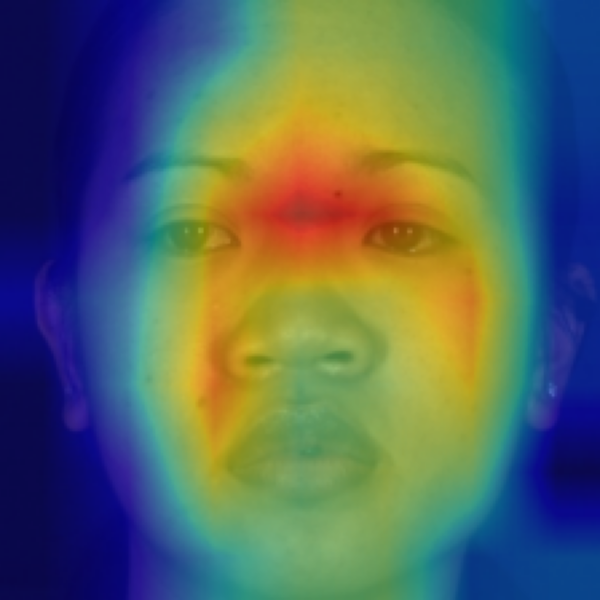}
&
\visimg{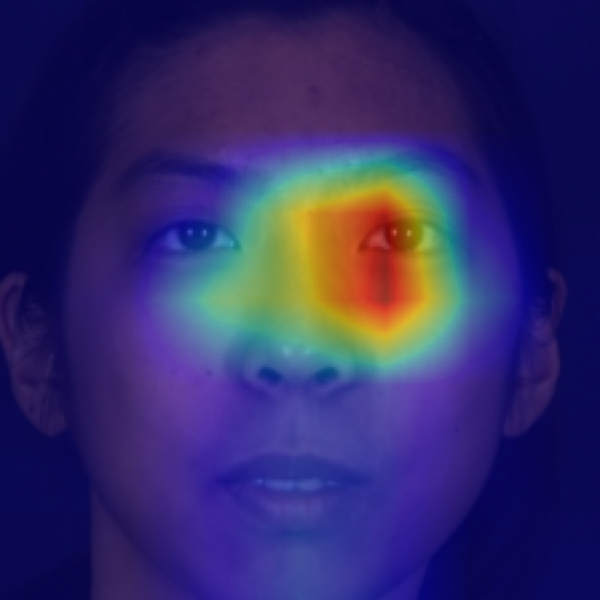}
&
\visimg{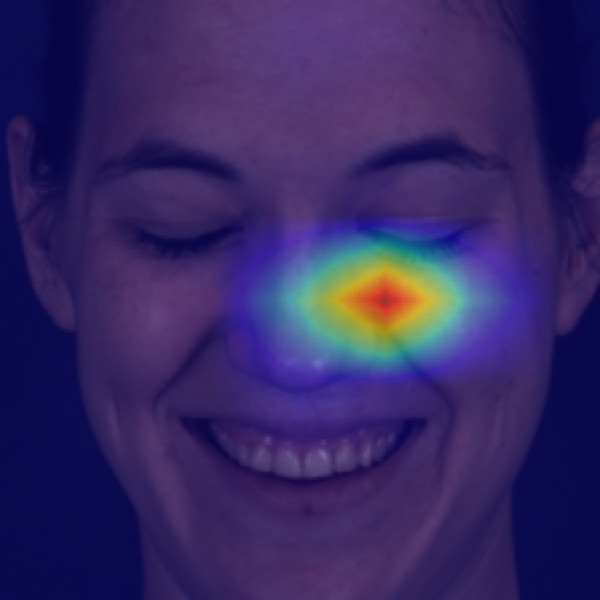}
&
\visimg{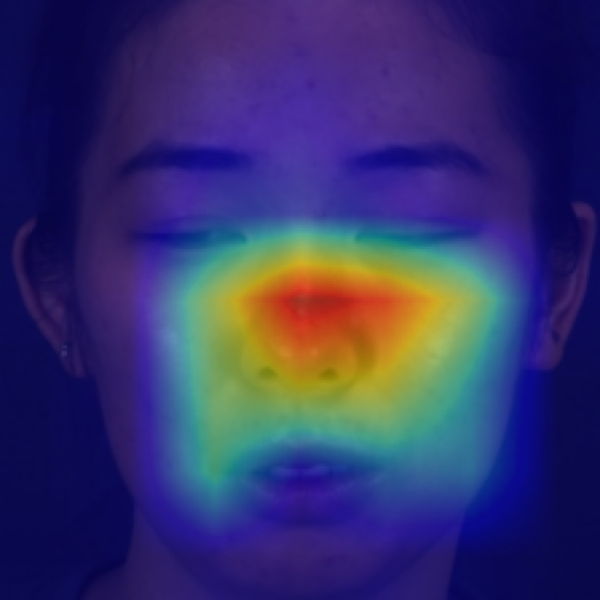}
&
\visimg{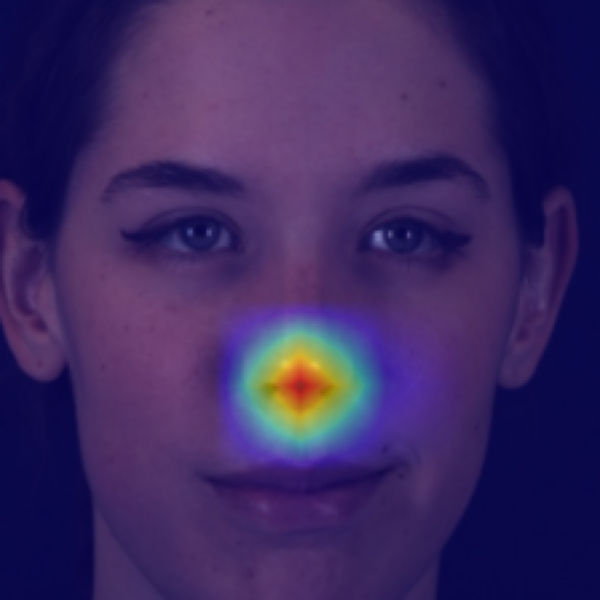}
&
\visimg{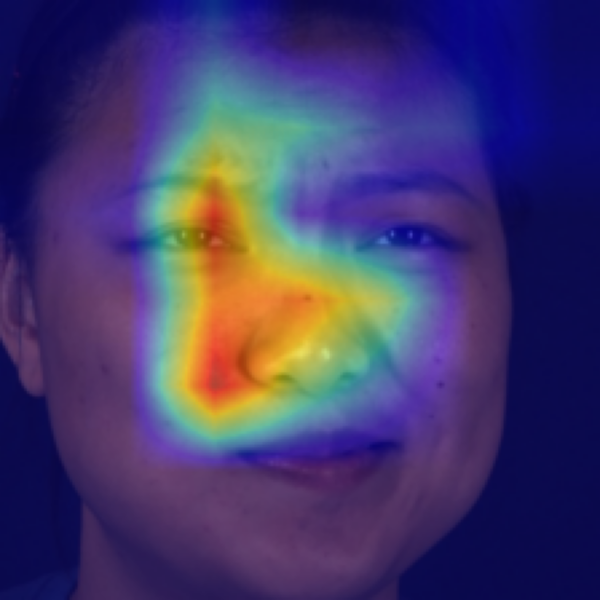}
&
\visimg{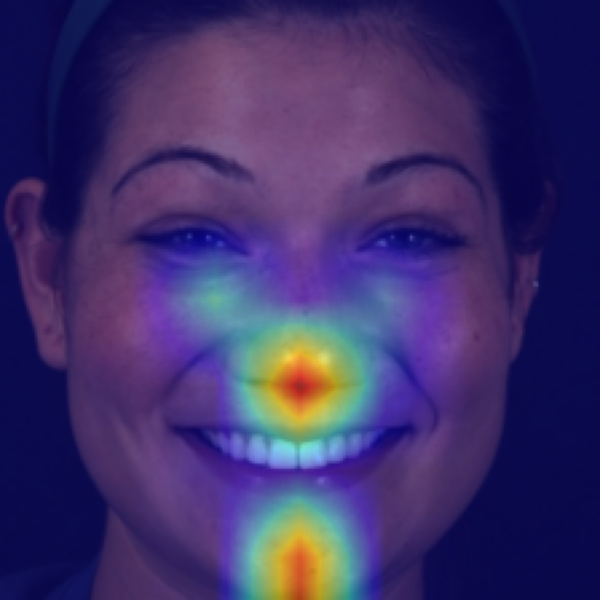}
&
\visimg{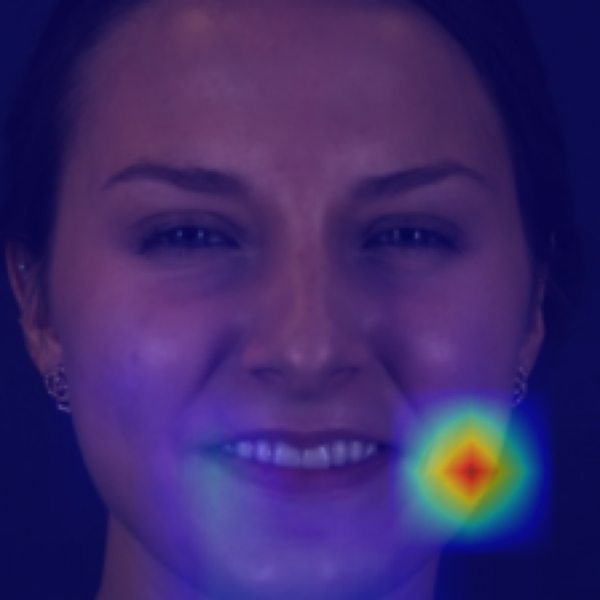}
&
\visimg{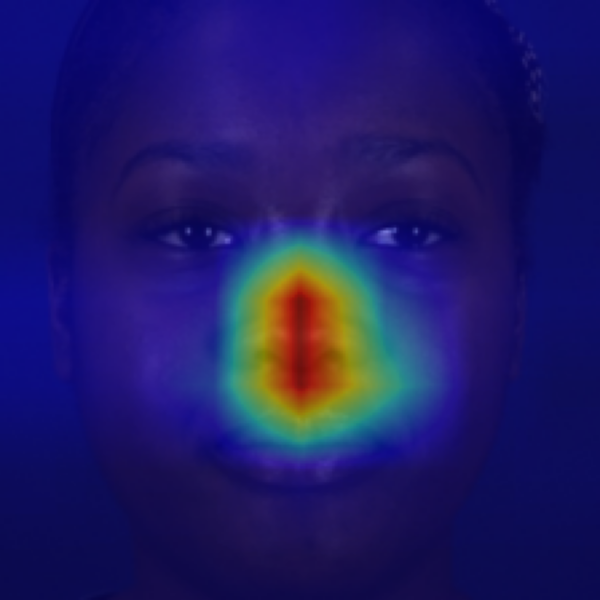}
&
\visimg{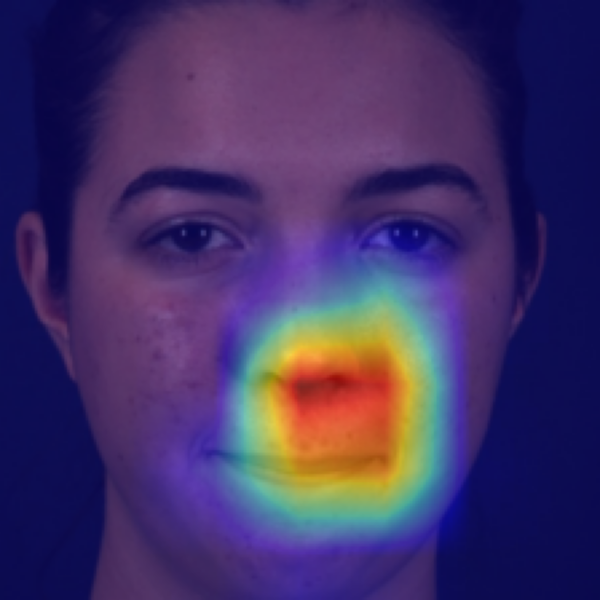}
&
\visimg{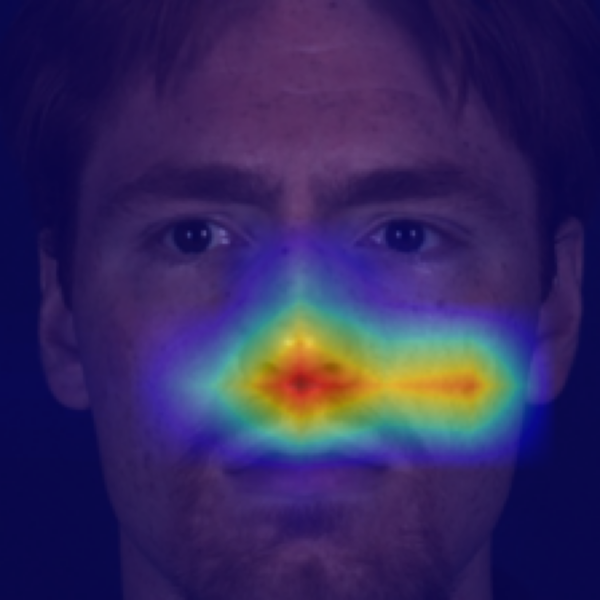}
&
\\[5.5mm]
{\shortstack{Frozen\\prior}}
&
\visimg{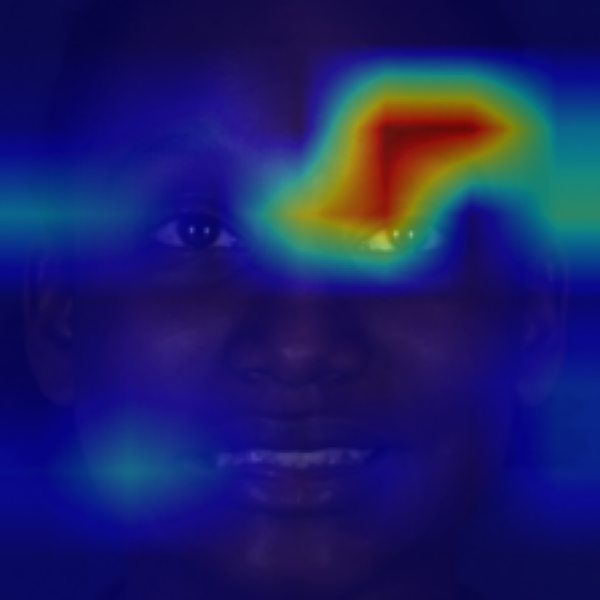}
&
\visimg{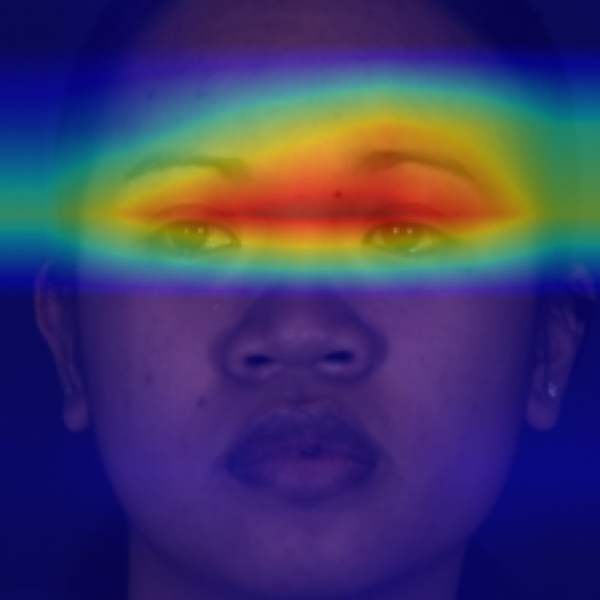}
&
\visimg{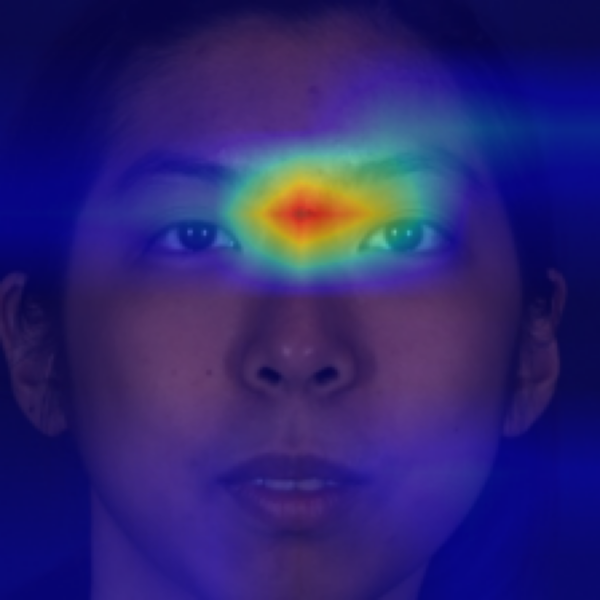}
&
\visimg{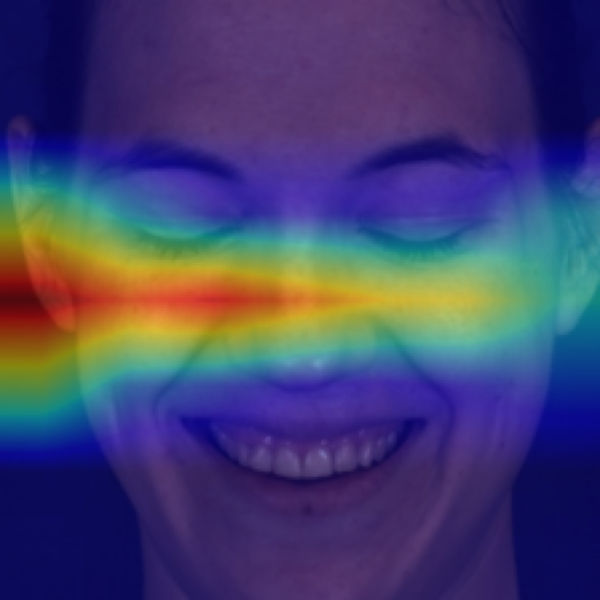}
&
\visimg{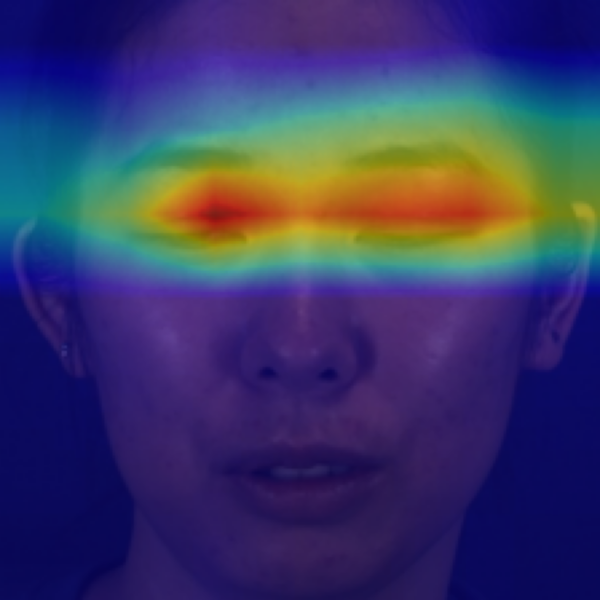}
&
\visimg{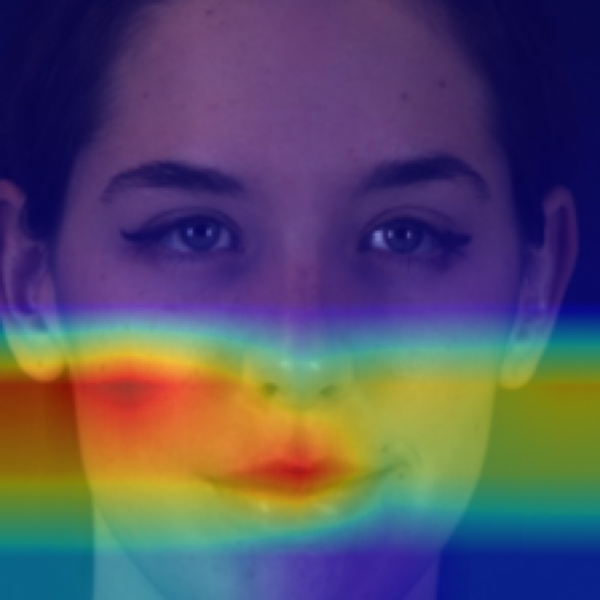}
&
\visimg{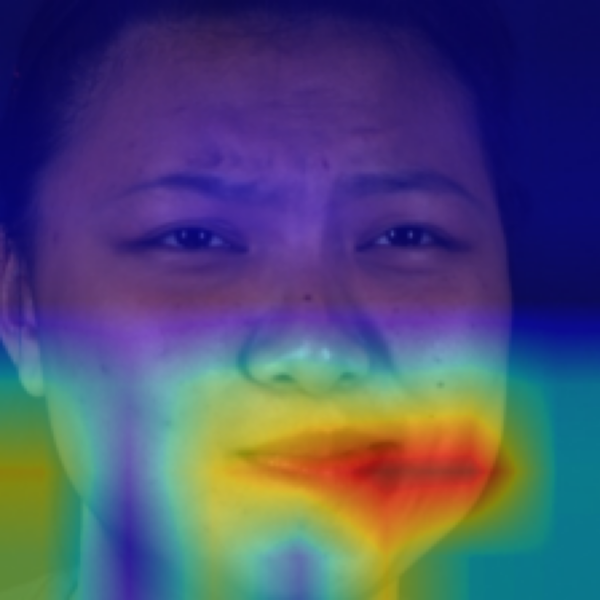}
&
\visimg{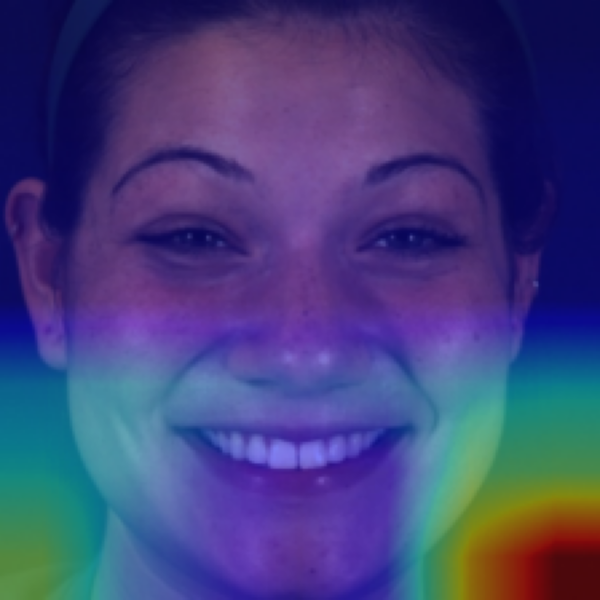}
&
\visimg{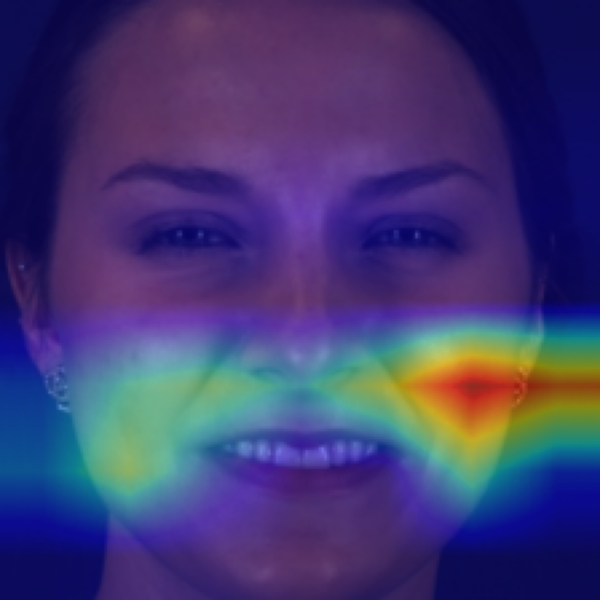}
&
\visimg{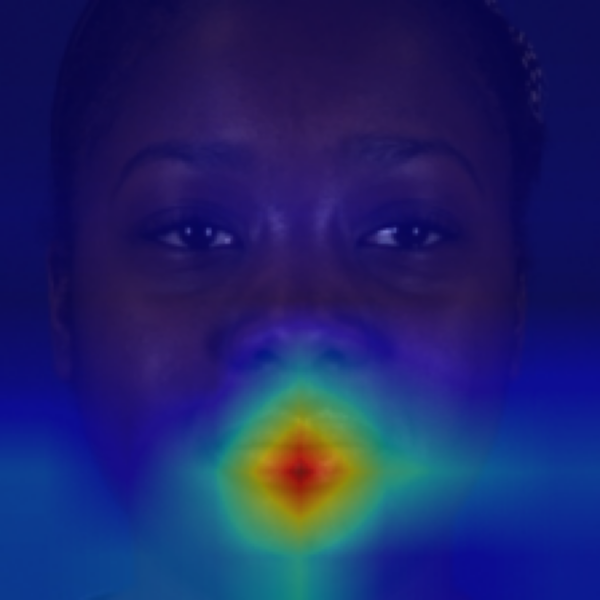}
&
\visimg{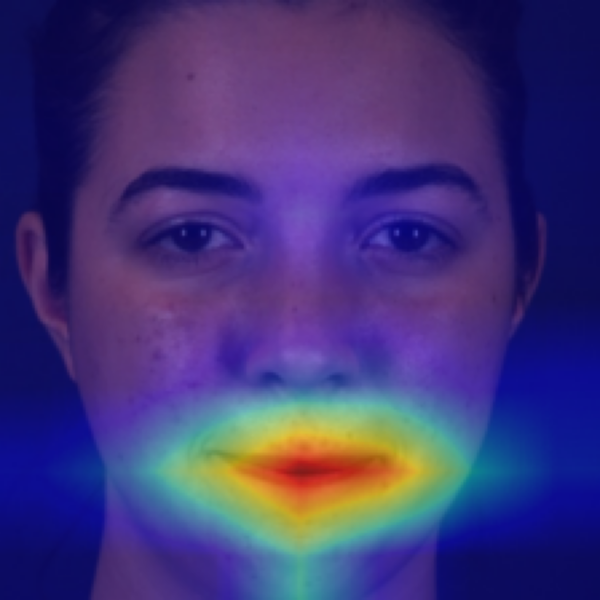}
&
\visimg{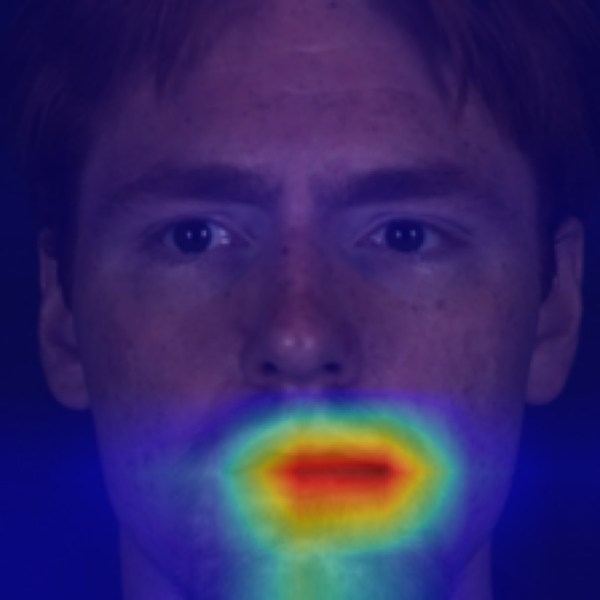}
&
\\[5.5mm]
{\shortstack{Learnable\\prior}}
&
\visimg{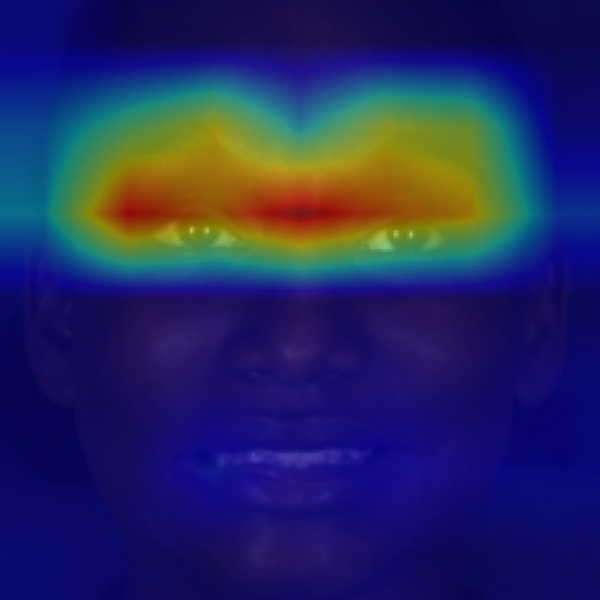}
&
\visimg{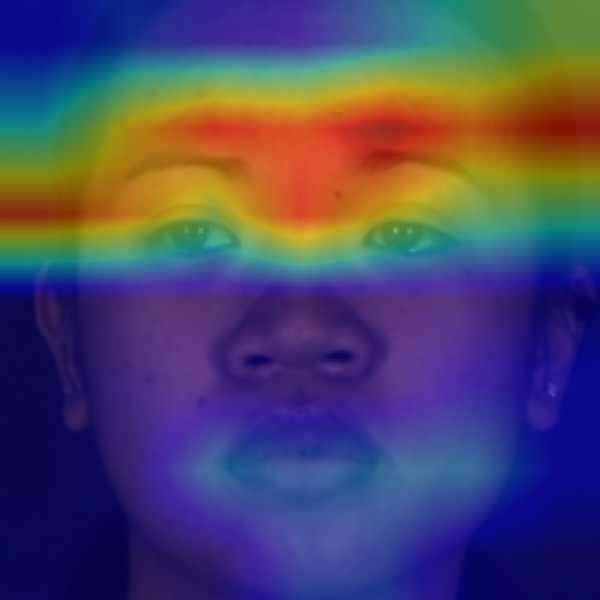}
&
\visimg{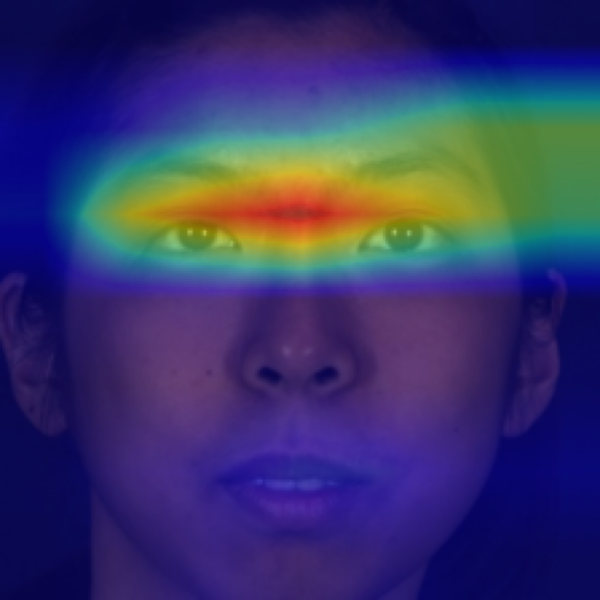}
&
\visimg{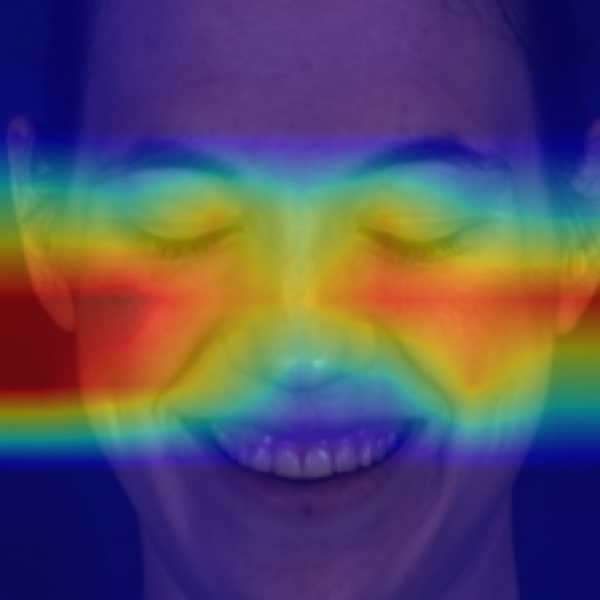}
&
\visimg{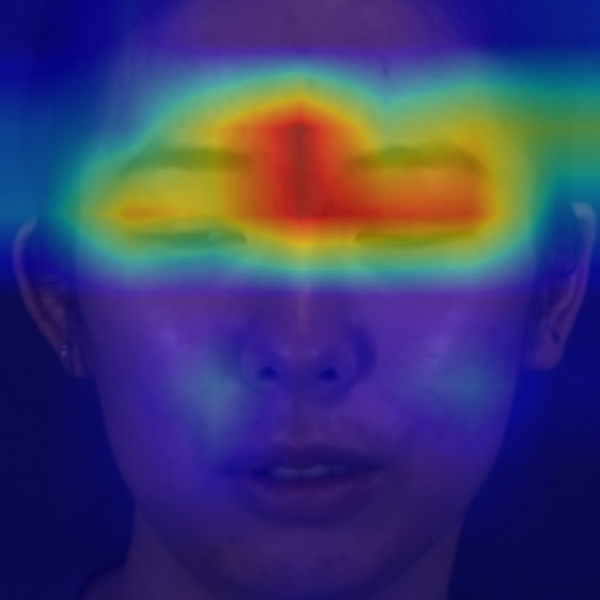}
&
\visimg{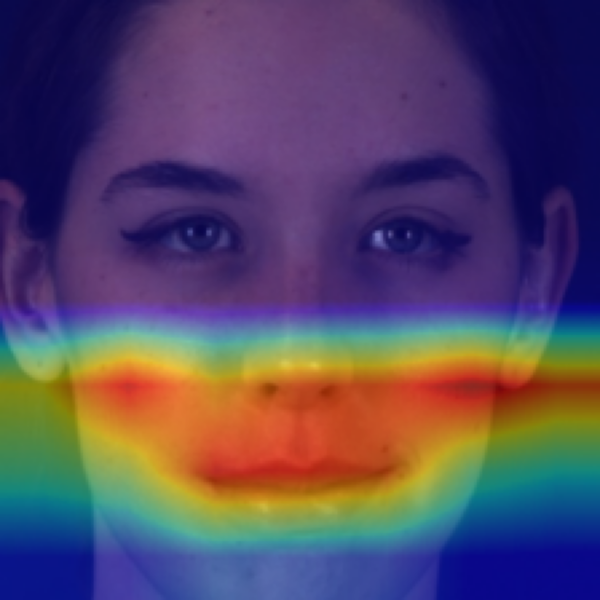}
&
\visimg{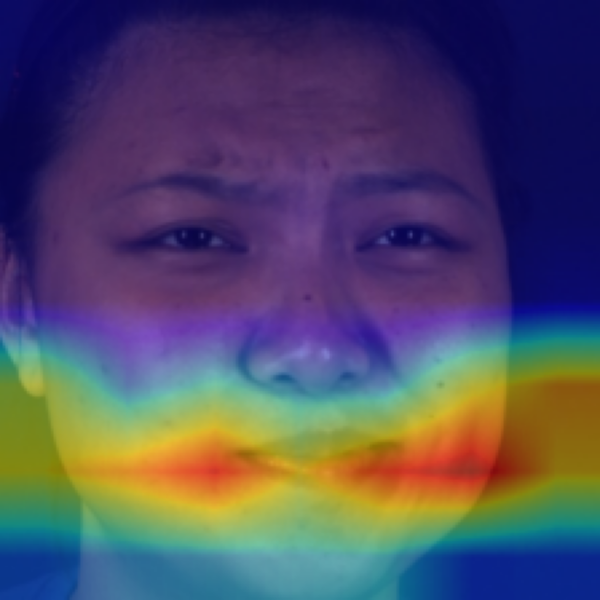}
&
\visimg{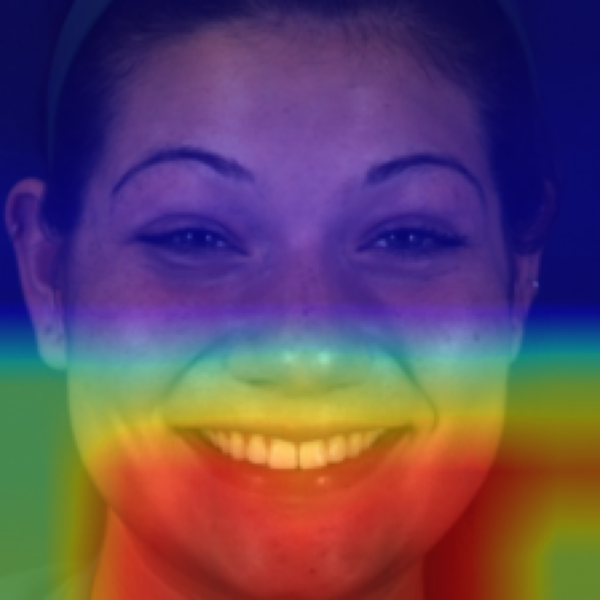}
&
\visimg{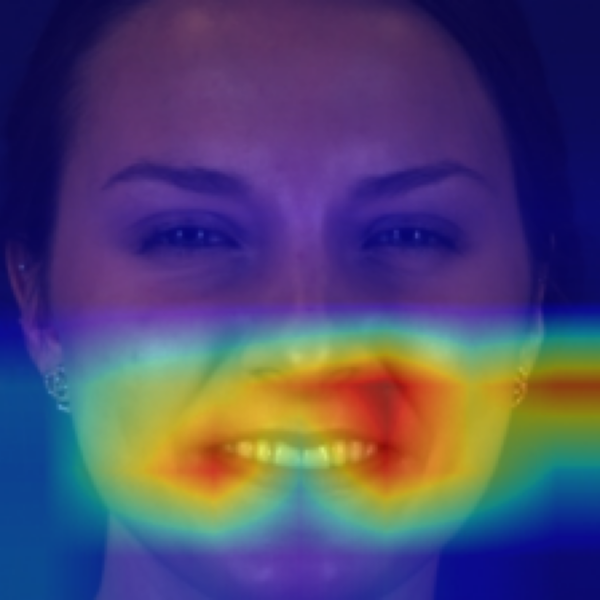}
&
\visimg{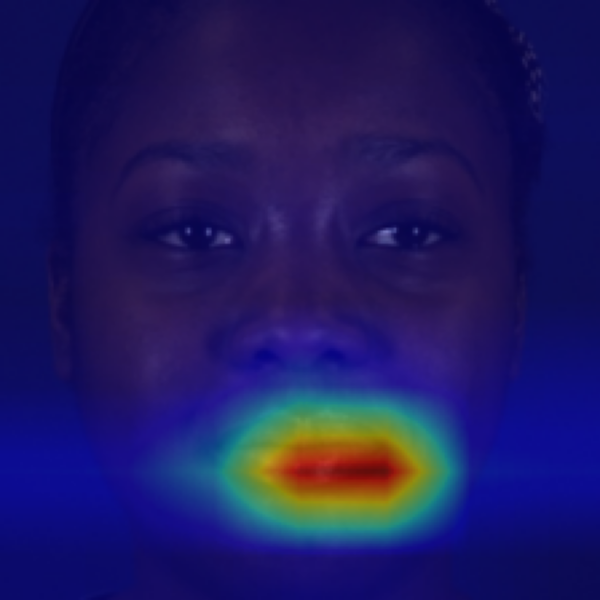}
&
\visimg{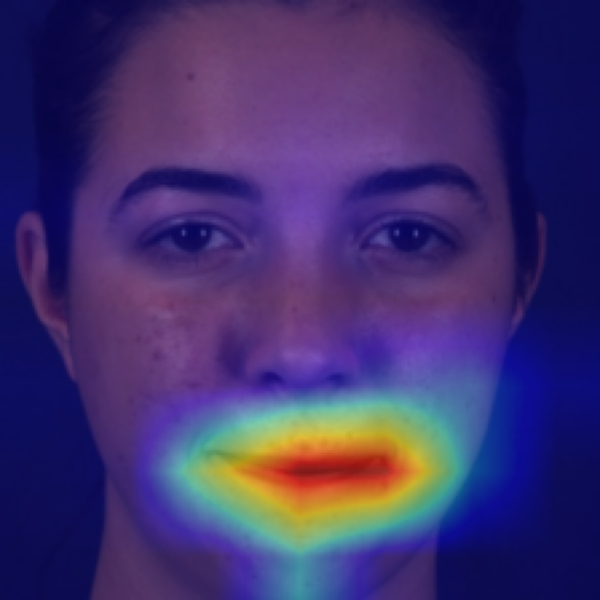}
&
\visimg{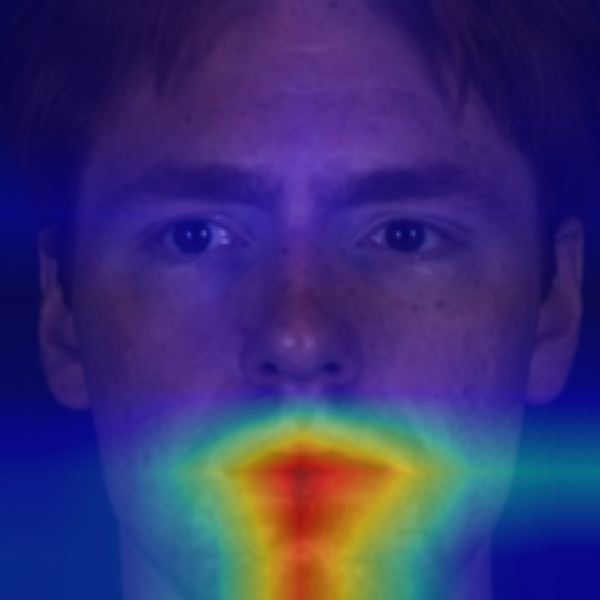}
&
\raisebox{-0.02\height}{\smash{\includegraphics[height=0.105\linewidth]{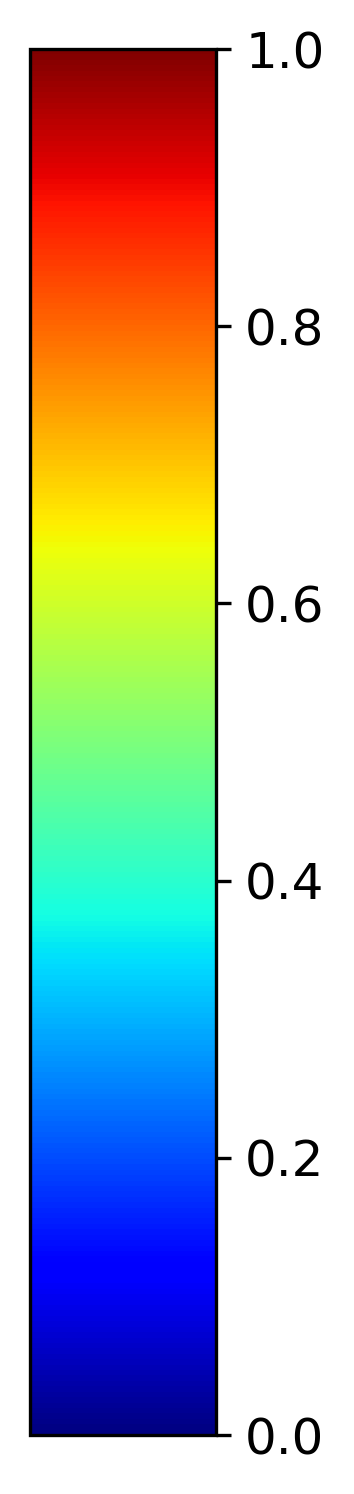}}}
\\
&
AU1 & AU2 & AU4 & AU6 & AU7 & AU10 & AU12 & AU14 & AU15 & AU17 & AU23 & AU24 &
\\
\end{tabular}
}
\caption{Visualization of AU-specific spatial responses under different
SMM settings.
The first row shows the input facial images, and the following rows
compare the activation maps obtained without spatial modulation, with
frozen prior-initialized maps, and with learnable prior-initialized maps.
Both prior-initialized settings use $\beta=2$.
The learnable prior-initialized setting produces more semantically
meaningful responses around AU-related facial regions.
The shared color bar indicates normalized activation intensity.}
\label{fig:au_visualization}
\end{figure*}

\begin{figure*}[!t]
\centering
\setlength{\tabcolsep}{1pt}
\renewcommand{\arraystretch}{1.05}
\def\gmapimg#1{%
    \raisebox{-.5\height}{\includegraphics[width=0.068\textwidth]{#1}}%
    \rule[-0.034\textwidth]{0pt}{0.068\textwidth}%
}
{\scriptsize
\begin{tabular*}{\textwidth}{@{\extracolsep{\fill}}c *{12}{c}@{}}
$\beta=1$
& \gmapimg{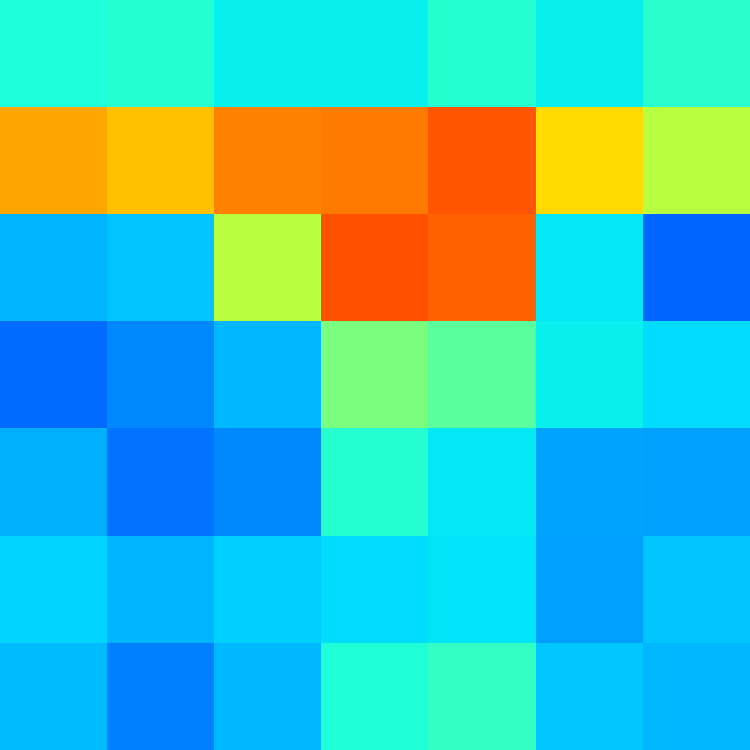}
& \gmapimg{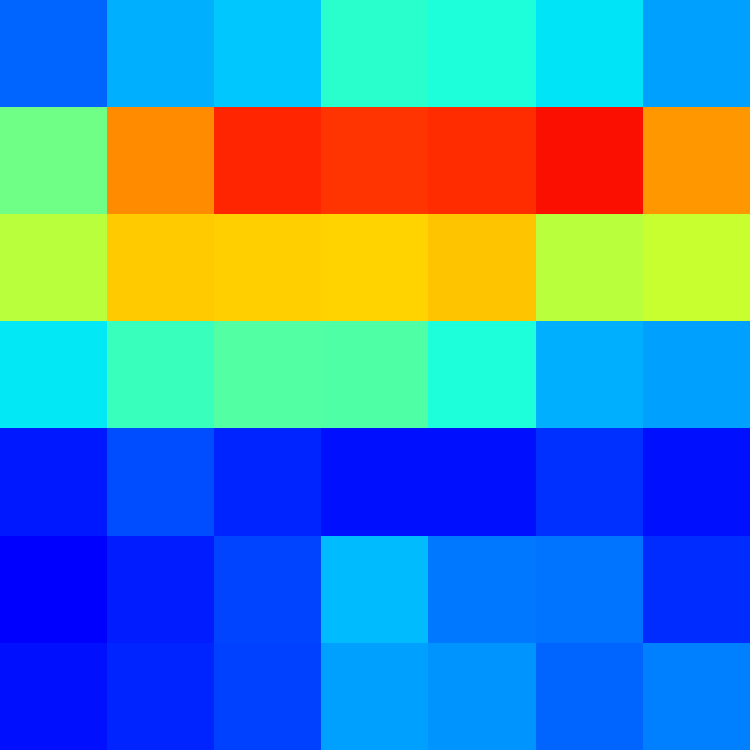}
& \gmapimg{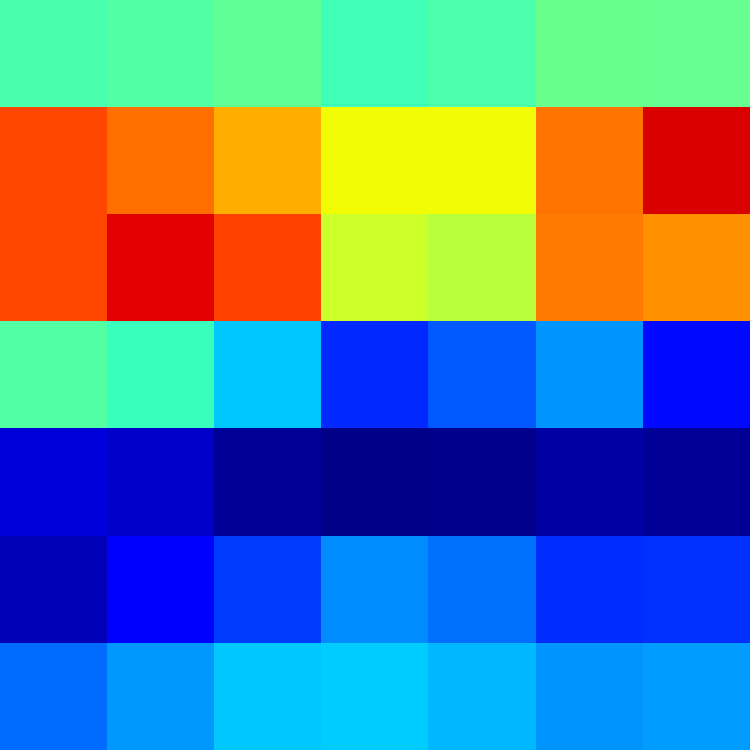}
& \gmapimg{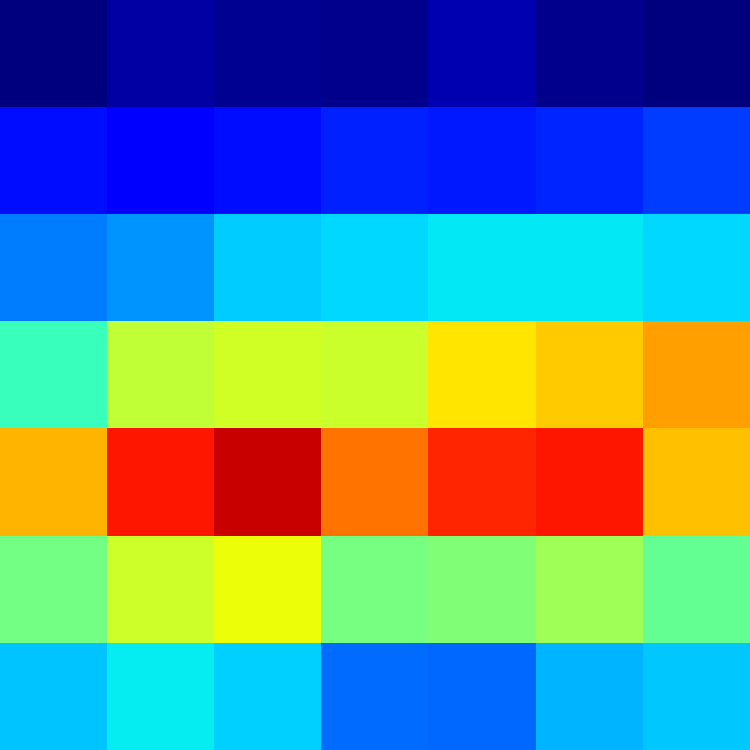}
& \gmapimg{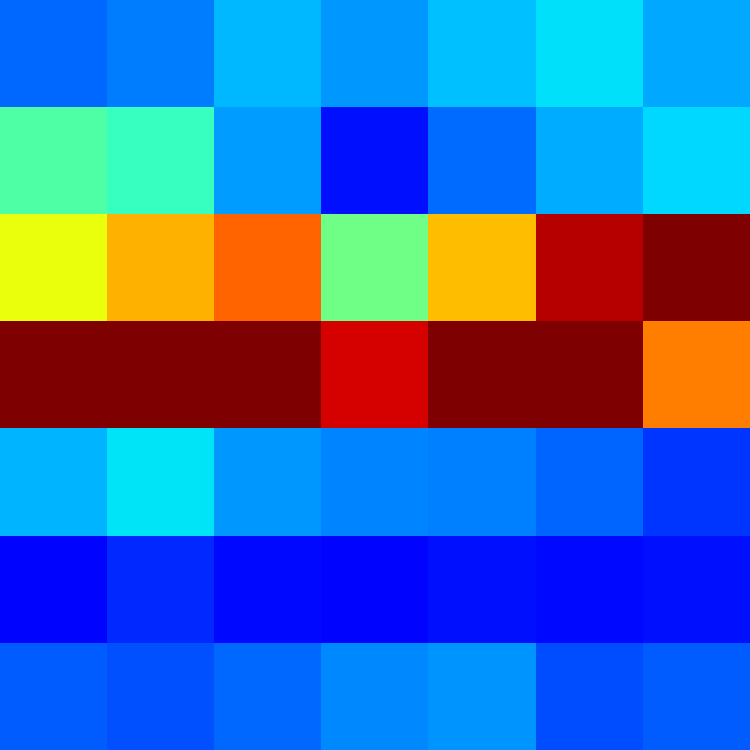}
& \gmapimg{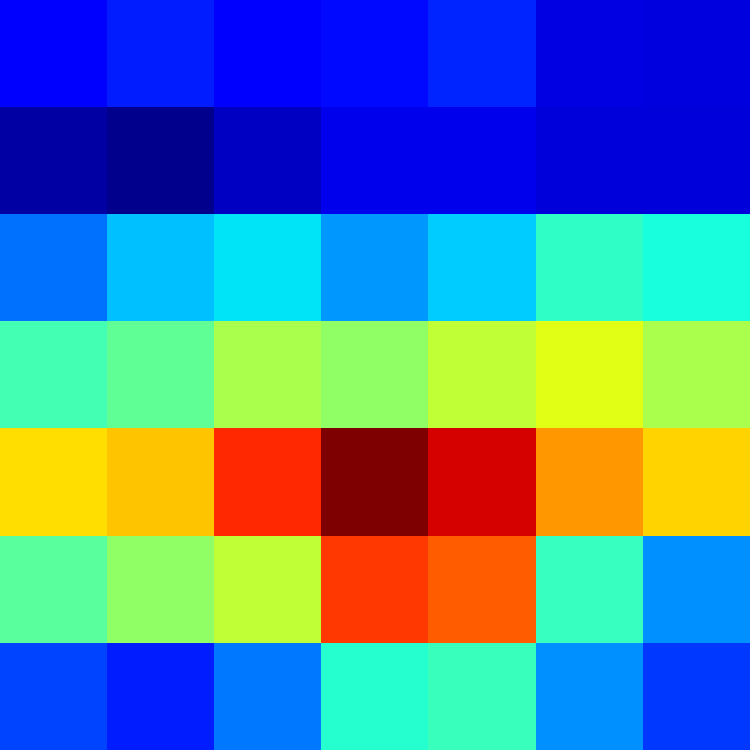}
& \gmapimg{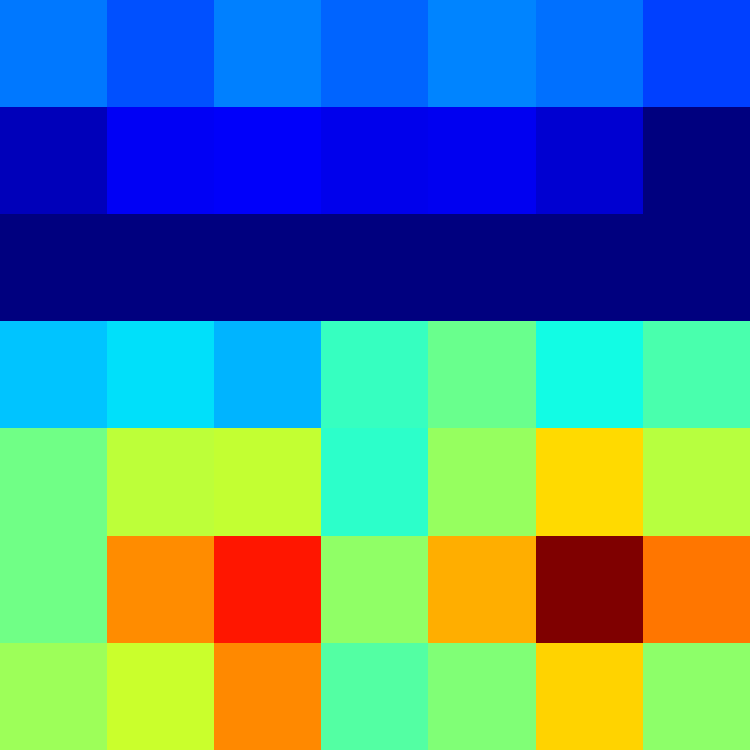}
& \gmapimg{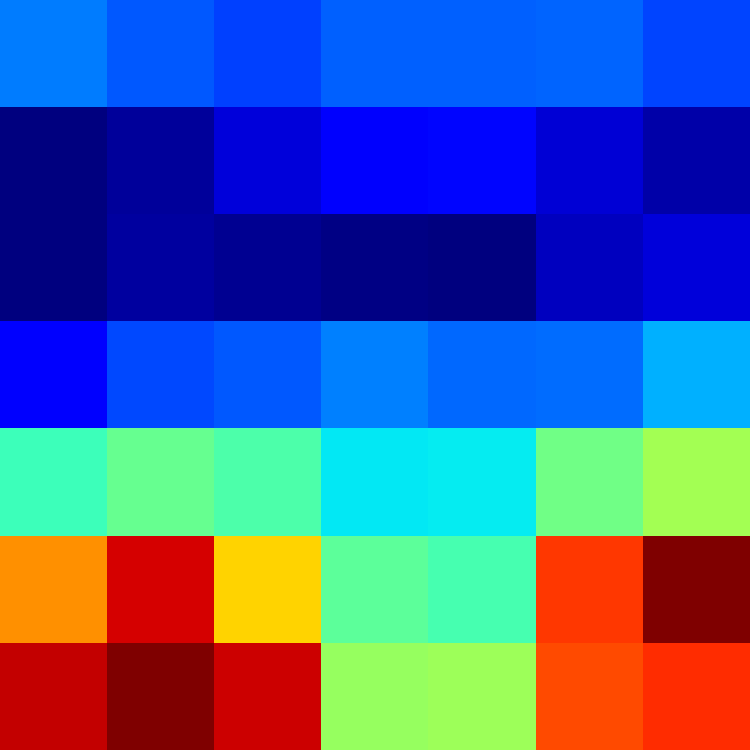}
& \gmapimg{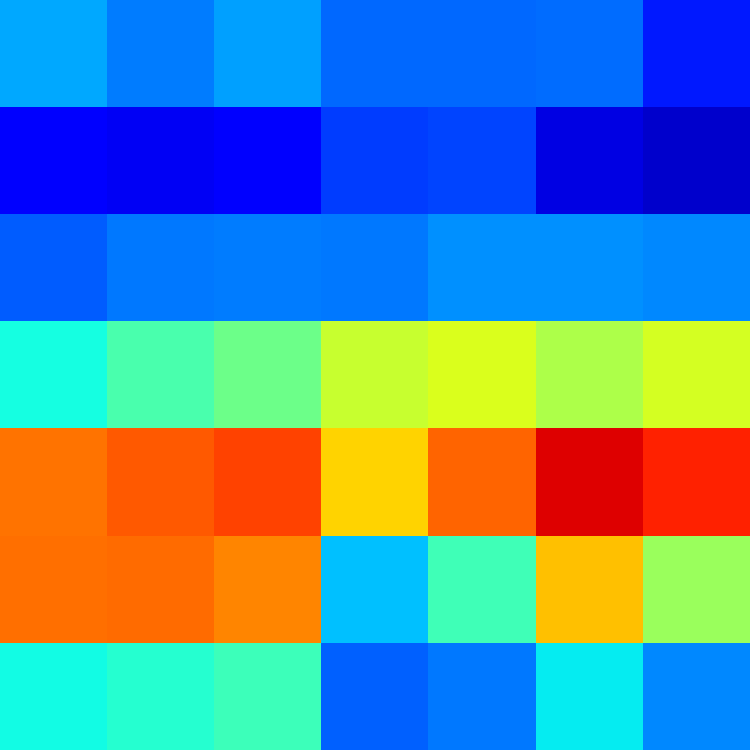}
& \gmapimg{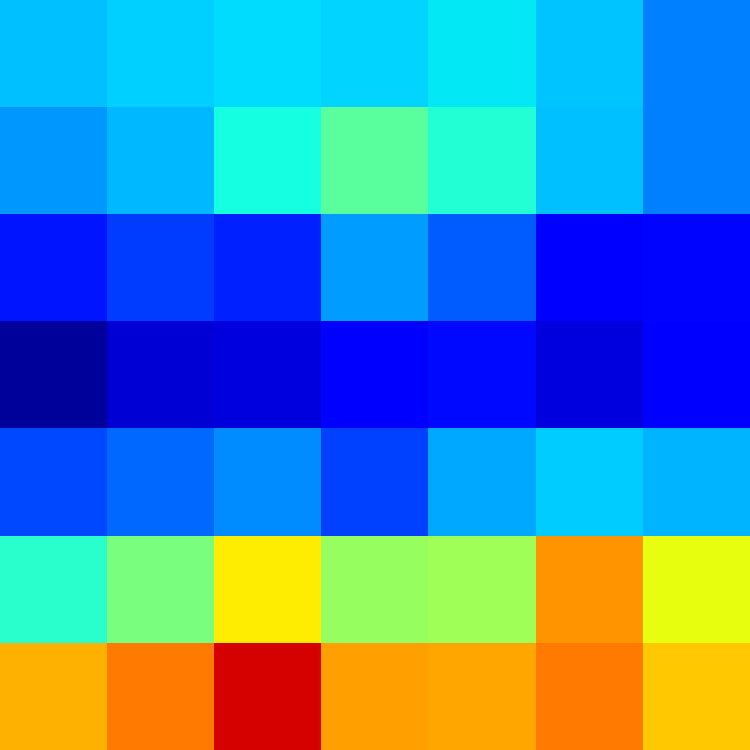}
& \gmapimg{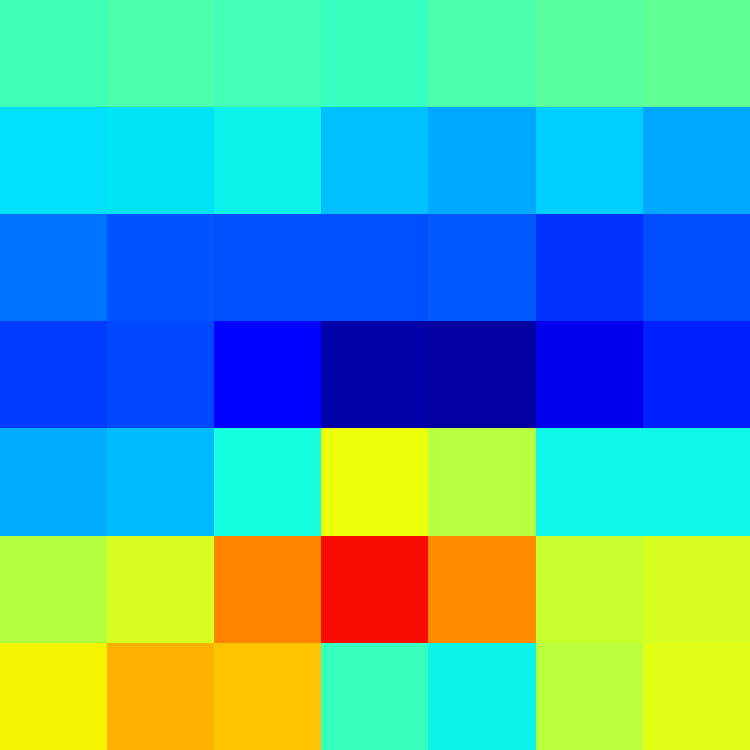}
& \gmapimg{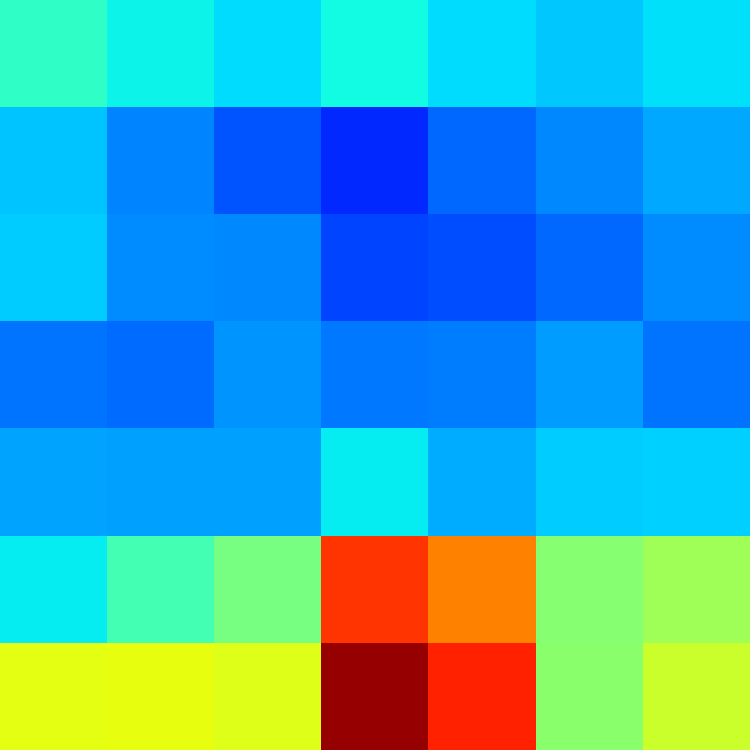}
\\ \noalign{\vskip 2mm}
$\beta=1.5$
& \gmapimg{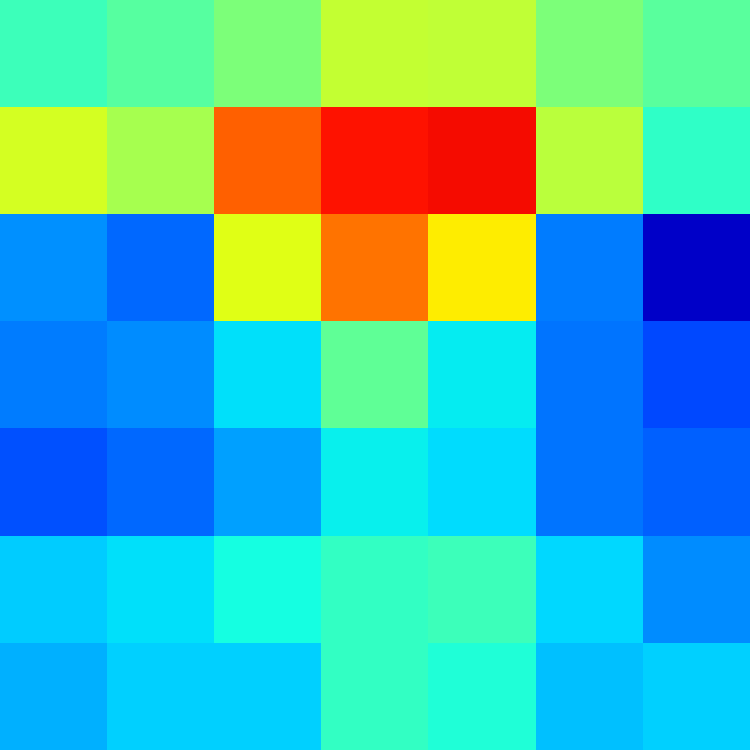}
& \gmapimg{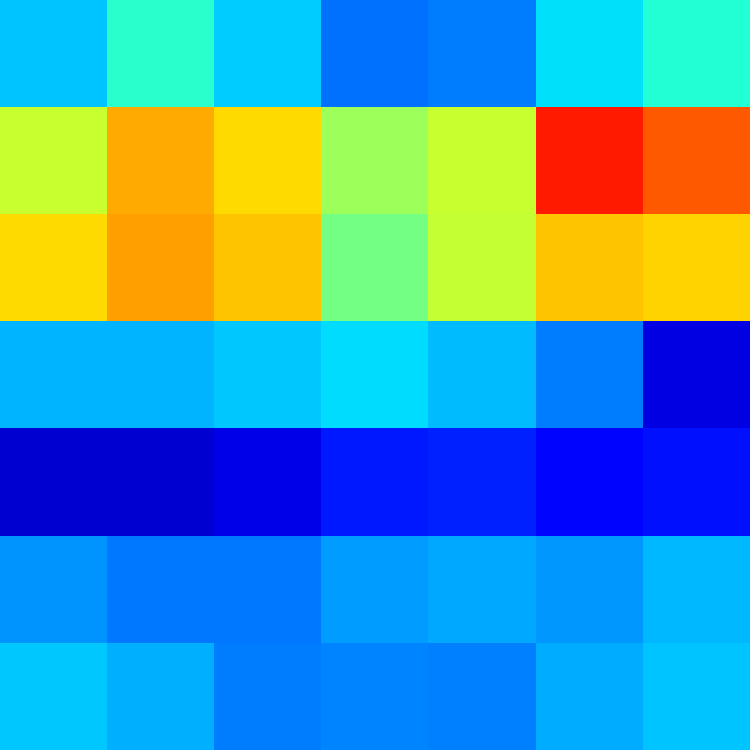}
& \gmapimg{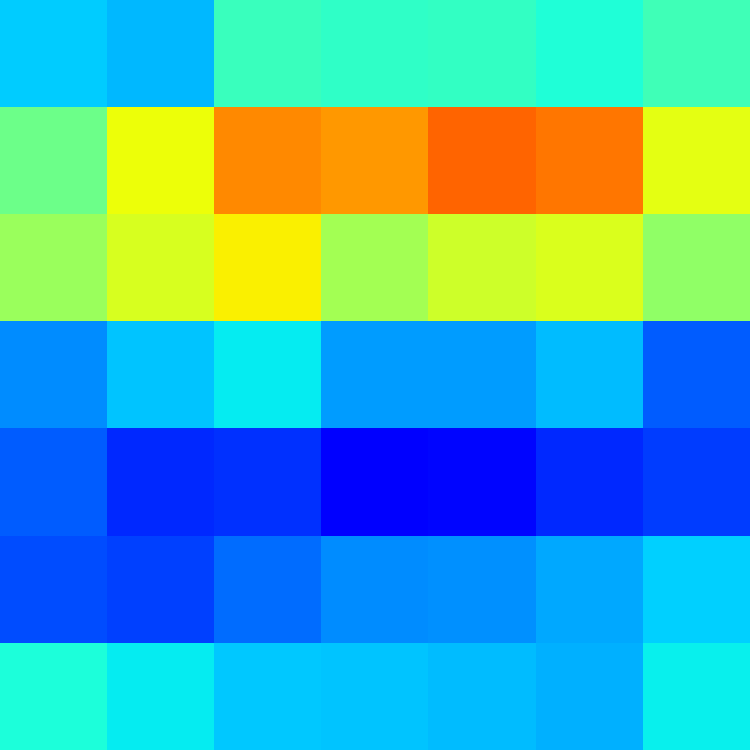}
& \gmapimg{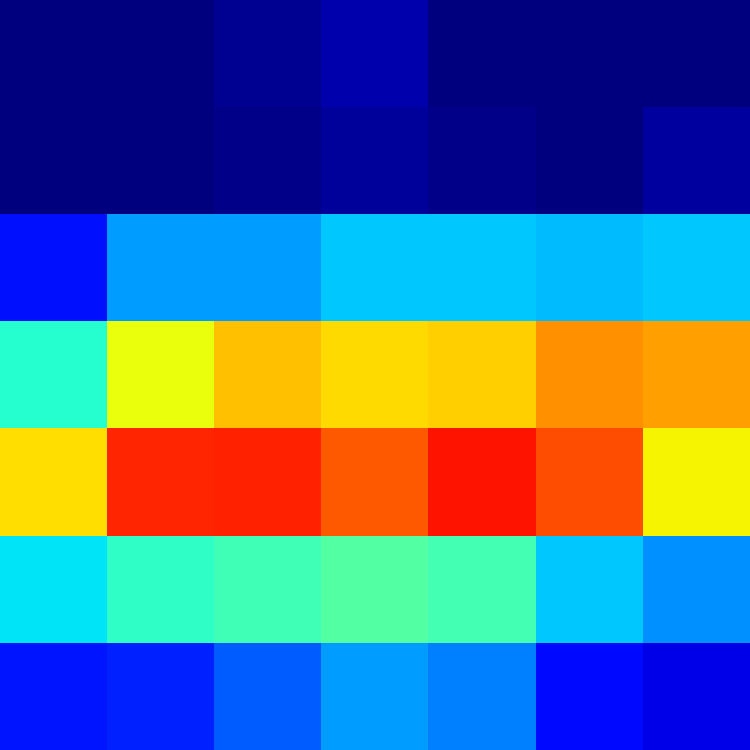}
& \gmapimg{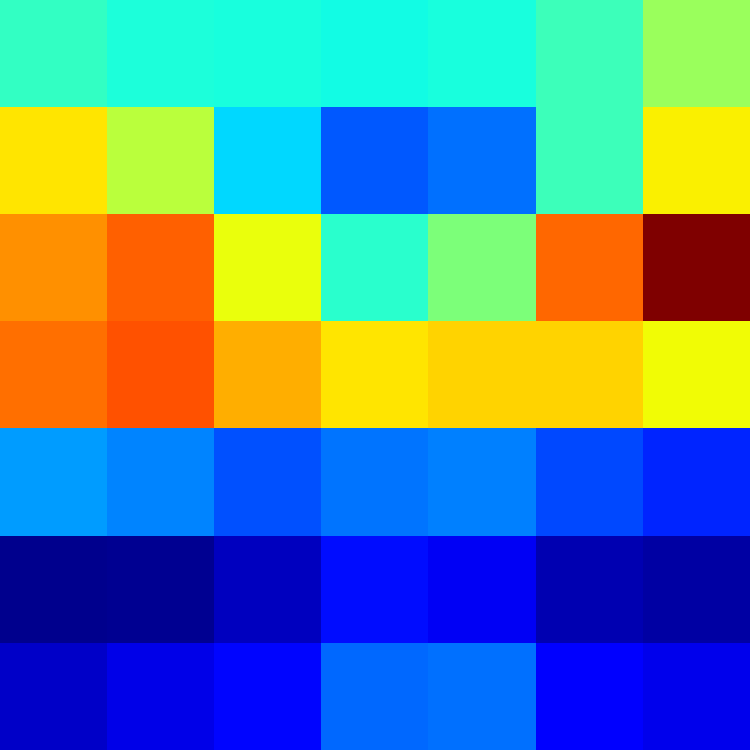}
& \gmapimg{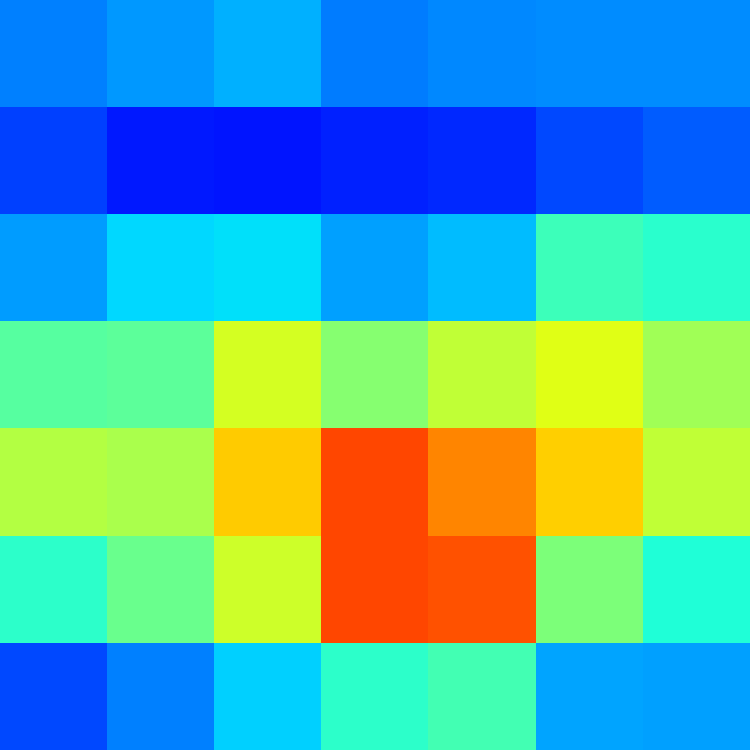}
& \gmapimg{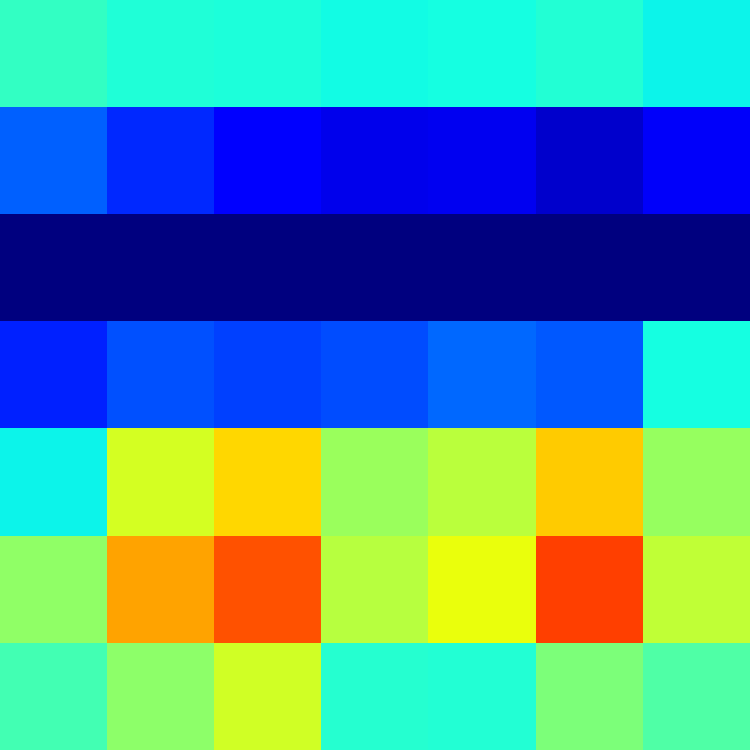}
& \gmapimg{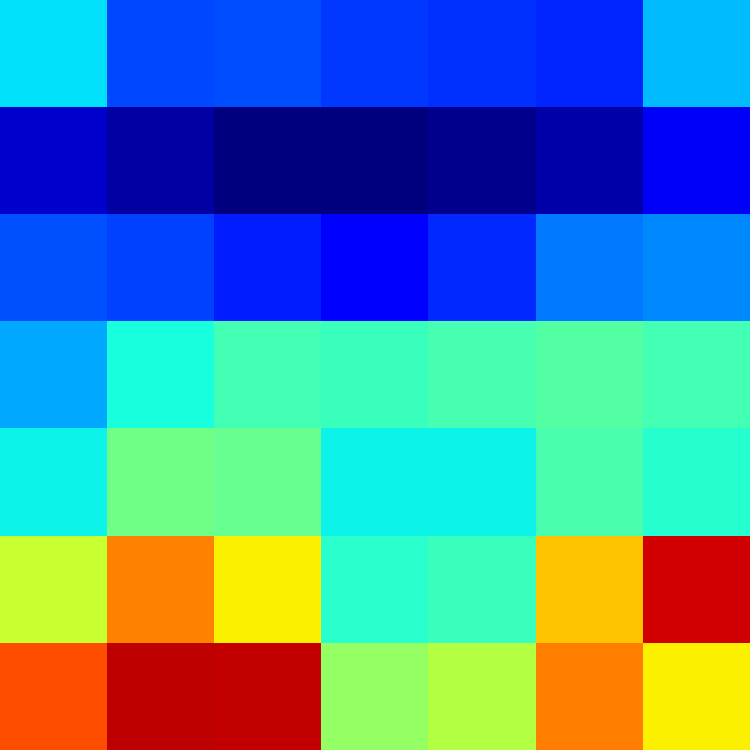}
& \gmapimg{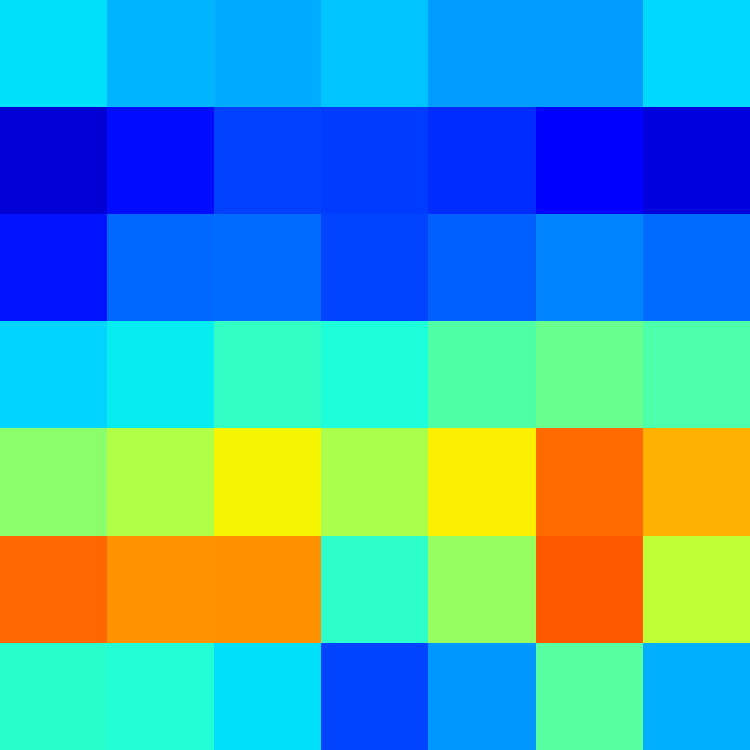}
& \gmapimg{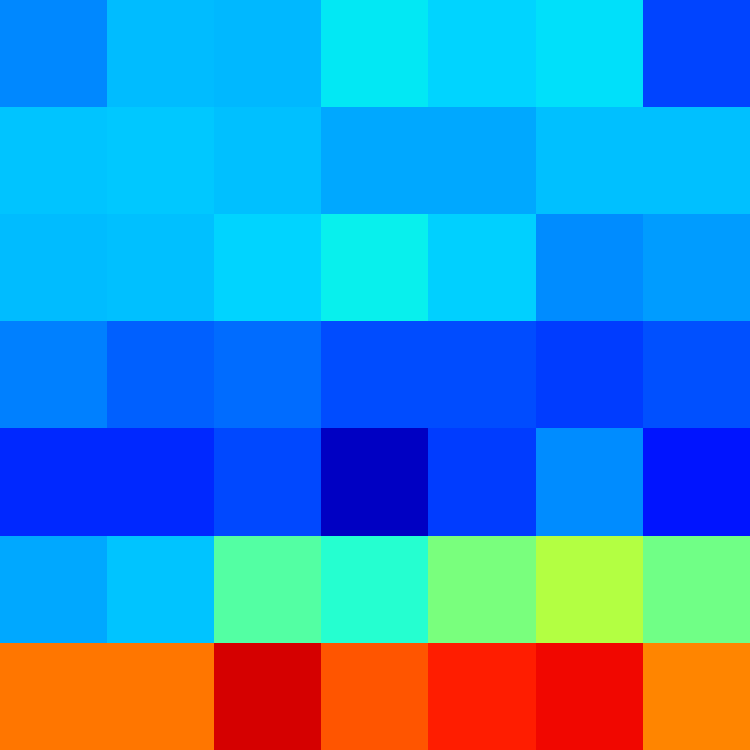}
& \gmapimg{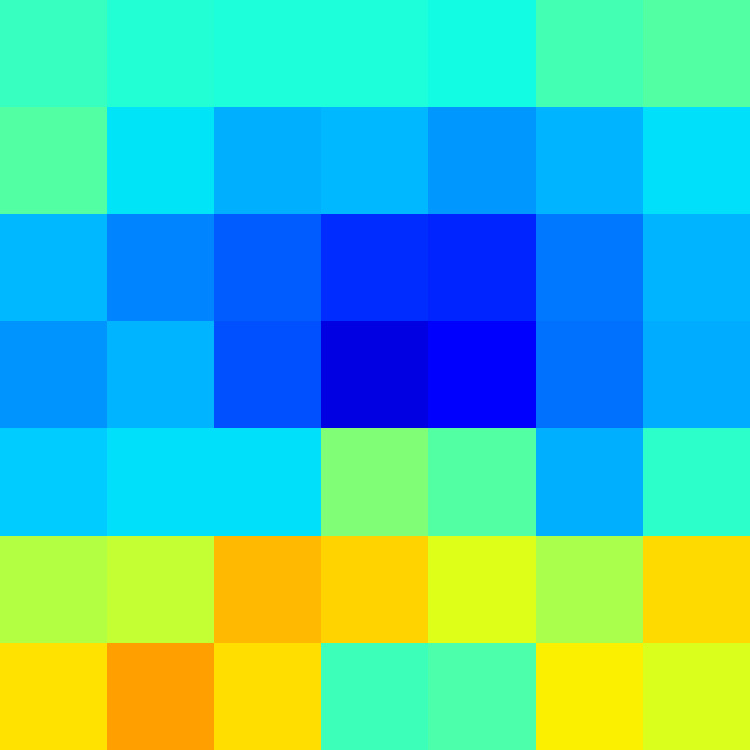}
& \gmapimg{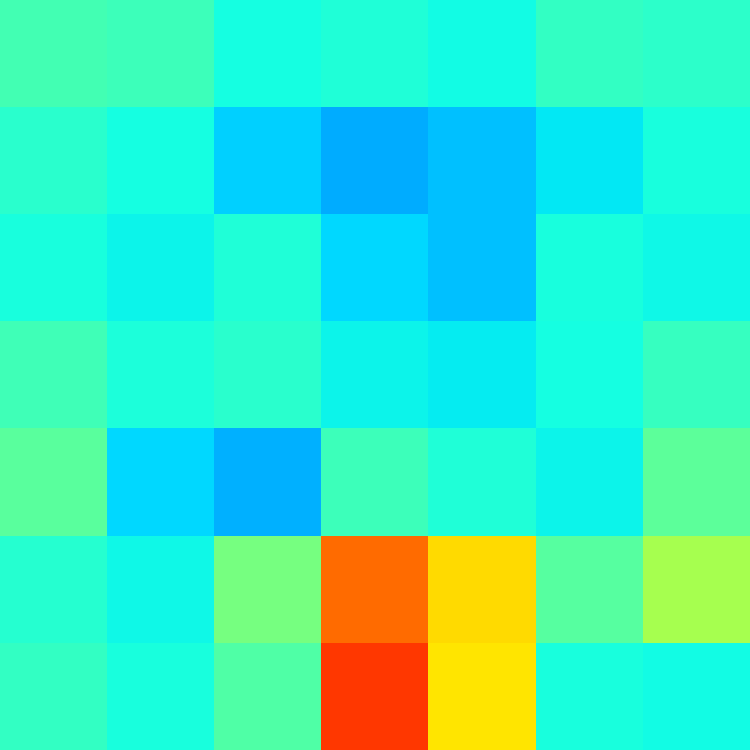}
\\ \noalign{\vskip 2mm}
$\beta=2$
& \gmapimg{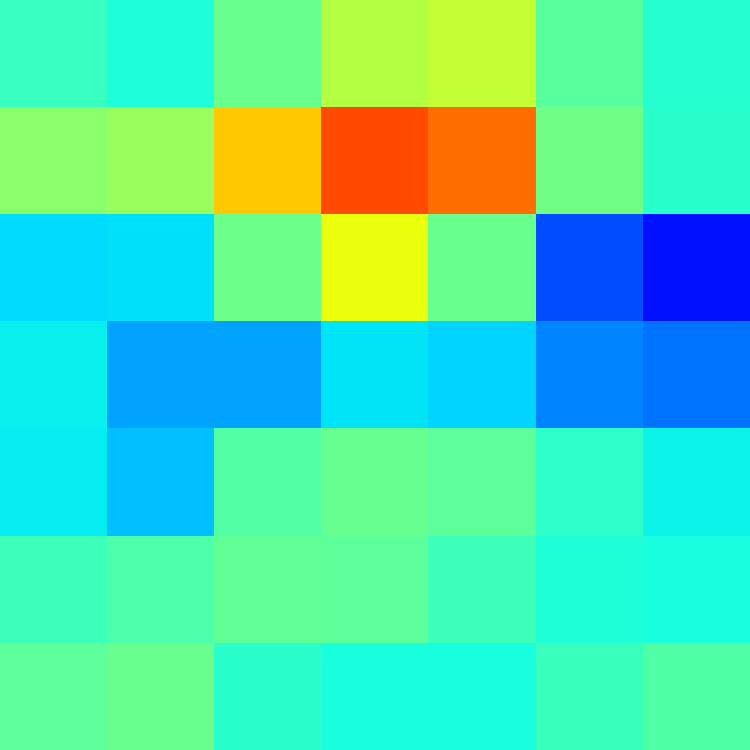}
& \gmapimg{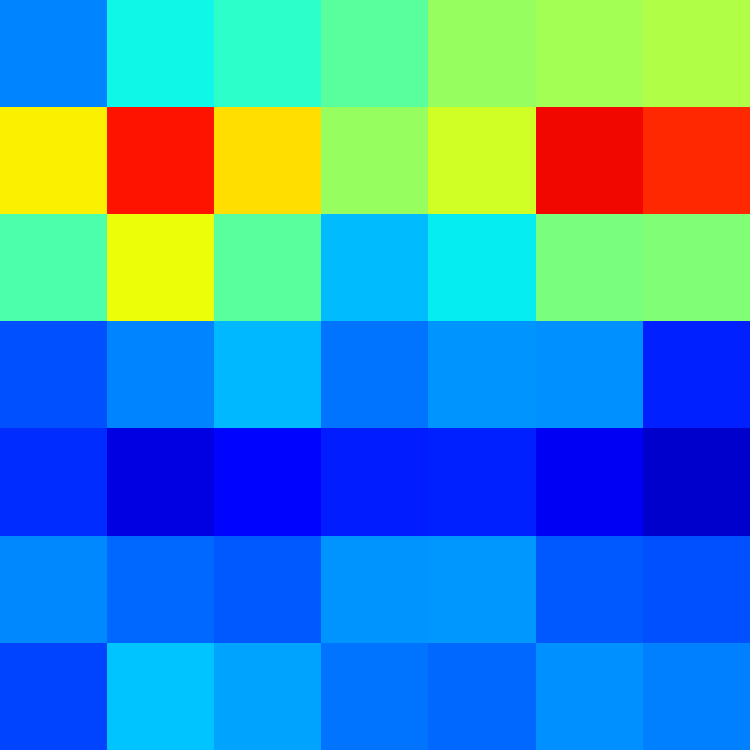}
& \gmapimg{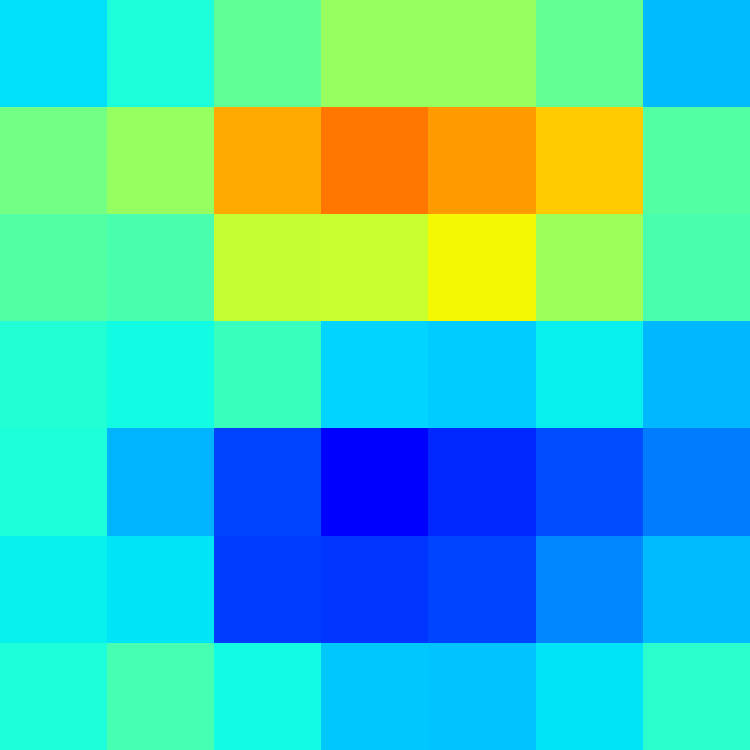}
& \gmapimg{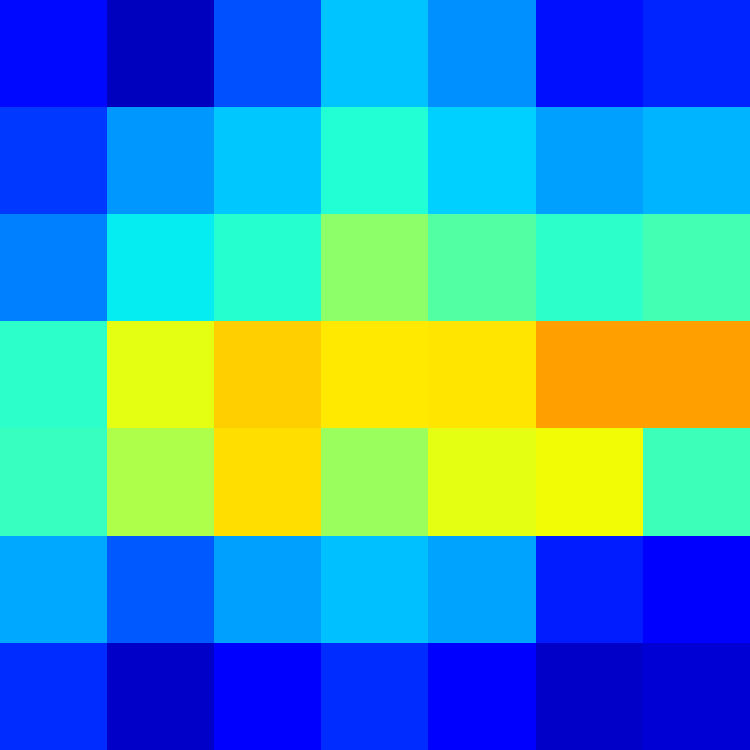}
& \gmapimg{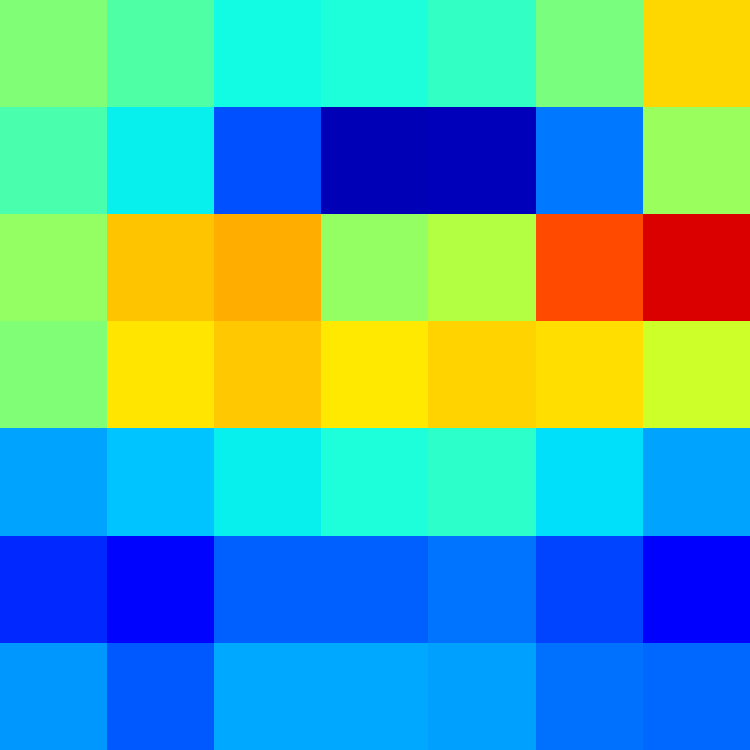}
& \gmapimg{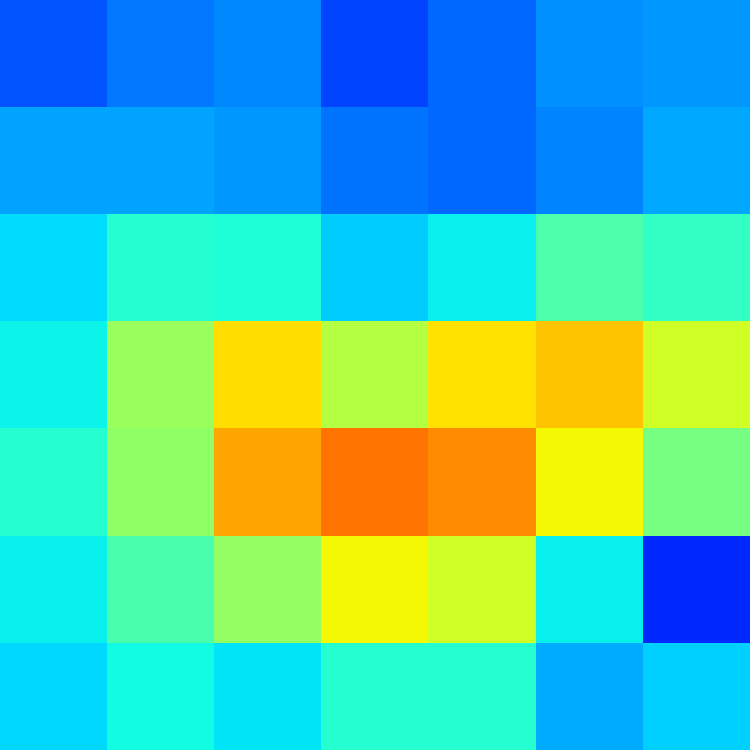}
& \gmapimg{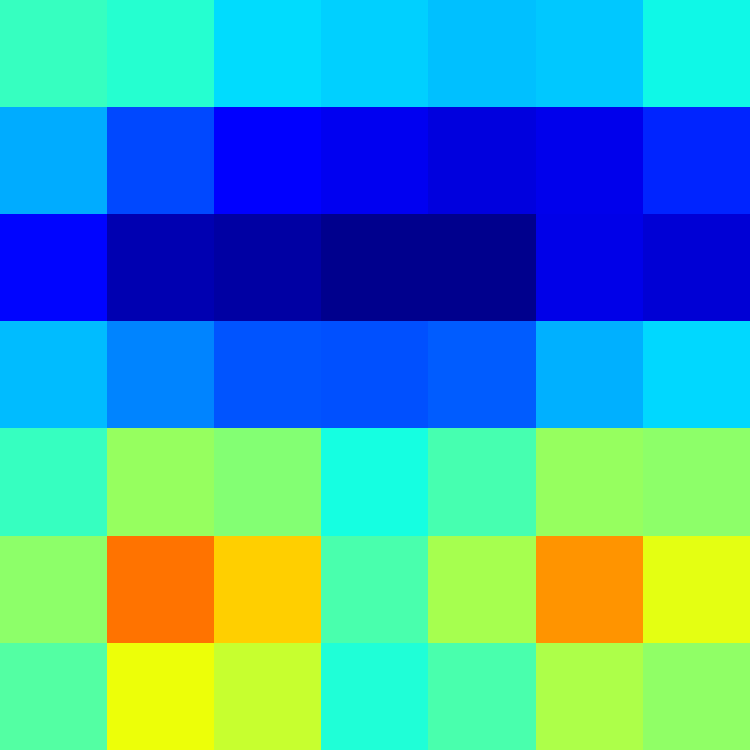}
& \gmapimg{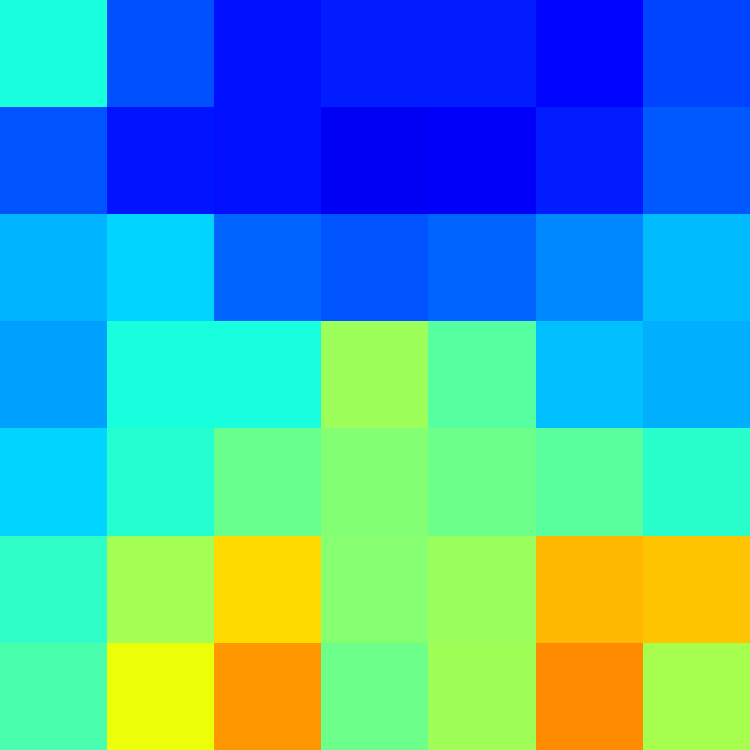}
& \gmapimg{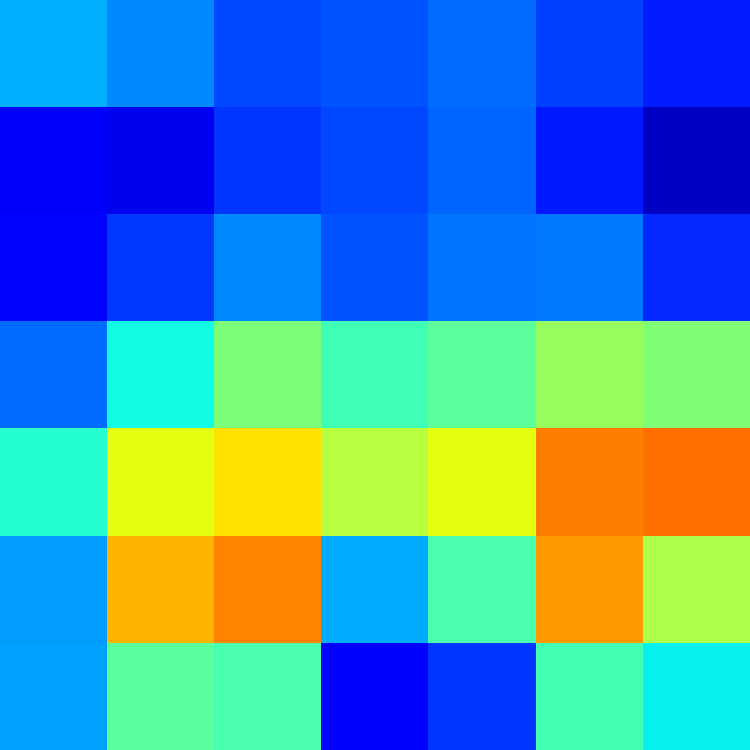}
& \gmapimg{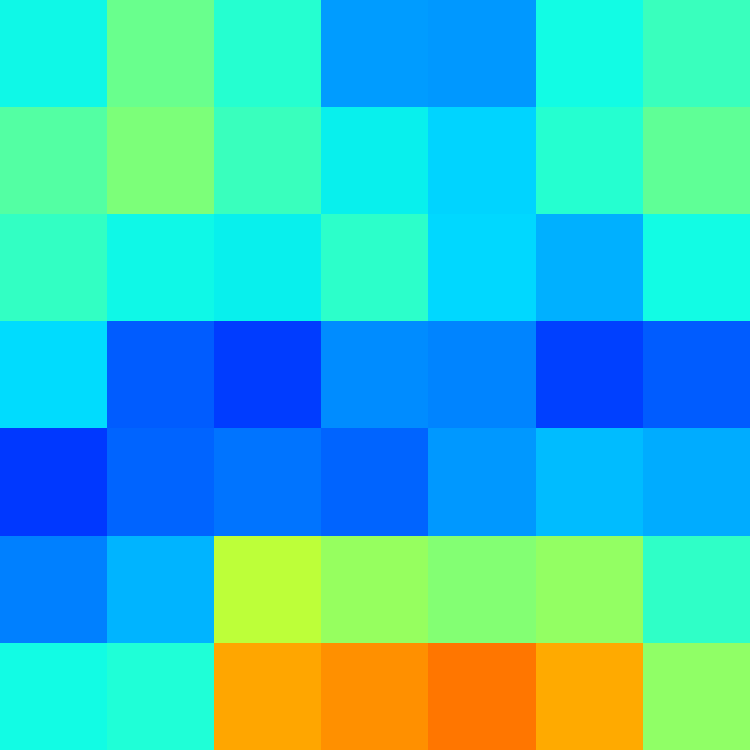}
& \gmapimg{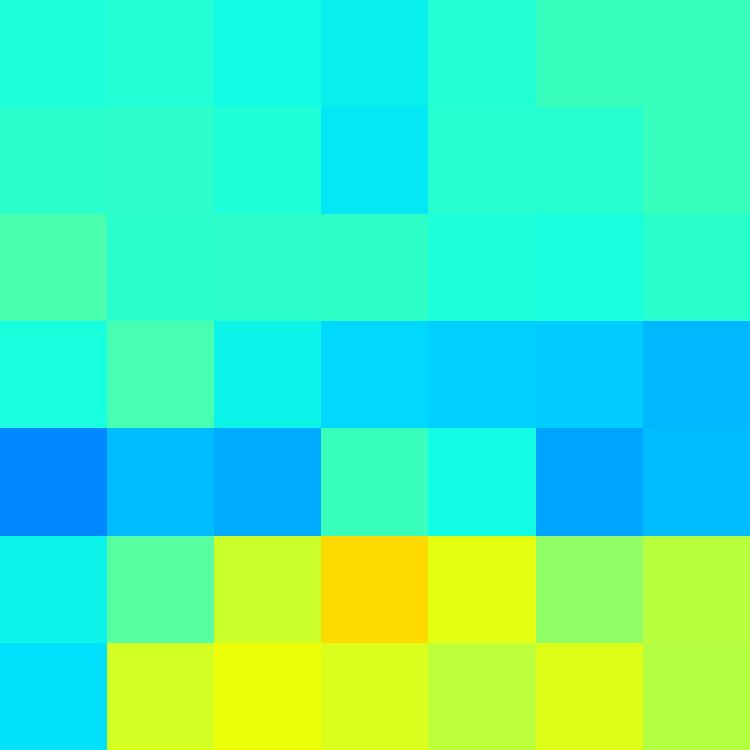}
& \gmapimg{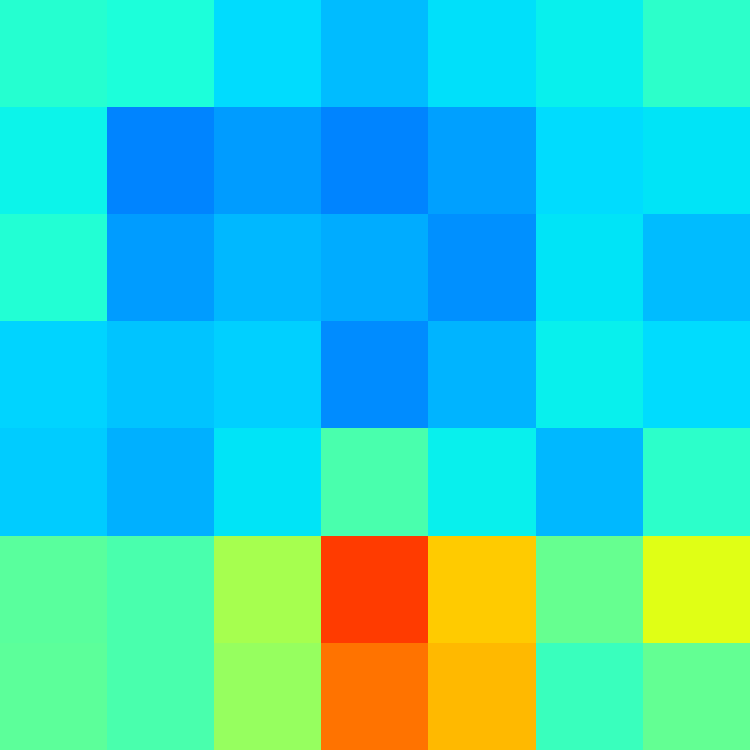}
\\ \noalign{\vskip 2mm}
$\beta=2.5$
& \gmapimg{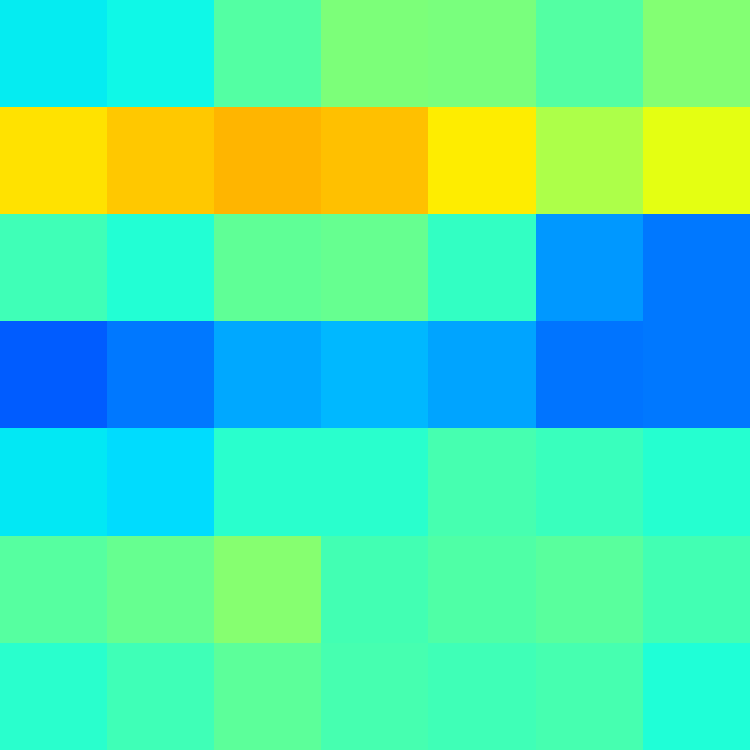}
& \gmapimg{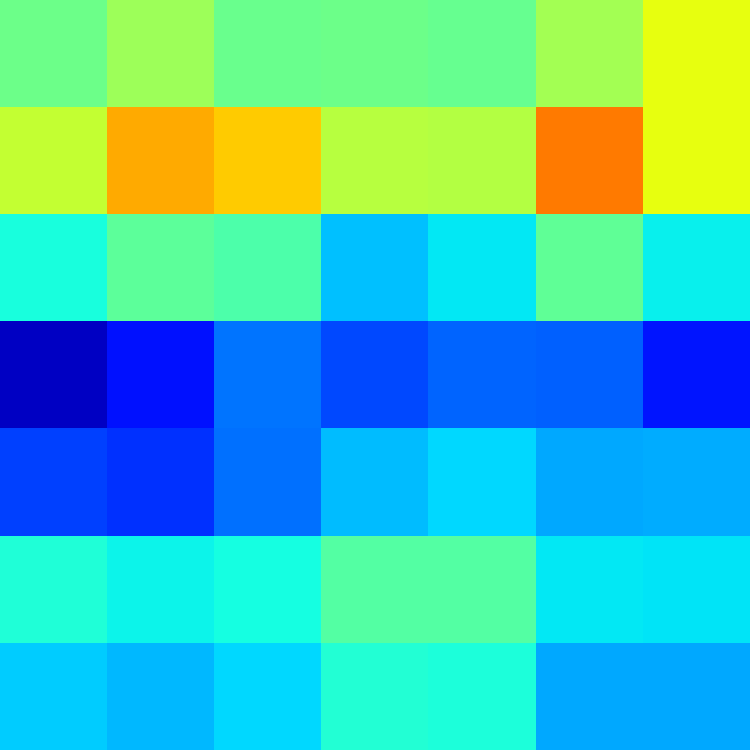}
& \gmapimg{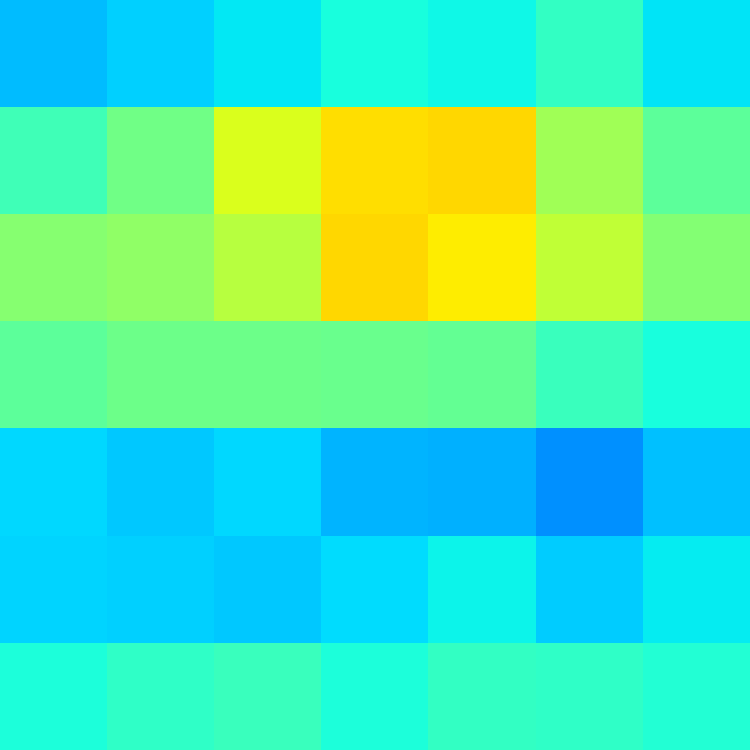}
& \gmapimg{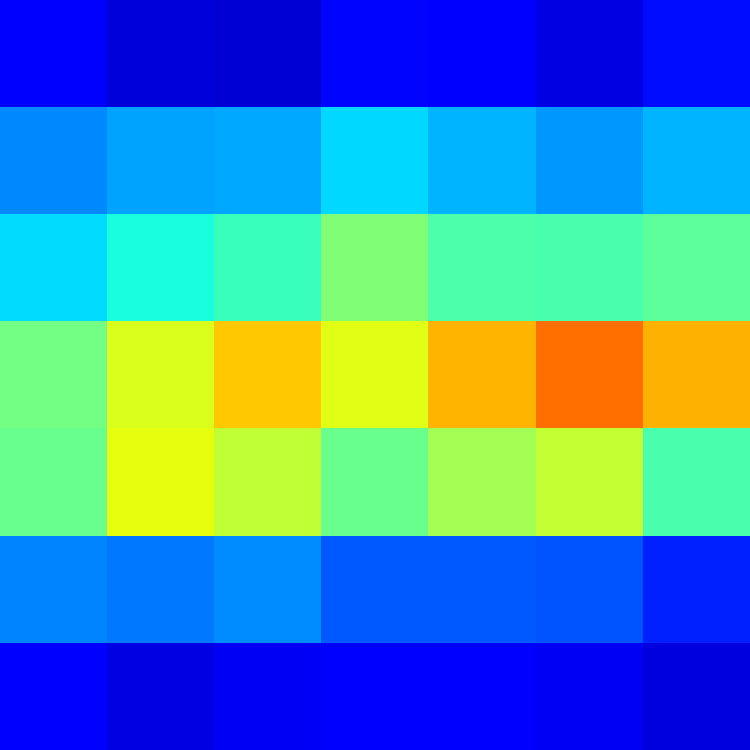}
& \gmapimg{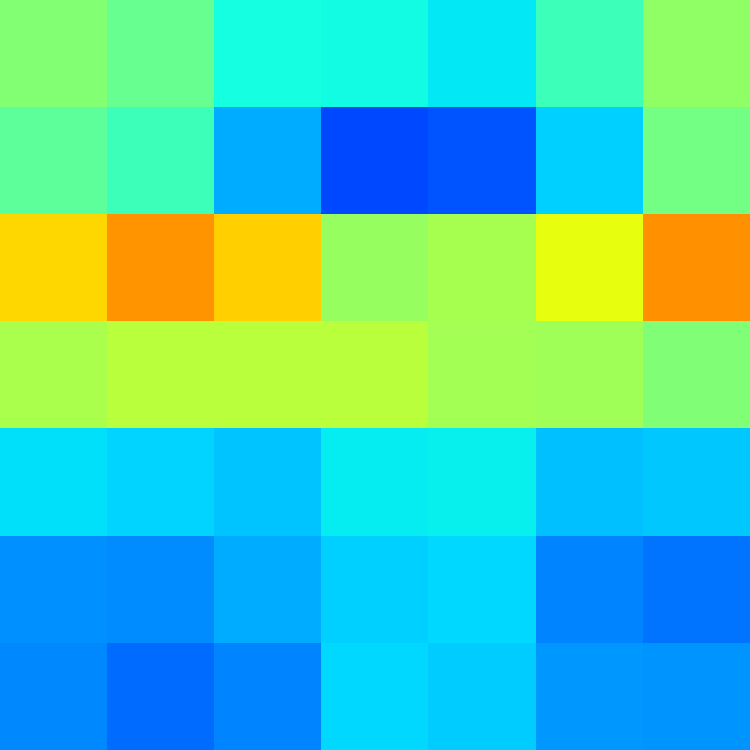}
& \gmapimg{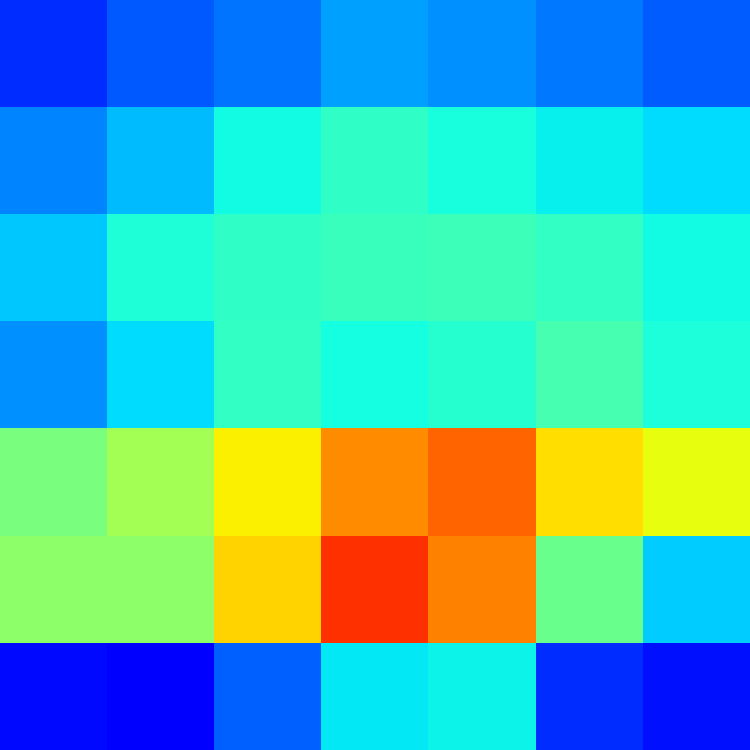}
& \gmapimg{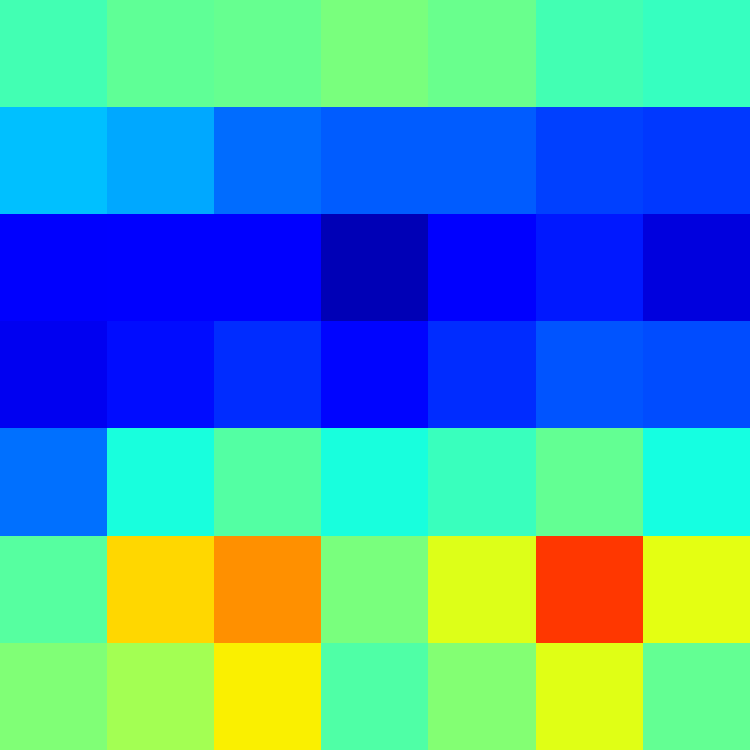}
& \gmapimg{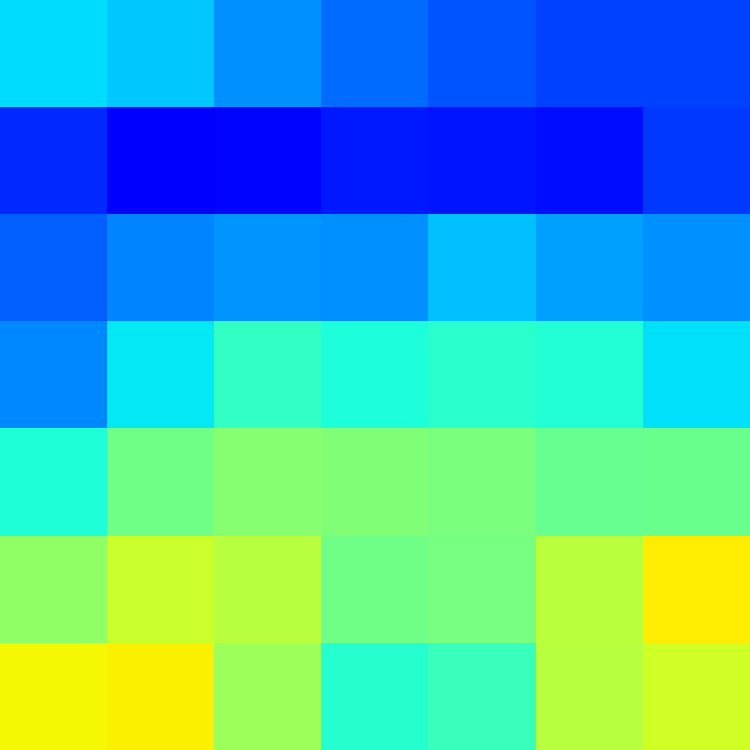}
& \gmapimg{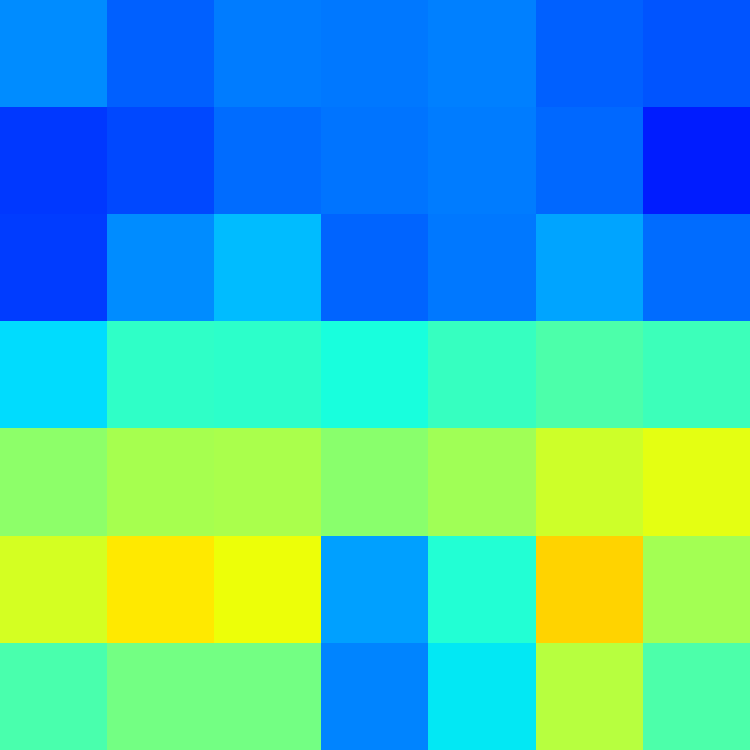}
& \gmapimg{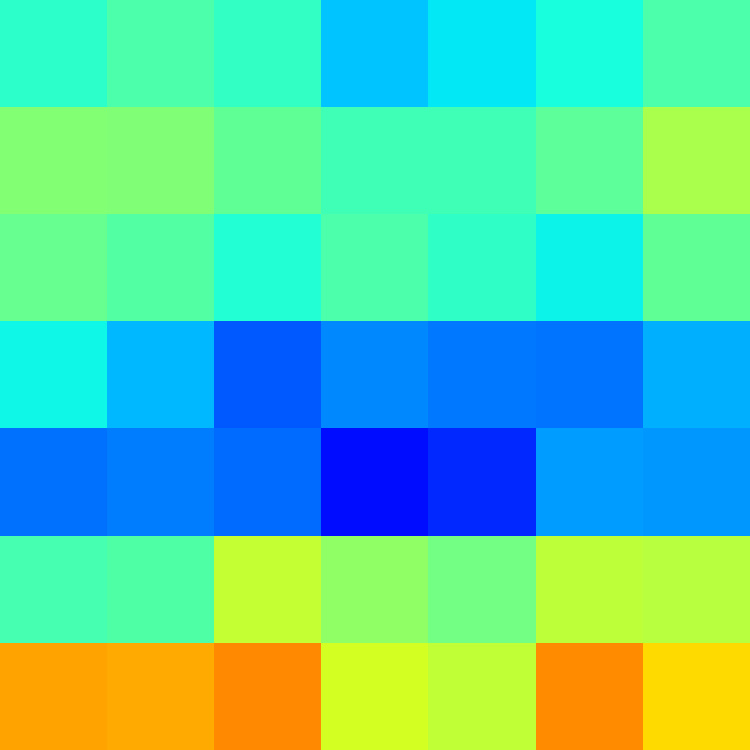}
& \gmapimg{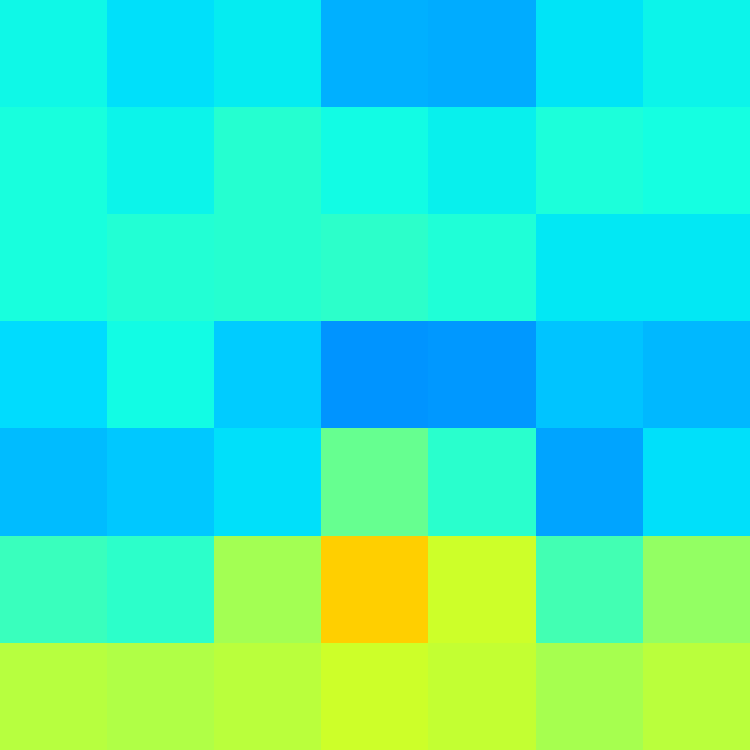}
& \gmapimg{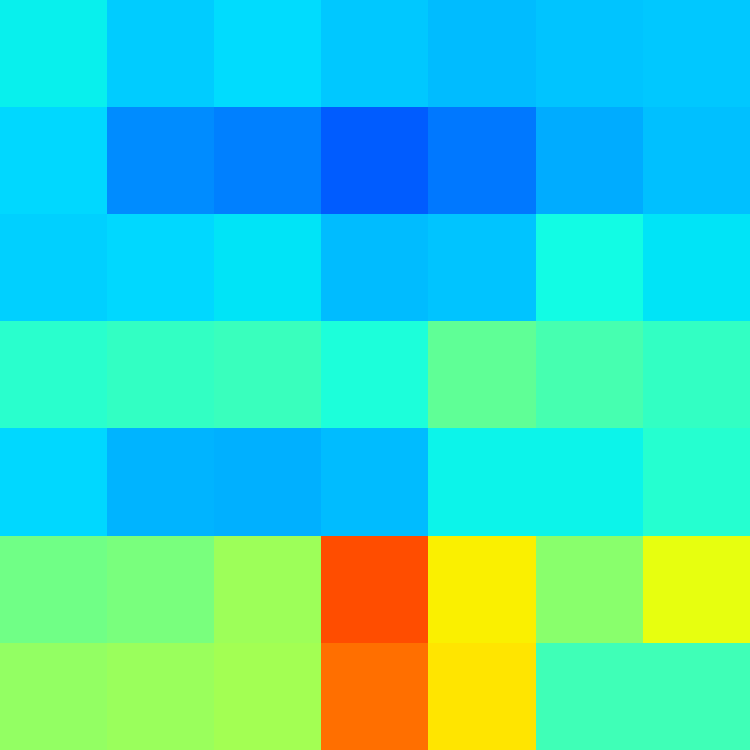}
\\
&
AU1 & AU2 & AU4 & AU6 & AU7 & AU10 & AU12 & AU14 & AU15 & AU17 & AU23 & AU24
\\
\end{tabular*}
}
\par\vspace{1mm}
\includegraphics[width=0.29\textwidth]{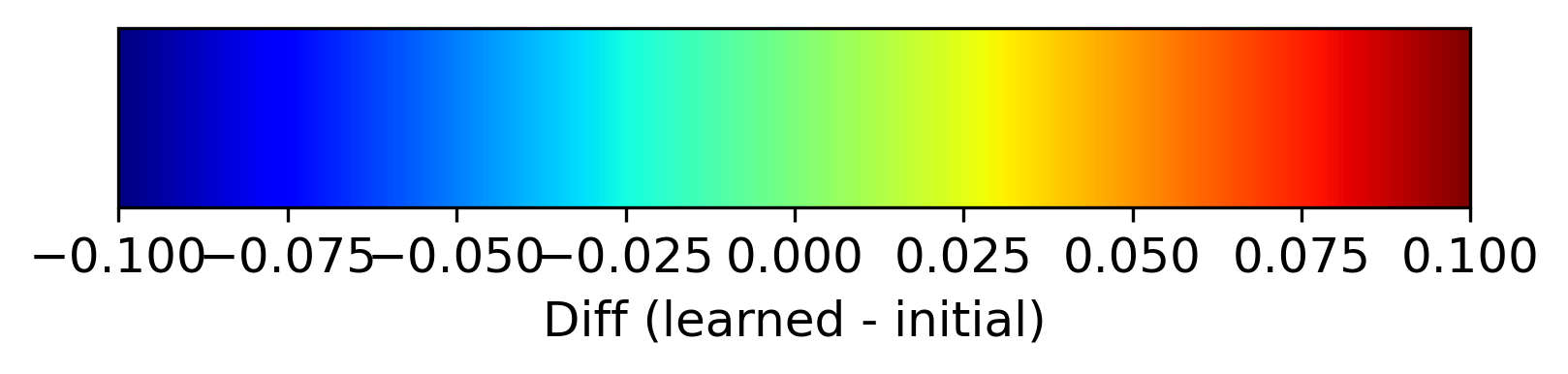}
\par\vspace{-1mm}
\caption{Learned updates of AU-specific spatial modulation maps under
different initialization strengths on BP4D.
Rows correspond to $\beta=1$, $1.5$, $2$, and $2.5$, and columns correspond
to the 12 target AUs.
Each map shows
$\Delta\mathbf{G}_n=\mathbf{G}_n-\mathbf{G}_{n,\mathrm{init}}$,
the difference between the learned modulation map and its initialization
at the corresponding $\beta$.
The shared color bar shows signed updates from $-0.100$ to $0.100$;
positive and negative values indicate increases and decreases relative
to the respective initialization.}
\label{fig:g_map_visualization}
\vspace{-3pt}
\end{figure*}

\begin{figure*}[!t]
\centering
\setlength{\tabcolsep}{0.6pt}
\renewcommand{\arraystretch}{1.1}
\def\paperimg#1{%
    \IfFileExists{#1}{%
        \raisebox{-.5\height}{\includegraphics[width=0.056\linewidth]{#1}}\rule[-0.028\linewidth]{0pt}{0.056\linewidth}%
    }{%
        \raisebox{-.5\height}{\fbox{\rule{0pt}{0.042\linewidth}\rule{0.055\linewidth}{0pt}}}\rule[-0.028\linewidth]{0pt}{0.056\linewidth}%
    }%
}
\resizebox{\textwidth}{!}{%
\scriptsize
\begin{tabular}{@{}c c cccccccccccc c@{}}
&
Input & AU1 & AU2 & AU4 & AU6 & AU7 & AU10 & AU12 & AU14 & AU15 & AU17 & AU23 & AU24 &
\\
\midrule
{\shortstack{ResNet\\50}}
&
\paperimg{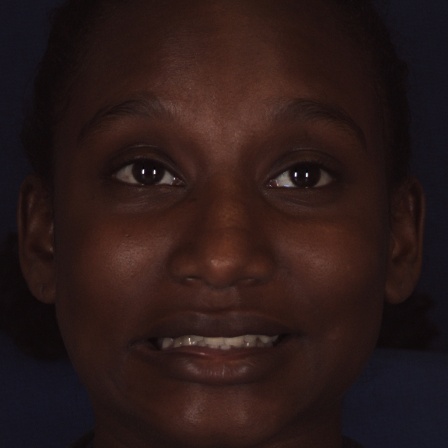}
&
\paperimg{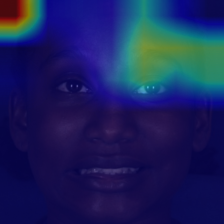}
&
\paperimg{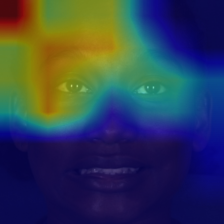}
&
\paperimg{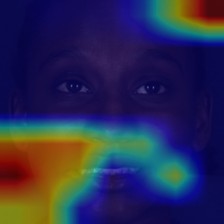}
&
\paperimg{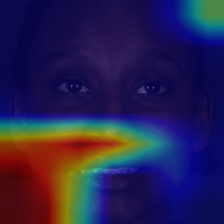}
&
\paperimg{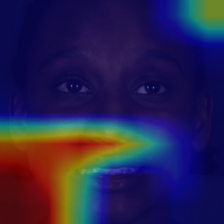}
&
\paperimg{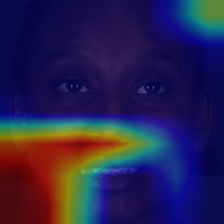}
&
\paperimg{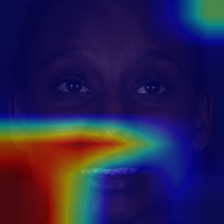}
&
\paperimg{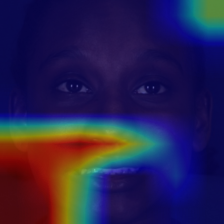}
&
\paperimg{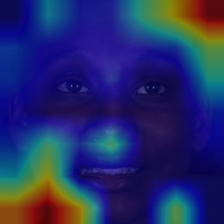}
&
\paperimg{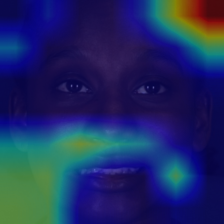}
&
\paperimg{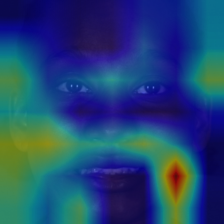}
&
\paperimg{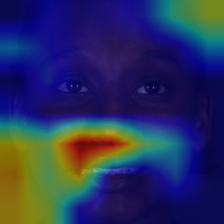}
&
\\[5.5mm]
MDHR
&
\paperimg{figures/vis_paper_vs/2688_AU1.jpg}
&
\paperimg{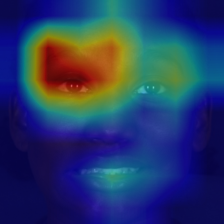}
&
\paperimg{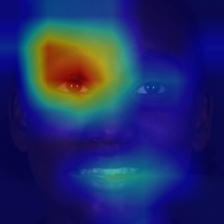}
&
\paperimg{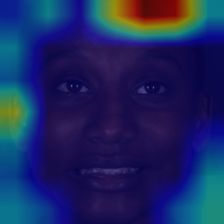}
&
\paperimg{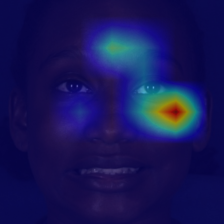}
&
\paperimg{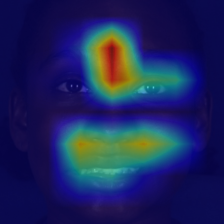}
&
\paperimg{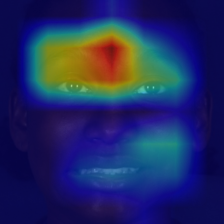}
&
\paperimg{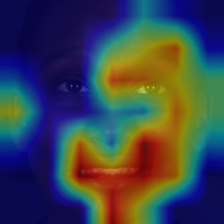}
&
\paperimg{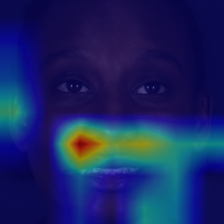}
&
\paperimg{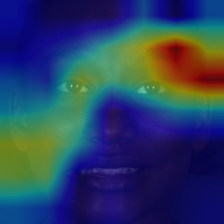}
&
\paperimg{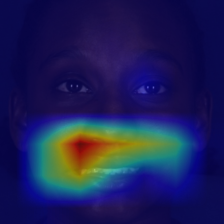}
&
\paperimg{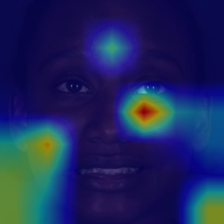}
&
\paperimg{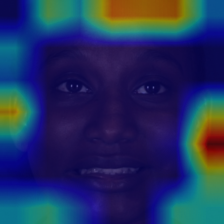}
&
\\[5.5mm]
VSMM
&
\paperimg{figures/vis_paper_vs/2688_AU1.jpg}
&
\paperimg{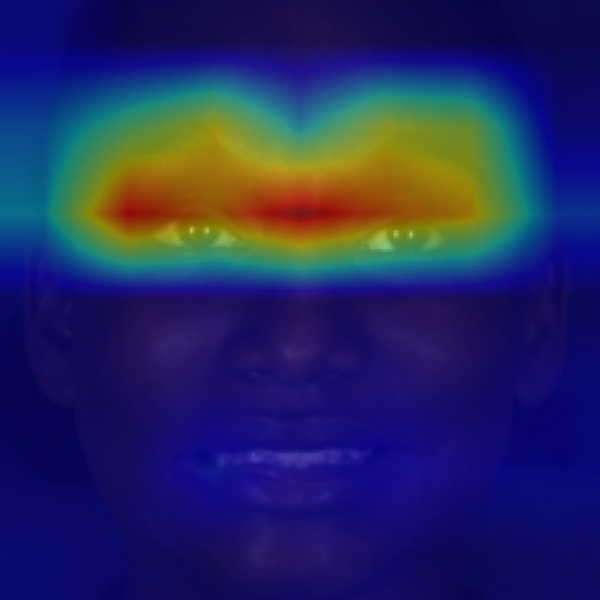}
&
\paperimg{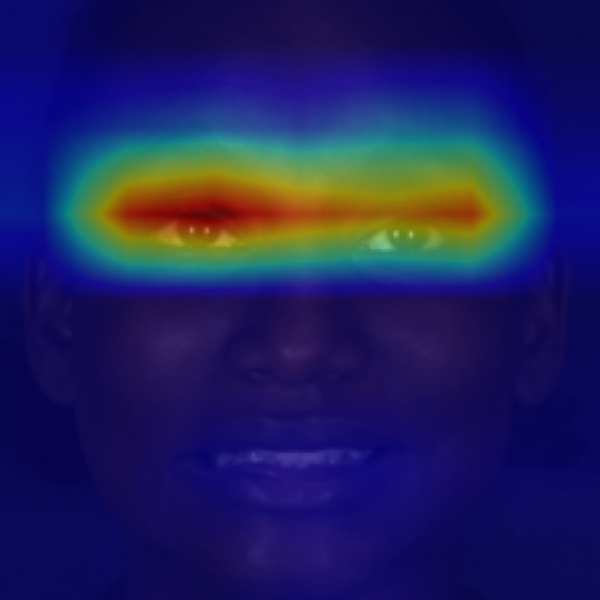}
&
\paperimg{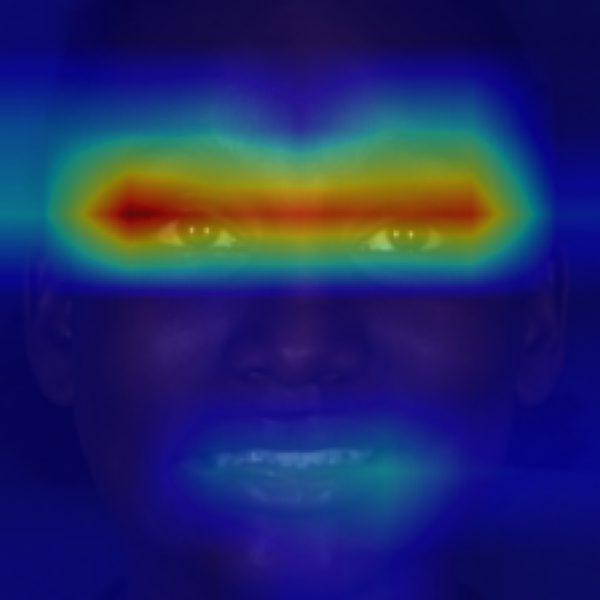}
&
\paperimg{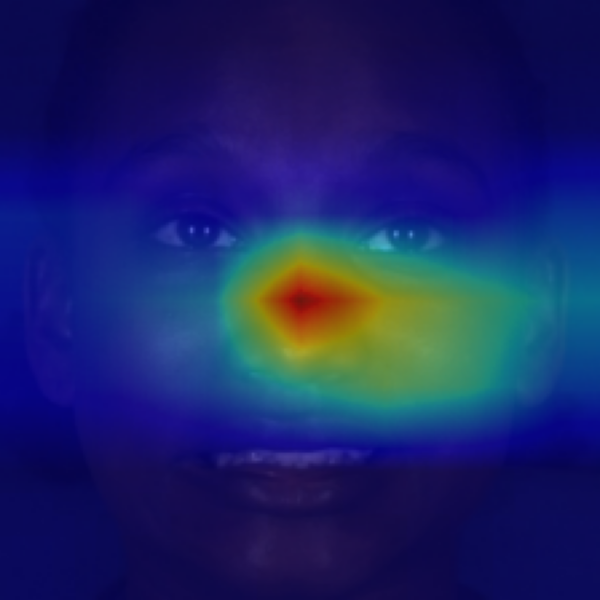}
&
\paperimg{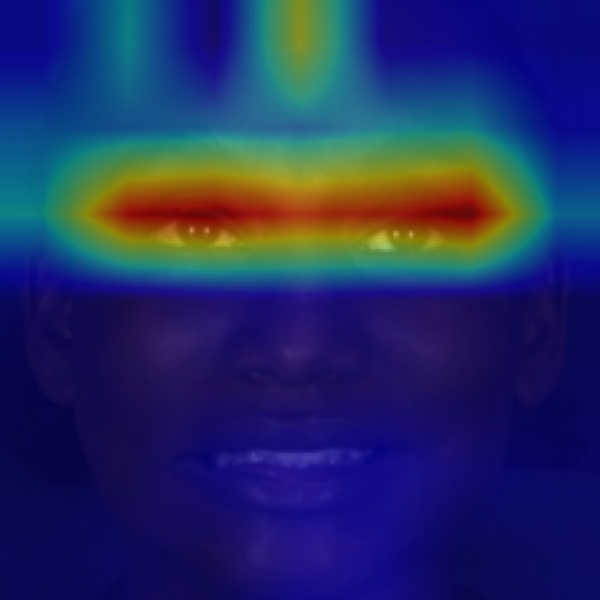}
&
\paperimg{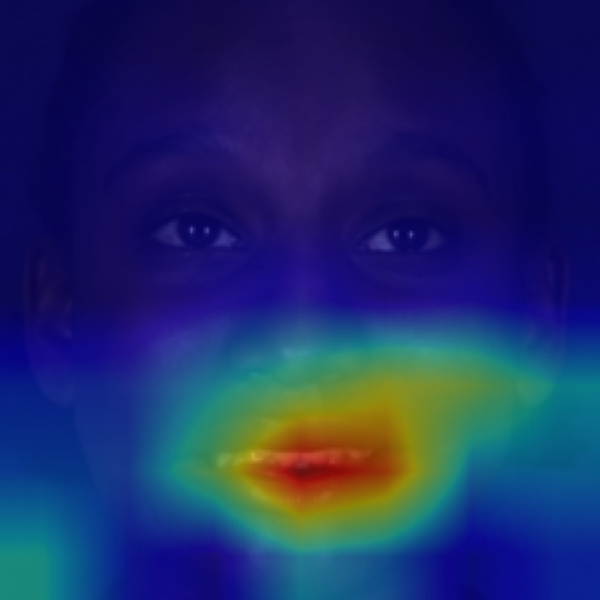}
&
\paperimg{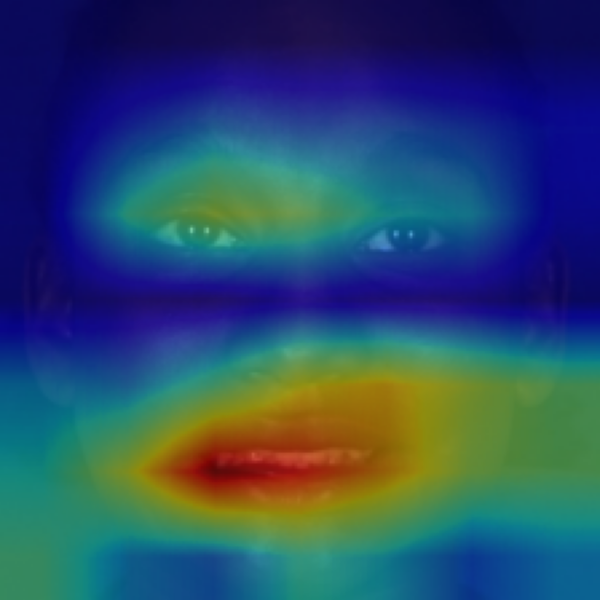}
&
\paperimg{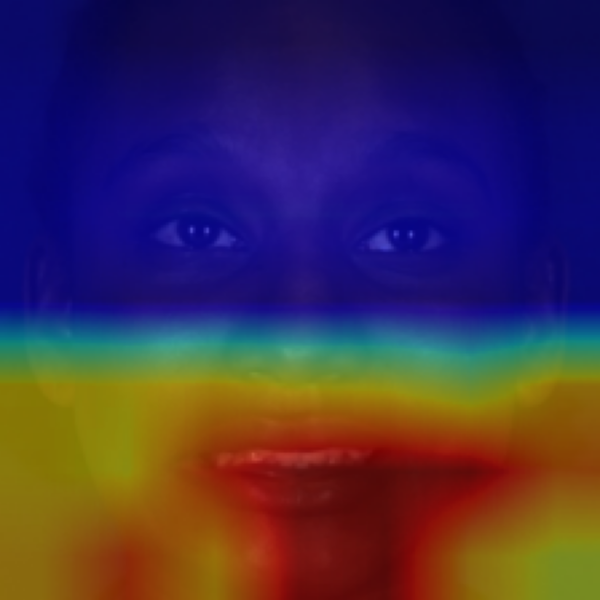}
&
\paperimg{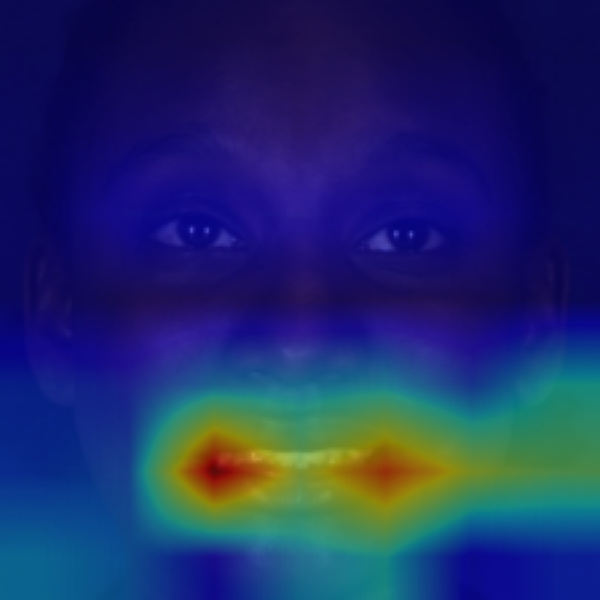}
&
\paperimg{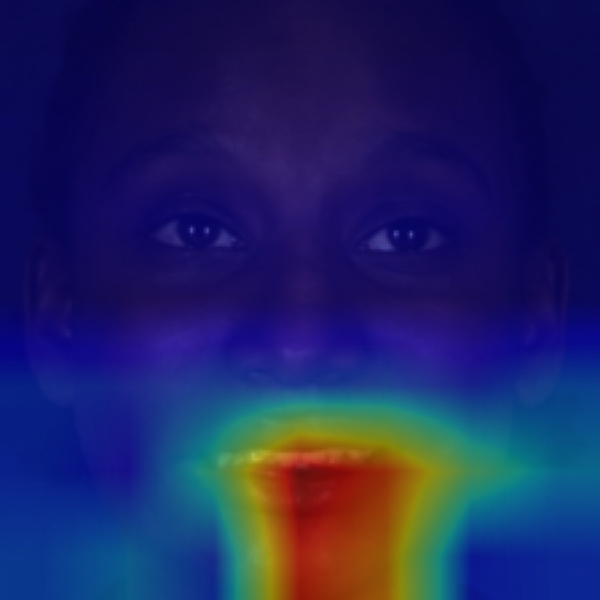}
&
\paperimg{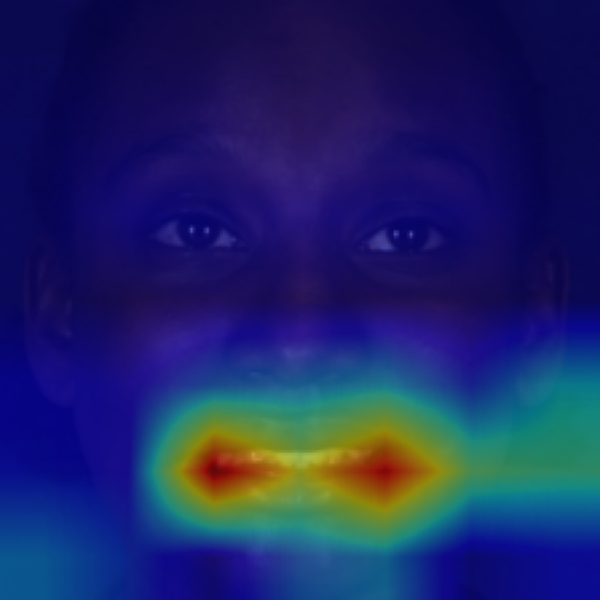}
&
\paperimg{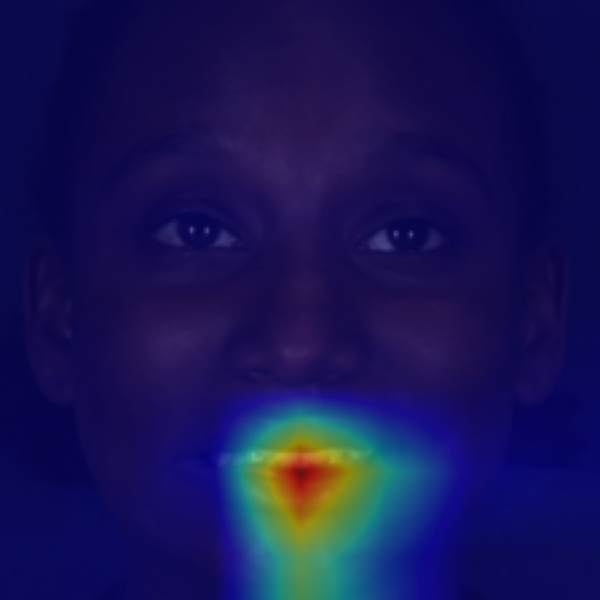}
&
\raisebox{-0.02\height}{\smash{\includegraphics[height=0.105\linewidth]{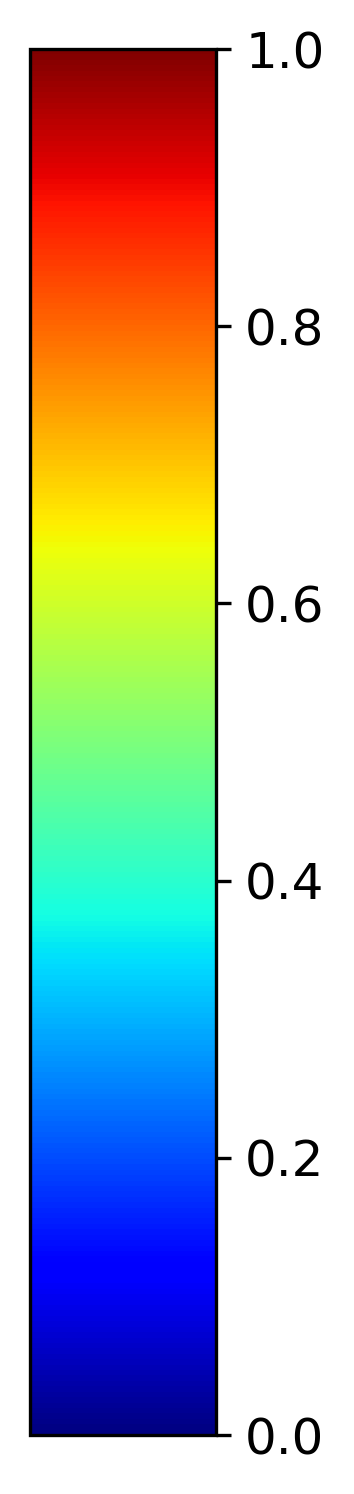}}}
\\
\end{tabular}
}
\caption{Visualization comparison of AU-specific activation maps on the
same input image.
Rows correspond to ResNet-50, MDHR, and VSMM, respectively.
The first column shows the input image, and the remaining columns show
activation maps for the corresponding AUs.
The proposed method produces more AU-specific responses around semantically relevant
facial regions.}
\label{fig:paper_vs_visualization}
\end{figure*}

\subsection{Visualization Results}

To examine the behavior of SMM, Fig.~\ref{fig:au_visualization}
visualizes the spatial responses associated with different AU classes.
The visualization is designed to examine whether the AU-specific
spatial modulation maps guide each query toward relevant facial regions.
We compare three SMM settings: without spatial modulation, with frozen
prior-initialized maps, and with learnable prior-initialized maps using
$\beta=2$.
The frozen setting keeps the modulation maps at their anatomical
initialization, whereas the learnable setting updates them during
end-to-end training. In both settings, attention responses also depend
on the input facial features through the query-key interactions.
For example, upper-face AUs are expected to activate regions around the
eyebrows and eyes, while lower-face AUs should respond more strongly to
the mouth and jaw regions.
These examples provide qualitative support for SMM guiding AU queries
to aggregate features from relevant facial regions.

Fig.~\ref{fig:g_map_visualization} compares the learned updates
$\Delta\mathbf{G}_n=\mathbf{G}_n-\mathbf{G}_{n,\mathrm{init}}$ for
$\beta\in\{1,1.5,2,2.5\}$ across all 12 BP4D AUs,
where $\mathbf{G}_n$ denotes the modulation map after training and
$\mathbf{G}_{n,\mathrm{init}}$ is its corresponding anatomical
initialization at the given $\beta$.
The shared color scale displays the signed changes
relative to each setting's own initialization.
The updates vary across spatial locations, AU categories, and
initialization strengths, illustrating how training adjusts the
prior-initialized modulation maps under different settings.
These maps visualize parameter adaptation; the magnitude of an update
alone does not establish its benefit to AU detection.
The performance evidence is provided by
Table~\ref{tab:qst_ablation_results}, where learnable maps outperform
frozen maps at every tested $\beta$. The best tested setting is
$\beta=2$, with an average F1-score of $67.8\%$, compared with
$67.5\%$ for frozen maps at the same initialization strength.

Fig.~\ref{fig:paper_vs_visualization} compares VSMM with ResNet-50
and MDHR on the same input image.
Compared with the baseline backbone and the temporal relation-based
method, VSMM shows more focused AU-specific activation responses in
these examples. This observation is consistent with SMM guiding AU
queries to aggregate features from relevant facial regions.

\FloatBarrier
\section{Conclusion}

This paper presented VSMM, a framework for facial AU detection designed to
address two representation needs: aggregating context across facial regions
and associating shared dense facial features with individual AU categories.
VSMM employs VMamba as the visual encoder to aggregate facial context across
spatial locations through two-dimensional selective scanning. Its features
are combined with multi-scale temporal differences to provide dense facial
features for subsequent AU-specific modeling. To transform these dense facial
features into AU-specific representations, the Spatial Modulation Module
(SMM) uses AU-specific learnable spatial maps initialized from anatomical
region priors and optimized end-to-end. These maps modulate query-token
attention logits before softmax, guiding each AU query to aggregate features
from relevant facial regions. Graph attention and temporal convolution
further refine the AU-specific representations for frame-level prediction.
Experiments on BP4D and DISFA demonstrate that VSMM achieves state-of-the-art
performance in facial AU detection. Backbone comparisons and scanning
ablations support the use of VMamba and broader spatial scanning in the
evaluated settings, while spatial-modulation ablations support combining
anatomical prior initialization with learnable adaptation for AU-specific
feature aggregation.

\FloatBarrier
\nocite{*}
\bibliographystyle{IEEEtran}
\bibliography{references}

@IEEEtranBSTCTL{IEEEfullAuthorNames,
  CTLdash_repeated_names = "no"
}

@book{Ekman1978FACS,
  author    = {Paul Ekman and Wallace V. Friesen},
  title     = {Facial Action Coding System: A Technique for the Measurement of Facial Movement},
  publisher = {Consulting Psychologists Press},
  address = {Palo Alto, CA, USA},
  year      = {1978}
}

@article{zhang2014bp4d,
  title={Bp4d-spontaneous: a high-resolution spontaneous 3d dynamic facial expression database},
  author={Zhang, Xing and Yin, Lijun and Cohn, Jeffrey F and Canavan, Shaun and Reale, Michael and Horowitz, Andy and Liu, Peng and Girard, Jeffrey M},
  journal={Image and Vision Computing},
  volume={32},
  number={10},
  pages={692--706},
  year={2014},
  publisher={Elsevier}
}

@article{mavadati2013disfa,
  title={Disfa: A spontaneous facial action intensity database},
  author={Mavadati, S Mohammad and Mahoor, Mohammad H and Bartlett, Kevin and Trinh, Philip and Cohn, Jeffrey F},
  journal={IEEE Transactions on Affective Computing},
  volume={4},
  number={2},
  pages={151--160},
  year={2013},
  publisher={IEEE}
}

@article{zhi2020comprehensive,
  title={A comprehensive survey on automatic facial action unit analysis},
  author={Zhi, Ruicong and Liu, Mengyi and Zhang, Dezheng},
  journal={The Visual Computer},
  volume={36},
  number={5},
  pages={1067--1093},
  year={2020},
  publisher={Springer}
}

@article{gu2023mamba,
  title={Mamba: Linear-time sequence modeling with selective state spaces},
  author={Gu, Albert and Dao, Tri},
  journal={arXiv preprint arXiv:2312.00752},
  year={2023}
}

@inproceedings{liu2024vmamba,
  title={{VMamba}: Visual state space model},
  author={Liu, Yue and Tian, Yunjie and Zhao, Yuzhong and Yu, Hongtian and Xie, Lingxi and Wang, Yaowei and Ye, Qixiang and Jiao, Jianbin and Liu, Yunfan},
  booktitle = {Advances in Neural Information Processing Systems},
  volume={37},
  pages={103031--103063},
  year={2024}
}

@inproceedings{wang2024multi,
  title={Multi-scale dynamic and hierarchical relationship modeling for facial action units recognition},
  author={Wang, Zihan and Song, Siyang and Luo, Cheng and Deng, Songhe and Xie, Weicheng and Shen, Linlin},
  booktitle={2024 IEEE/CVF Conference on Computer Vision and Pattern Recognition (CVPR)},
  pages={1270--1280},
  year={2024},
  organization={IEEE}
}

@inproceedings{velivckovic2017graph,
title={Graph Attention Networks},
author={Petar Veličković and Guillem Cucurull and Arantxa Casanova and Adriana Romero and Pietro Liò and Yoshua Bengio},
booktitle={International Conference on Learning Representations},
year={2018},
url={https://openreview.net/forum?id=rJXMpikCZ},
}

@article{yang2023toward,
  title={Toward robust facial action units’ detection},
  author={Yang, Jing and Hristov, Yordan and Shen, Jie and Lin, Yiming and Pantic, Maja},
  journal={Proceedings of the IEEE},
  volume={111},
  number={10},
  pages={1198--1214},
  year={2023},
  publisher={IEEE}
}

@article{shao2025facial,
  title={Facial action unit detection by adaptively constraining self-attention and causally deconfounding sample},
  author={Shao, Zhiwen and Zhu, Hancheng and Zhou, Yong and Xiang, Xiang and Liu, Bing and Yao, Rui and Ma, Lizhuang},
  journal={International Journal of Computer Vision},
  volume={133},
  number={4},
  pages={1711--1726},
  year={2025},
  publisher={Springer}
}

@article{shao2022facial,
  title={Facial action unit recognition by prior and adaptive attention},
  author={Shao, Zhiwen and Zhou, Yong and Zhu, Hancheng and Du, Wen-Liang and Yao, Rui and Chen, Hao},
  journal={Electronics},
  volume={11},
  number={19},
  pages={3047},
  year={2022},
  publisher={MDPI}
}

@inproceedings{shao2018deep,
  title={Deep adaptive attention for joint facial action unit detection and face alignment},
  author={Shao, Zhiwen and Liu, Zhilei and Cai, Jianfei and Ma, Lizhuang},
  booktitle={European conference on computer vision},
  pages={725--740},
  year={2018},
  organization={Springer}
}

@article{chang2024facial,
  author={Chang, Yanan and Zhang, Caichao and Wu, Yi and Wang, Shangfei},
  journal={IEEE Transactions on Affective Computing}, 
  title={Facial Action Unit Recognition Enhanced by Text Descriptions of FACS}, 
  year={2025},
  volume={16},
  number={2},
  pages={814-826},
  doi={10.1109/TAFFC.2024.3470524}}

@article{liu2024multi,
  author={Liu, Xin and Yuan, Kaishen and Niu, Xuesong and Shi, Jingang and Yu, Zitong and Yue, Huanjing and Yang, Jingyu},
  journal={IEEE Transactions on Affective Computing}, 
  title={Multi-Scale Promoted Self-Adjusting Correlation Learning for Facial Action Unit Detection}, 
  year={2025},
  volume={16},
  number={2},
  pages={697-711},
  doi={10.1109/TAFFC.2024.3460538}}

@article{shao2026constrained,
  title={Constrained and directional ensemble attention for facial action unit detection},
  author={Shao, Zhiwen and Chen, Bikuan and Zhou, Yong and Shi, Xuehuai and Li, Canlin and Ma, Lizhuang and Yeung, Dit-Yan},
  journal={Pattern Recognition},
  volume={169},
  pages={111904},
  year={2026},
  publisher={Elsevier}
}

@article{song2025region,
  title={Region attention and label embedding for facial action unit detection},
  author={Song, Wei and Li, Dong},
  journal={Multimedia Systems},
  volume={31},
  number={2},
  pages={118},
  year={2025},
  publisher={Springer}
}

@article{huang2025facial,
author={Huang, Zihao and Gao, Jian and Cai, Wentian and Chen, Yandan and Hu, Xiping and Gao, Ping and Gao, Ying},
  journal={IEEE Transactions on Affective Computing}, 
  title={Facial AU Recognition With Feature-Based AU Localization and Confidence-Based Relation Mining}, 
  year={2026},
  volume={17},
  number={1},
  pages={616-629},
  doi={10.1109/TAFFC.2025.3628680}}

@article{shao2023facial,
  title={Facial action unit detection via adaptive attention and relation},
  author={Shao, Zhiwen and Zhou, Yong and Cai, Jianfei and Zhu, Hancheng and Yao, Rui},
  journal={IEEE Transactions on Image Processing},
  volume={32},
  pages={3354--3366},
  year={2023},
  publisher={IEEE}
}

@article{zeng2025aq,
  title={Aq-csl: Attention querying facial action unit detection net with cross subject learning},
  author={Zeng, Wangding and Ji, Yuanpeng and Chen, Donghao and Zhang, Honggang},
  journal={Signal, Image and Video Processing},
  volume={19},
  number={14},
  pages={1197},
  year={2025},
  publisher={Springer}
}

@inproceedings{zhao2016deep,
  title={Deep region and multi-label learning for facial action unit detection},
  author={Zhao, Kaili and Chu, Wen-Sheng and Zhang, Honggang},
  booktitle={Proceedings of the IEEE conference on computer vision and pattern recognition},
  pages={3391--3399},
  year={2016}
}

@article{li2018eac,
  title={Eac-net: Deep nets with enhancing and cropping for facial action unit detection},
  author={Li, Wei and Abtahi, Farnaz and Zhu, Zhigang and Yin, Lijun},
  journal={IEEE transactions on pattern analysis and machine intelligence},
  volume={40},
  number={11},
  pages={2583--2596},
  year={2018},
  publisher={IEEE}
}

@inproceedings{li2017action,
  author={Li, Wei and Abtahi, Farnaz and Zhu, Zhigang},
  booktitle={2017 IEEE Conference on Computer Vision and Pattern Recognition (CVPR)}, 
  title={Action Unit Detection with Region Adaptation, Multi-labeling Learning and Optimal Temporal Fusing}, 
  year={2017},
  volume={},
  number={},
  pages={6766-6775},
  doi={10.1109/CVPR.2017.716}}

@article{shao2021jaa,
  title={JAA-Net: Joint facial action unit detection and face alignment via adaptive attention},
  author={Shao, Zhiwen and Liu, Zhilei and Cai, Jianfei and Ma, Lizhuang},
  journal={International Journal of Computer Vision},
  volume={129},
  number={2},
  pages={321--340},
  year={2021},
  publisher={Springer}
}

@inproceedings{yang2021exploiting,
  title={Exploiting semantic embedding and visual feature for facial action unit detection},
  author={Yang, Huiyuan and Yin, Lijun and Zhou, Yi and Gu, Jiuxiang},
  booktitle={Proceedings of the IEEE/CVF Conference on Computer Vision and Pattern Recognition},
  year={2021},
  organization={Institute of Electrical and Electronics Engineers}
}

@inproceedings{luo2022learning,
  title     = {Learning Multi-dimensional Edge Feature-based AU Relation Graph for Facial Action Unit Recognition},
  author    = {Luo, Cheng and Song, Siyang and Xie, Weicheng and Shen, Linlin and Gunes, Hatice},
  booktitle = {Proceedings of the Thirty-First International Joint Conference on
               Artificial Intelligence, {IJCAI-22}},
  publisher = {International Joint Conferences on Artificial Intelligence Organization},
  editor    = {Luc De Raedt},
  pages     = {1239--1246},
  year      = {2022},
  month     = {7},
  note      = {Main Track},
  doi       = {10.24963/ijcai.2022/173},
  url       = {https://doi.org/10.24963/ijcai.2022/173},
}

@inproceedings{yu2023local,
  title={Local region perception and relationship learning combined with feature fusion for facial action unit detection},
  author={Yu, Jun and Li, Renda and Cai, Zhongpeng and Zhao, Gongpeng and Xie, Guochen and Zhu, Jichao and Zhu, Wangyuan and Ling, Qiang and Wang, Lei and Wang, Cong and others},
  booktitle={2023 IEEE/CVF Conference on Computer Vision and Pattern Recognition Workshops (CVPRW)},
  pages={5785--5792},
  year={2023},
  organization={IEEE}
}

@inproceedings{he2016deep,
author = {He, Kaiming and Zhang, Xiangyu and Ren, Shaoqing and Sun, Jian},
title = {Deep Residual Learning for Image Recognition},
booktitle = {Proceedings of the IEEE Conference on Computer Vision and Pattern Recognition (CVPR)},
pages = {770--778},
month = {June},
year = {2016}
}

@inproceedings{wang2018non,
author={Wang, Xiaolong and Girshick, Ross and Gupta, Abhinav and He, Kaiming},
  booktitle={2018 IEEE/CVF Conference on Computer Vision and Pattern Recognition}, 
  title={Non-local Neural Networks}, 
  year={2018},
  volume={},
  number={},
  pages={7794-7803},
  doi={10.1109/CVPR.2018.00813}}

@inproceedings{vaswani2017attention,
 author = {Vaswani, Ashish and Shazeer, Noam and Parmar, Niki and Uszkoreit, Jakob and Jones, Llion and Gomez, Aidan N and Kaiser, {\L}ukasz and Polosukhin, Illia},
 booktitle = {Advances in Neural Information Processing Systems},
 editor = {I. Guyon and von Luxburg, Ulrike and S. Bengio and H. Wallach and R. Fergus and S. Vishwanathan and R. Garnett},
 pages = {},
 publisher = {Curran Associates, Inc.},
 title = {Attention is All you Need},
 url = {https://proceedings.neurips.cc/paper_files/paper/2017/file/3f5ee243547dee91fbd053c1c4a845aa-Paper.pdf},
 volume = {30},
 year = {2017}
}

@inproceedings{dosovitskiy2020image,
title={An Image is Worth 16x16 Words: Transformers for Image Recognition at Scale},
author={Alexey Dosovitskiy and Lucas Beyer and Alexander Kolesnikov and Dirk Weissenborn and Xiaohua Zhai and Thomas Unterthiner and Mostafa Dehghani and Matthias Minderer and Georg Heigold and Sylvain Gelly and Jakob Uszkoreit and Neil Houlsby},
booktitle={International Conference on Learning Representations},
year={2021},
url={https://openreview.net/forum?id=YicbFdNTTy}
}

@inproceedings{zhu2024vision,
  title = 	 {Vision Mamba: Efficient Visual Representation Learning with Bidirectional State Space Model},
  author =       {Zhu, Lianghui and Liao, Bencheng and Zhang, Qian and Wang, Xinlong and Liu, Wenyu and Wang, Xinggang},
  booktitle = 	 {Proceedings of the 41st International Conference on Machine Learning},
  pages = 	 {62429--62442},
  year = 	 {2024},
  editor = 	 {Salakhutdinov, Ruslan and Kolter, Zico and Heller, Katherine and Weller, Adrian and Oliver, Nuria and Scarlett, Jonathan and Berkenkamp, Felix},
  volume = 	 {235},
  series = 	 {Proceedings of Machine Learning Research},
  month = 	 {21--27 Jul},
  publisher =    {PMLR},
  url = 	 {https://proceedings.mlr.press/v235/zhu24f.html}
}

@article{zhao2024khfa,
  title={KHFA: Knowledge-driven hierarchical feature alignment framework for subject-invariant facial action unit detection},
  author={Zhao, Huijuan and He, Shuangjiang and Du, Congju and Liu, Linyun and Yu, Li},
  journal={IEEE Transactions on Instrumentation and Measurement},
  volume={73},
  pages={1--14},
  year={2024},
  publisher={IEEE}
}

@inproceedings{li2025facial,
  title={Facial Action Unit Detection Based on Differential Attention and Spatial-Temporal Interactive Fusion},
  author={Li, Xiuzhen and Zhang, Peng and Zhao, Wei and Li, Jian and Wang, Fuqiang and Li, Ye and Wu, Xiaoming},
  booktitle={2025 IEEE International Conference on Systems, Man, and Cybernetics (SMC)},
  pages={7422--7427},
  year={2025},
  organization={IEEE}
}

@article{sumsion5180672meta,
AUTHOR = {Sumsion, Andrew and Lee, Dah-Jye},
TITLE = {A Meta-Learner Based on the Combination of Stacking Ensembles and a Mixture of Experts for Balancing Action Unit Recognition},
JOURNAL = {Electronics},
VOLUME = {14},
YEAR = {2025},
NUMBER = {13},
ARTICLE-NUMBER = {2665},
URL = {https://www.mdpi.com/2079-9292/14/13/2665},
ISSN = {2079-9292},
DOI = {10.3390/electronics14132665}
}

@article{li2026hierarchical,
  title={Hierarchical vision-language interaction for facial action unit detection},
  author={Li, Yong and Ren, Yi and Zhang, Yizhe and Zhang, Wenhua and Zhang, Tianyi and Jiang, Muyun and Xie, Guo-Sen and Guan, Cuntai},
  journal={IEEE Transactions on Affective Computing},
  year={2026},
  publisher={IEEE}
}

@inproceedings{yi2024multi,
  title={Multi-head Attention Mechanism and Dynamic Semantic Graph Convolution for Facial Action Unit Intensity Estimation},
  author={Yi, Na and Guo, Shaoxiang and Lv, Qingxuan and Wang, Ting and Zhang, Shu and Dong, Junyu},
  booktitle={2024 International Conference on Identification, Information and Knowledge in the Internet of Things (IIKI)},
  pages={248--253},
  year={2024},
  organization={IEEE}
}

@article{an2024learning,
  title={Learning facial expression-aware global-to-local representation for robust action unit detection},
  author={An, Rudong and Jin, Aobo and Chen, Wei and Zhang, Wei and Zeng, Hao and Deng, Zhigang and Ding, Yu},
  journal={Applied Intelligence},
  volume={54},
  number={2},
  pages={1405--1425},
  year={2024},
  publisher={Springer}
}

@article{niu2024facial,
  title={Facial paralysis symptom detection based on facial action unit},
  author={Niu, Hequn and Liu, Jipeng and Sun, Xuhui and Zhao, Xiangtao and Liu, Yinhua},
  journal={IEEE Access},
  volume={12},
  pages={52400--52413},
  year={2024},
  publisher={IEEE}
}

@article{mao2025facial,
  title={Facial action units as a joint dataset training bridge for facial expression recognition},
  author={Mao, Shuyi and Li, Xinpeng and Zhang, Fan and Peng, Xiaojiang and Yang, Yang},
  journal={IEEE Transactions on Multimedia},
  volume={27},
  pages={3331--3342},
  year={2025},
  publisher={IEEE}
}

@article{cakir2025enhanced,
  title={Enhanced facial action unit detection with adaptable patch sizes on representative landmarks},
  author={Cakir, Duygu and Yilmaz, Gorkem and Arica, Nafiz},
  journal={Neural Computing and Applications},
  volume={37},
  number={5},
  pages={3777--3791},
  year={2025},
  publisher={Springer}
}

@inproceedings{yuan2024auformer,
  title={Auformer: Vision transformers are parameter-efficient facial action unit detectors},
  author={Yuan, Kaishen and Yu, Zitong and Liu, Xin and Xie, Weicheng and Yue, Huanjing and Yang, Jingyu},
  booktitle={European Conference on Computer Vision},
  pages={427--445},
  year={2025},
  organization={Springer}
}

@inproceedings{liang2024facial,
  title={Facial action unit detection with the semantic prompt},
  author={Liang, Chenyue and Zeng, Jiabei and He, Mingjie and Jiang, Dongmei and Shan, Shiguang},
  booktitle={2024 IEEE International Conference on Multimedia and Expo (ICME)},
  pages={1--6},
  year={2024},
  organization={IEEE}
}

@article{sumsion2026elegant,
  title={Elegant: Combining simultaneous node and edge generation with landmark multi-task learning for facial action unit recognition},
  author={Sumsion, Andrew and Lee, Dah-Jye},
  journal={Signal, Image and Video Processing},
  volume={20},
  number={15},
  pages={745},
  year={2026},
  publisher={Springer}
}

@article{shi2025towards,
  author={Shi, Mengxin and Zheng, Wenming},
  journal={IEEE Transactions on Affective Computing}, 
  title={Towards Identity-Independent Facial Action Unit Detection: Integrating Decoupled 3D Geometry With Textural Features}, 
  year={2026},
  volume={17},
  number={1},
  pages={482-496},
  doi={10.1109/TAFFC.2025.3625814}}

@article{shi2026fame,
  title={FAME: Frequency and motion extrapolation for robust multimodal facial action unit detection},
  author={Shi, Mengxin and Lu, Cheng and Hu, Zhangfeng and Chang, Hongli and Zhang, Jinghua and Zong, Yuan},
  journal={Pattern Recognition},
  pages={113594},
  year={2026},
  publisher={Elsevier}
}

@article{shang2025learning,
  title={Learning contrastive feature representations for facial action unit detection},
journal = {Pattern Recognition},
volume = {173},
note = {{Art. no.} 112746},
year = {2026},
issn = {0031-3203},
doi = {https://doi.org/10.1016/j.patcog.2025.112746},
url = {https://www.sciencedirect.com/science/article/pii/S0031320325014098},
author = {Ziqiao Shang and Bin Liu and Fengmao Lv and Fei Teng and Tianrui Li and Lan-Zhe Guo}
}

@article{lu2024leveraging,
  title={Leveraging synthetic data for generalizable and fair facial action unit detection},
  author={Lu, Liupei and Yin, Yufeng and Gu, Yuming and Wu, Yizhen and Prasad, Pratusha and Zhao, Yajie and Soleymani, Mohammad},
  journal={arXiv preprint arXiv:2403.10737},
  year={2024}
}

@article{yuan2026multi,
  title={Multi-Granularity Facial Emotional Representation With Unlabeled Data and Textual Supervision},
  author={Yuan, Kaishen and Yu, Zitong and Liu, Xin and Xing, Bohao and Zhang, Yuting and Xie, Weicheng and Shen, Linlin and Schuller, Bj{\"o}rn W},
  journal={IEEE Transactions on Image Processing},
  volume={35},
  pages={3479--3494},
  year={2026},
  publisher={IEEE}
}

@inproceedings{xing2025ttt,
  title={AU-TTT: Vision test-time training model for facial action unit detection},
  author={Xing, Bohao and Yuan, Kaishen and Yu, Zitong and Liu, Xin and K{\"a}lvi{\"a}inen, Heikki},
  booktitle={2025 IEEE International Conference on Multimedia and Expo (ICME)},
  pages={1--6},
  year={2025},
  organization={IEEE}
}

@article{tan2026global,
  title={Global--local co-regularization network for facial action unit detection},
  author={Tan, Yumei and Xia, Haiying and Song, Shuxiang},
  journal={Journal of Visual Communication and Image Representation},
  volume={116},
  pages={104728},
  year={2026},
  publisher={Elsevier}
}

@article{li2025beyond,
  title={Beyond overfitting: Doubly adaptive dropout for generalizable au detection},
  author={Li, Yong and Ren, Yi and Niu, Xuesong and Ding, Yi and Wei, Xiu-Shen and Guan, Cuntai},
  journal={IEEE Transactions on Affective Computing},
  volume={16},
  number={3},
  pages={1916--1928},
  year={2025},
  publisher={IEEE}
}

@inproceedings{liu2021swin,
  author={Liu, Ze and Lin, Yutong and Cao, Yue and Hu, Han and Wei, Yixuan and Zhang, Zheng and Lin, Stephen and Guo, Baining},
  booktitle={2021 IEEE/CVF International Conference on Computer Vision (ICCV)}, 
  title={Swin Transformer: Hierarchical Vision Transformer using Shifted Windows}, 
  year={2021},
  volume={},
  number={},
  pages={9992-10002},
  doi={10.1109/ICCV48922.2021.00986}}

@inproceedings{ge2024towards,
  title={Towards end-to-end explainable facial action unit recognition via vision-language joint learning},
  author={Ge, Xuri and Fu, Junchen and Chen, Fuhai and An, Shan and Sebe, Nicu and Jose, Joemon M},
  booktitle={Proceedings of the 32nd ACM International Conference on Multimedia},
  pages={8189--8198},
  year={2024}
}

@inproceedings{loshchilov2017decoupled,
title={Decoupled Weight Decay Regularization},
author={Ilya Loshchilov and Frank Hutter},
booktitle={International Conference on Learning Representations},
year={2019},
url={https://openreview.net/forum?id=Bkg6RiCqY7},
}

@inproceedings{deng2009imagenet,
  author={Deng, Jia and Dong, Wei and Socher, Richard and Li, Li-Jia and Kai Li and Li Fei-Fei},
  booktitle={2009 IEEE Conference on Computer Vision and Pattern Recognition}, 
  title={{ImageNet}: A large-scale hierarchical image database},
  year={2009},
  volume={},
  number={},
  pages={248-255},
  doi={10.1109/CVPR.2009.5206848}}

@article{xu2026av,
  title={AV-GRPO: Modality-Anchored Decoupling Diffusion Reinforcement Learning for Joint Audio-Video Generation},
  author={Xu, Zhiyu and Yan, Weilong and Shi, Yufei and Li, Shiyang and Liu, Yihao and Lam, Kin-Man and Cao, Yuewen},
  journal={arXiv preprint arXiv:2609.29816},
  year={2026}
}

@inproceedings{xu2026scieducator,
  title={SciEducator: Scientific Video Understanding and Educating via Deming-Cycle Multi-Agent System},
  author={Xu, Zhiyu and Yan, Weilong and Shi, Yufei and Meng, Xin and He, Tao and Zhuang, Huiping and Li, Ming and Fan, Hehe},
  booktitle={Proceedings of the IEEE/CVF Conference on Computer Vision and Pattern Recognition},
  pages={26497--26507},
  year={2026}
}

\begin{IEEEbiography}[{\includegraphics[width=1in,height=1.25in,keepaspectratio]{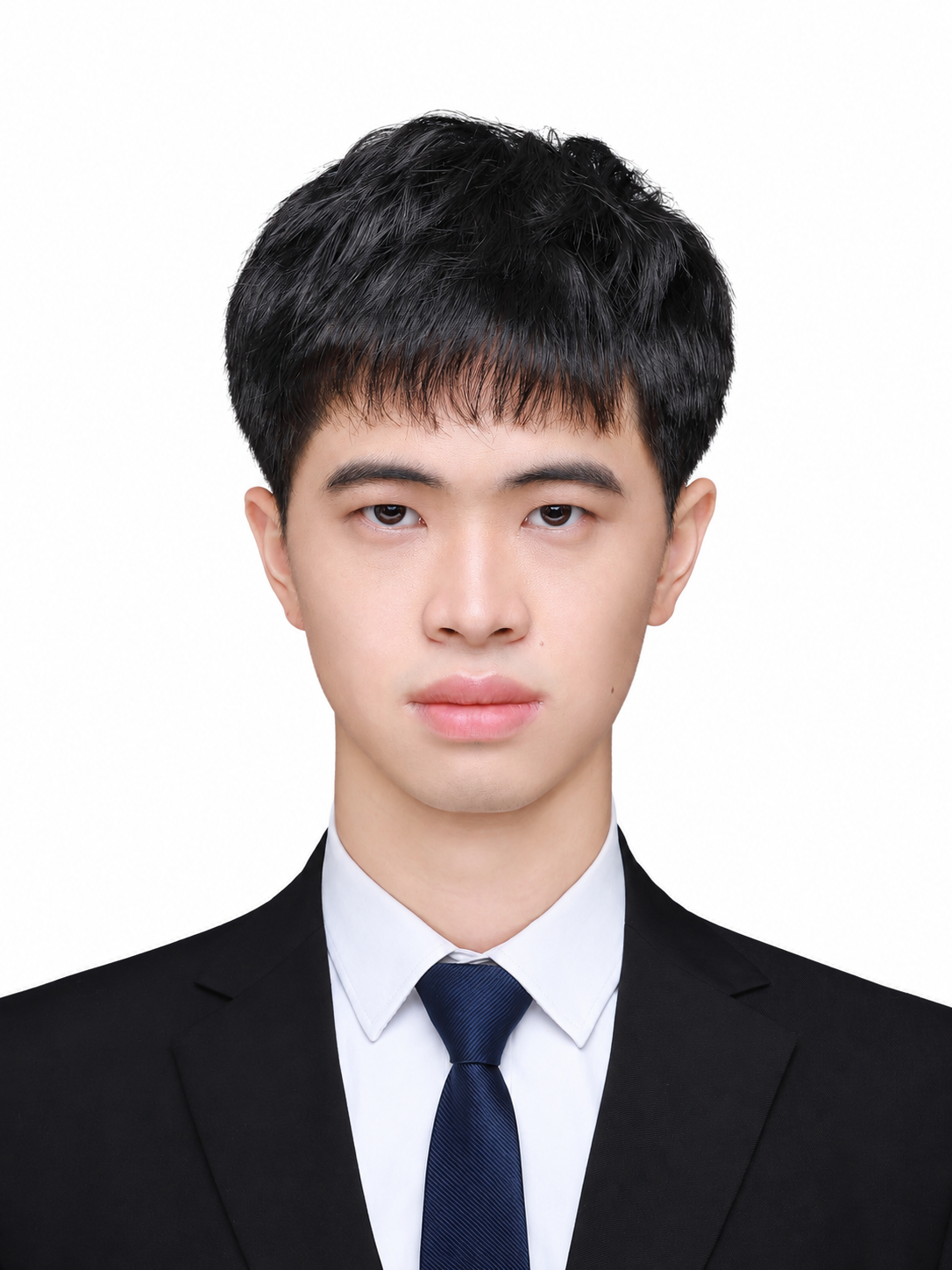}}]{Zeda Lu}
received the B.Eng. degree in information engineering from Guangdong
University of Technology, Guangzhou, China, where he is currently working
toward the M.Eng. degree in control science and engineering. His research interests
include image processing and deep learning.
\end{IEEEbiography}

\begin{IEEEbiography}[{\includegraphics[width=1in,height=1.25in,keepaspectratio]{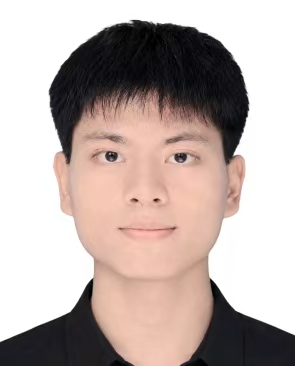}}]{Wanbing Liao}
received the B.Eng. degree in new energy science and engineering from
Shenzhen University, Shenzhen, China. He is currently working toward the
M.Eng. degree in control science and engineering at Guangdong University
of Technology, Guangzhou, China. His research interests include image
processing and deep learning.
\end{IEEEbiography}

\begin{IEEEbiography}[{\includegraphics[width=1in,height=1.25in,keepaspectratio]{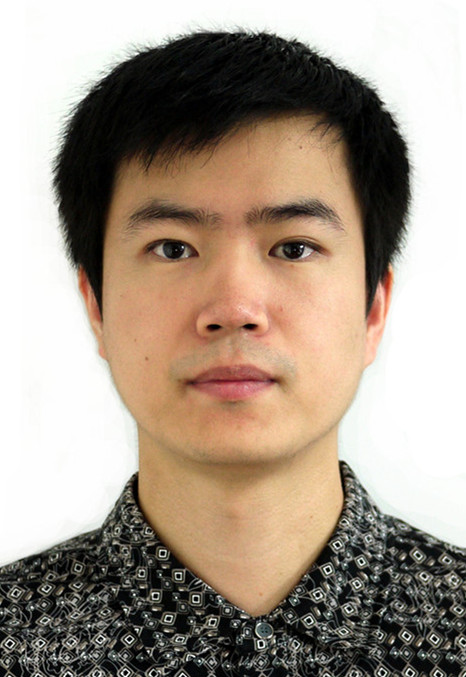}}]{Dong Li}
received his B.Eng. degree in computer science and the M.Sc. degree in
computer science from Tianjin University in 2006 and 2009, respectively,
and the Ph.D. degree from The Hong Kong Polytechnic University in 2014.
From 2015 to 2016, Dr. Li was a lecturer at the Faculty of Automation of
the Guangdong University of Technology. He has been an Associate Professor
in the Faculty of Automation of the Guangdong University of Technology
since 2016. His current research interests include computer vision, deep
learning, and deep reinforcement learning.
\end{IEEEbiography}
\vfill

\end{document}